\documentclass[onecolumn]{dexforce}

\renewcommand{\metadataformat}[2][]{{\small #2}}
\metadata{EmbodiChain is open source at \href{https://github.com/DexForce/EmbodiChain}{github.com/DexForce/EmbodiChain}.}
\newcommand\methodname{EmbodiChain} 

\newcommand{\method}{\methodname\xspace}

\usepackage{tikz}
\usetikzlibrary{tikzmark, calc}
\usepackage{makecell}
\usepackage{float}
\usepackage{microtype}      
\usepackage{graphicx}       
\graphicspath{{assets/diagrams/figma/}{assets/figures/rendering/gaussian-comparison/}}
\usepackage{amsmath, amssymb, amsfonts} 
\usepackage{booktabs}       
\usepackage{multirow}       
\usepackage{xcolor}         
\usepackage{tcolorbox}      
\usepackage{enumitem}       
\usepackage{titlesec}       
\usepackage{hyperref}       
\usepackage{tabularx}
\usepackage{longtable}
\usepackage{needspace}

\newcommand{\contactTactilePanel}[2]{%
    \includegraphics[viewport={#1},clip,width=#2]{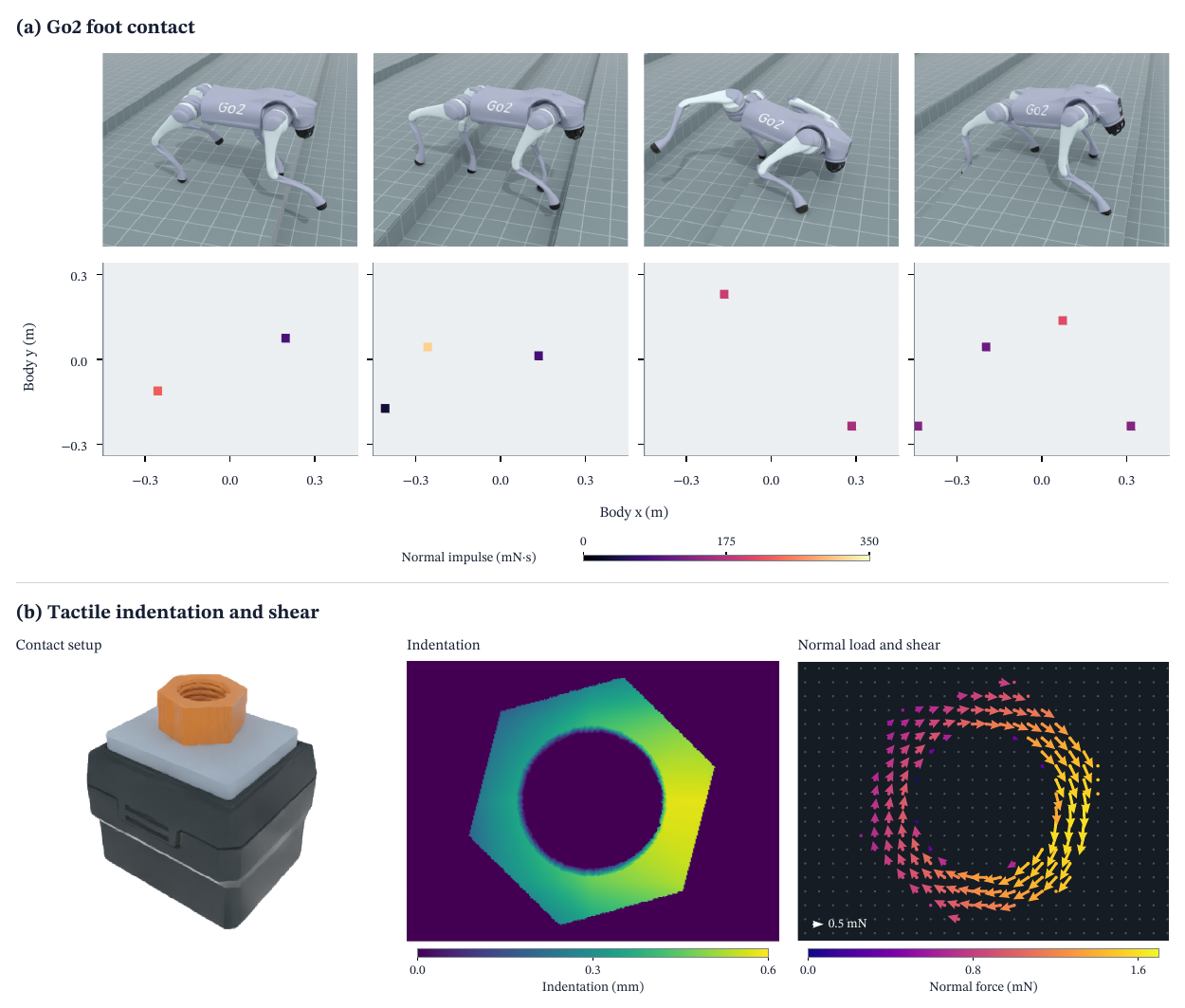}%
}

\definecolor{figurebriefred}{HTML}{9A202A}

\newcolumntype{L}{>{\raggedright\arraybackslash}X}
\hypersetup{
    pdftitle={EmbodiChain: Generative Simulation and Model Learning for Physical AI},
    pdfauthor={DexForce},
    pdfsubject={Technical report},
    pdfkeywords={EmbodiChain, Generative Simulation, Real2Sim, Task Program, Physical AI}
}

\algblockdefx[MainLoop]{MainLoop}{EndMainLoop}{\textbf{loop}}{\textbf{end loop}}

\makeatletter
\newcounter{subsubsubsection}[subsubsection]

\makeatother

\title{EmbodiChain: Generative Simulation and Model Learning for Physical AI}

\author{
    \makebox[\linewidth][c]{\textbf{DexForce}\footnotemark}
}

\begin{document}

\abstract{%
\noindent
Physical AI requires learning both how the physical world evolves and how embodied agents can act within it. Scaling these capabilities calls for diverse, physically grounded experience and computational models that support prediction, interaction, and decision-making. We present \method, a unified platform that connects Generative Simulation with neural policy and dynamics model learning. \method unifies Real2Sim and Gen2Sim to construct simulation-ready worlds and expand the range of simulated interactions through structured variations in assets, scenes, and robot motions. DexSim provides high-performance multiphysics simulation and high-fidelity, high-throughput multimodal batch rendering, including differentiable 3D Gaussian Splatting and relightable Gaussian--mesh rendering. The DexUni Solver supports rigid, articulated, deformable, and fluid dynamics through compositional and coupled implicit backends. A shared task execution layer binds declarative robot task specifications to robots and scenes, composes reusable skills, and evaluates physical outcomes. The resulting experience supports imitation learning, reinforcement learning, and supervised dynamics modeling. By combining numerical simulation with learned dynamics, \method enables model-based prediction, planning, and differentiable policy optimization. Benchmarks and application studies examine simulation performance and fidelity, cross-embodiment task execution, experience generation, and model learning for manipulation and locomotion. We envision a paradigm in which simulated worlds and embodied intelligence evolve together, enabling Physical AI systems to continually acquire physical knowledge and develop transferable skills through the integration of simulation, learning, and real-world interaction.
}

    \maketitle
\footnotetext{For contributors and acknowledgments, see \hyperref[sec:contributors]{Appendix~\ref*{sec:contributors}}.}
\clearpage

\justifying

\begingroup
    \setlength{\parskip}{0pt}
    \fontsize{9}{10}\selectfont
    \setcounter{tocdepth}{2}
    \tableofcontents
\endgroup
\clearpage

\section{Introduction}\label{sec:introduction}

Physical AI seeks to develop systems that can perceive their surroundings, anticipate the consequences of their actions, and act effectively in the physical world. Two complementary learning objectives underlie these capabilities. Neural dynamics models predict how physical systems evolve under applied controls and environmental conditions. Neural policies select actions to achieve a goal. Predictions can guide planning and policy improvement, while the actions a policy selects determine which interactions it encounters and what further experience is available for learning.

Acquiring this experience at scale remains difficult. Robot availability, execution time, and the effort required to reproduce physical conditions constrain data collection on hardware. Open X-Embodiment~\citep{collaborators2023openx} brings together demonstrations from many robots, and studies of manipulation show how diversity across objects and environments contributes to policy generalization~\citep{lin2025datascaling}. A recorded trajectory, however, captures the consequences of only the commands that were executed. Simulation allows researchers to vary actions, contact conditions, and disturbances from a common initial state.

Isaac Lab~\citep{mittal2025isaaclab}, ManiSkill3~\citep{gu2023maniskill3}, and MuJoCo Playground~\citep{mujoco_playground2025} use GPU parallelism to scale simulated interaction. Genesis World~\citep{genesisworld2026} and Newton~\citep{newton2025} extend simulation to a wider range of physical systems. Manipulating cloth, cables, and fluids places different demands on contact modeling and numerical integration. Visual learning also requires rendering geometry, materials, lighting, and occlusion across many camera views. Differentiable rendering connects these observations to scene reconstruction, as illustrated by inverse rendering in Mitsuba~2~\citep{nimier2019mitsuba} and fitting 3D Gaussian representations to captured views~\citep{kerbl2023gaussians}.

Neural simulation and world models extend the role of simulation in learning. Neural Robot Dynamics (NeRD) predicts articulated motion under contact and can adapt to measured trajectories~\citep{xu2025nerd}. Dreamer uses predicted trajectories to improve a policy~\citep{hafner2025dreamer}. For model-based reinforcement learning (RL), differentiable rollouts can provide policy gradients through numerical or learned dynamics~\citep{xu2022shac,liao2026supermimic}. A numerical simulator can also generate trajectories while a learned model supplies their approximate derivatives~\citep{amigo2025decoupled}. These approaches motivate composing numerical and neural models according to the demands of execution, prediction, and optimization.

Scaling the range of tasks poses a further challenge. A procedure tied to one controller or scene layout can require substantial revision when the robot or environment changes. Recent work uses agents to generate simulation-ready scenes~\citep{pfaff2026scenesmith,xia2026sage}, construct executable learning environments~\citep{kang2026simworldstudio}, and reconstruct observed interactions~\citep{chen2026agenticreal2sim}. RoboUniverse-10K combines automated Real2Sim with checks for resettable, verifiable environments~\citep{liu2026robouniverse}. DemoFoundry constructs proxy scenes and interaction programs~\citep{wang2026demofoundry}, while ORCAs generates demonstrations from reusable task and motion plans~\citep{sato2026orcas}. As documented by RoboSimReady~\citep{li2026robosimready}, failures can arise during both scene preparation and robot interaction. Reusing a task across variations therefore requires checking that its intended physical effects still occur.

Physical deployment can help determine which variations to generate next. Discrepancies between simulated and observed motion can guide corrections to the robot model~\citep{he2025asap}. Failures on hardware could also identify conditions under which a policy needs additional practice. Reconstructing those conditions and varying them systematically could allow a limited number of physical trials to guide a much larger collection of simulated interactions.

We present \method~\citep{EmbodiChain}, a platform connecting Generative Simulation with neural policy and dynamics model learning for Physical AI. Its shared task definitions preserve the intended outcome as robots, scenes, and motions vary. Each interaction can provide complementary supervision through expert actions for policy learning and measured responses to executed controls for dynamics modeling. Learned policies and compatible dynamics models return to simulation for interaction, prediction, and optimization.

\begin{tcolorbox}[breakable,colback=responsebg,colframe=primarycolor!40,arc=2mm,boxrule=0.5pt,title={\textbf{Four contributions of EmbodiChain}},coltitle=black,colbacktitle=white,fonttitle=\sffamily\small]
    \begin{enumerate}[leftmargin=*,itemsep=5pt]
        \item \textbf{High-performance multiphysics simulation and high-fidelity rendering.}
        DexSim combines GPU-parallel physics and simulated sensing with high-fidelity multimodal batch rendering through rasterization and ray tracing. The DexUni Solver provides unified multiphysics simulation of rigid bodies, articulated systems, deformable materials, and fluids. GS-World complements this numerical foundation with a composable abstraction for neural motion generation, dynamics prediction, and differentiable rendering.

        \item \textbf{Embodied interaction and reusable task execution.}
        Task Program provides a declarative language for composing Atomic Skills into procedures that can run across compatible robots and scenes. Shared scene geometry supports grasp selection, reachability analysis, and collision-aware motion planning. As tasks run, measured effects guide decisions to advance, replan, or attempt recovery within configured limits. The same task criteria apply to expert demonstrations and policy rollouts.

        \item \textbf{Generative Simulation for scalable experience generation.}
        We unify Real2Sim and Gen2Sim in a shared workflow that builds assets, scenes, and executable tasks from observations, demonstrations, and instructions. Structured expansion varies layouts, motions, appearance, and physical properties while preserving task goals and linking each variant to its source.

        \item \textbf{Composable infrastructure for neural policy and dynamics model learning.}
        Online Data Streaming (ODS) lets imitation learning proceed while demonstrations are generated, and DAgger adds expert labels at states visited by the policy. The platform fits neural dynamics models to measured state transitions. For model-free RL, it supports PPO and GRPO. For model-based RL, it computes analytic policy gradients through differentiable rollouts of known or learned transition models. Adapters export demonstrations in LeRobot format and connect simulated environments to RLinf.
    \end{enumerate}
\end{tcolorbox}

We evaluate simulation performance and fidelity, task execution across embodiments, experience generation, and learning for manipulation and locomotion. Published applications also examine the transfer of skills learned from synthetic experience to physical robots (\cref{sec:eval_composition}). Our longer-term objective is to use deployment feedback to refine simulated worlds and guide subsequent policy and dynamics learning.

\Cref{sec:system_overview,sec:core_components} describe the architecture and its components. \Cref{sec:validation} presents the evaluation, and \cref{sec:discussion} discusses how simulated worlds and embodied intelligence could evolve together.

\section{System Architecture}\label{sec:system_overview}

\begin{figure}[!htbp]
    \centering
    \includegraphics[width=\linewidth]{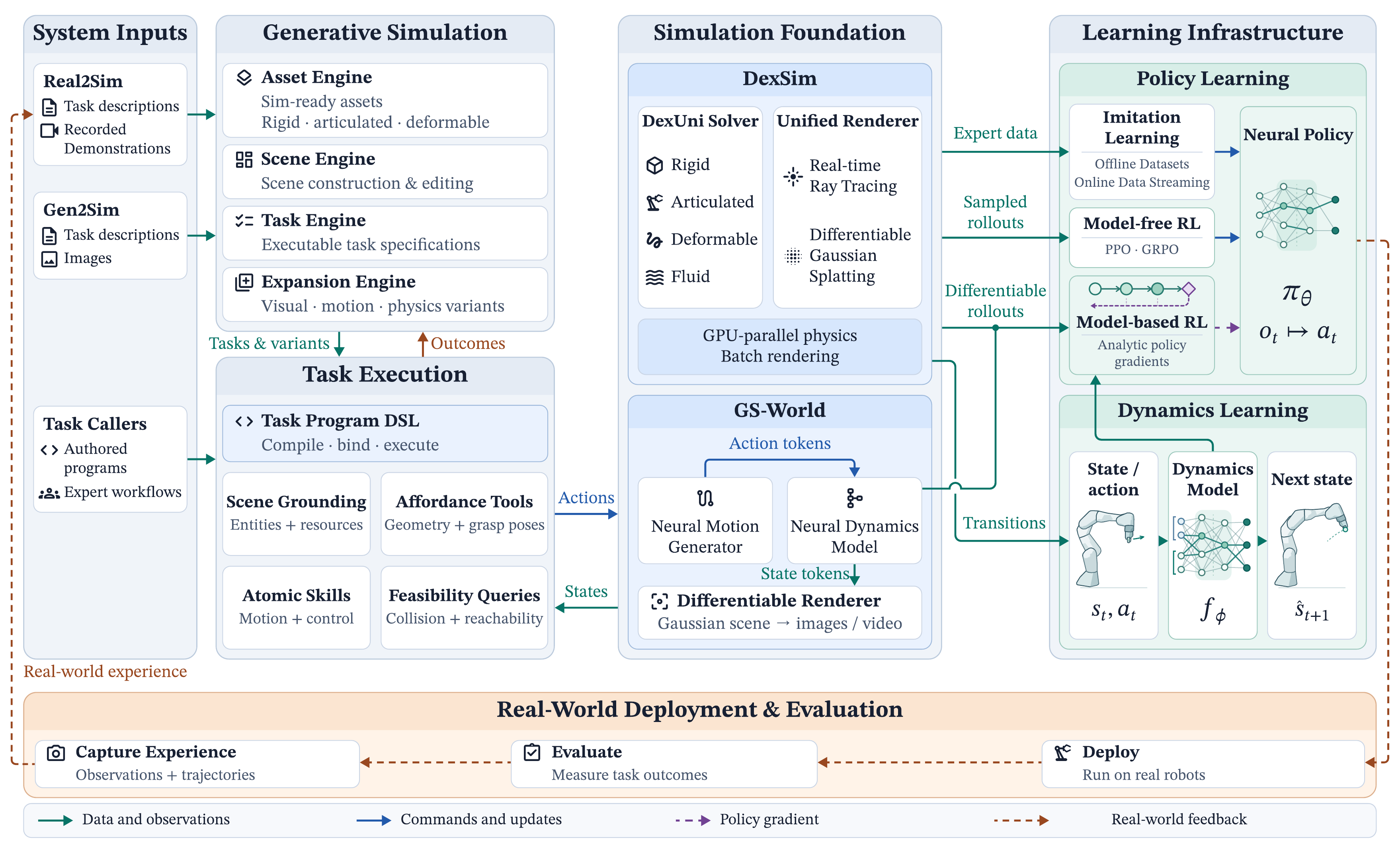}
    \caption{\method system architecture. Green arrows denote data and observations, and blue arrows denote commands and updates. Dashed purple arrows indicate policy gradients. The dashed brown path represents the proposed feedback loop from physical deployment.}
    \label{fig:architecture}
\end{figure}

\Cref{fig:architecture} shows how \method connects world construction, task execution, and learning through shared scene, control, and experience interfaces (\cref{sec:core_components}). Authored tasks, recorded experience, and direct policy interaction provide additional entry points.

\paragraph{World construction and experience expansion.}
Real2Sim reconstructs task conditions from observed geometry and demonstrations, while Gen2Sim synthesizes candidate scenes and tasks from instructions and visual inputs. Both supply scenes and task specifications for execution (\cref{sec:gen_sim}). Compatible variants can reuse a task specification, with feasibility checks and motion plans updated when geometry changes.

\paragraph{Embodied interaction and task execution.}
The execution host binds task roles to robots and scene objects before applying control commands in DexSim (\cref{sec:execution_stack,sec:simulation_foundation}). Environment identifiers and timestamps align controls with state transitions and sensor observations. The execution record captures procedure status and measured task outcomes.

\paragraph{Experience interfaces.}
Recorded interactions provide paired observations and expert commands for imitation learning, state transitions under applied controls for dynamics fitting, and trajectories with rewards and termination signals for reinforcement learning. Source identifiers and timestamps preserve correspondence across these records. Learners receive demonstrations through offline datasets or online streaming (\cref{sec:ods}).

\paragraph{Policy and dynamics learning.}
In the model-based path, the learner computes policy gradients by differentiating predicted returns through rollouts of a known or learned transition model (\cref{sec:reinforcement_learning,sec:neural_dynamics}). GS-World allows the execution and prediction branches to use different physics implementations (\cref{sec:gsworld_integration}).

\paragraph{Closing the world--model loop.}
Updated policies return to simulation for evaluation and further data collection. Execution outcomes can inform revisions to task bindings, motion plans, or scenes. The proposed hardware feedback loop would use measured discrepancies to refine reconstruction, physics models, and experience generation.

\FloatBarrier

\addtocontents{toc}{\protect\setcounter{tocdepth}{3}}
\section{Core Components}\label{sec:core_components}

Building on the interfaces in \cref{sec:system_overview}, four components connect simulated worlds to neural policy and dynamics model learning. DexSim supplies the simulation foundation through the DexUni Solver, ray-traced and rasterized rendering, and simulated sensors. GS-World provides a composable neural simulator abstraction with replaceable motion, physics, and rendering modules. For embodied interaction, motion planners use object and scene geometry to guide Atomic Skills. Task Programs coordinate these skills and evaluate their physical effects. Generative Simulation unifies Real2Sim and Gen2Sim inputs for asset, scene, task, and demonstration production. The learning infrastructure supports imitation learning, model-free and model-based RL, and supervised dynamics modeling. Shared records preserve source identity, actions, observations, and outcomes as learned policies and dynamics models return to simulation. The following subsections explain each component and its relationship to established methods; \cref{sec:validation} evaluates component performance and integrated applications.

\subsection{Simulation Foundation}\label{sec:simulation_foundation}\label{sec:engine}\label{sec:dexsim_substrate}

\begin{figure}[H]
    \centering
    \includegraphics[width=.95\linewidth]{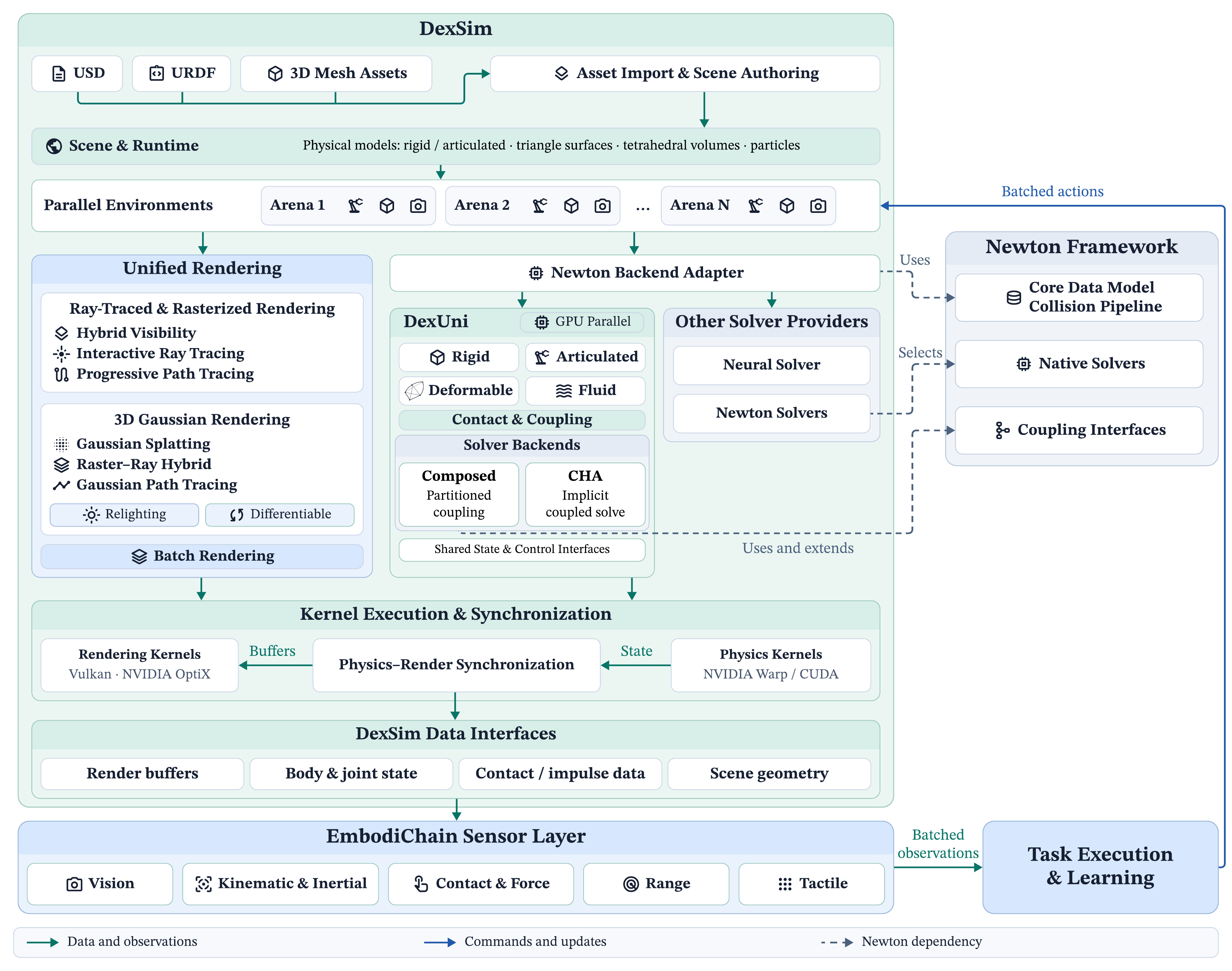}
    \caption{DexSim architecture. Asset import and scene construction feed parallel simulation environments. Rendering supports rasterization, ray tracing, and Gaussian representations for visualization and batched observations. The DexUni Solver provides Composed and CHA backends and connects to Newton through a backend adapter. Synchronized state and data interfaces connect rendering and physics to multimodal sensors, task execution, and model learning. Solid arrows show data or execution flow; dashed arrows show dependencies.}
    \label{fig:dexsim_newton_architecture}
\end{figure}

DexSim provides high-performance multiphysics simulation, high-fidelity rendering, and multimodal sensing through a unified SDK (\cref{fig:dexsim_newton_architecture}). Physical solvers advance the simulation state, from which renderers and sensors generate observations for robot task execution and neural policy and dynamics model learning.

DexSim's modular architecture allows its physics and rendering backends to be ported to other GPU platforms while preserving the same scene, control, and sensor interfaces. Such adaptation requires Vulkan support for rasterization, functional equivalents of CUDA and Warp for parallel computation, and an OptiX-equivalent SDK for programmable ray tracing. The Moore Threads MUSA SDK~\citep{mthreads2026musasdk}, for example, provides a potential compute platform for such adaptation.

DexSim imports scenes from USD, articulated robots from URDF, and mesh assets from OBJ, FBX, glTF/GLB, PLY, and DAE files. SceneBuilder assembles visual geometry, collision representations, and inertial properties into a Scene, while the World manages simulation time and execution.

\begin{figure}[H]
    \centering
    \begin{tabular}{@{}c@{\hspace{0.008\linewidth}}c@{}}
        \includegraphics[width=.49\linewidth]{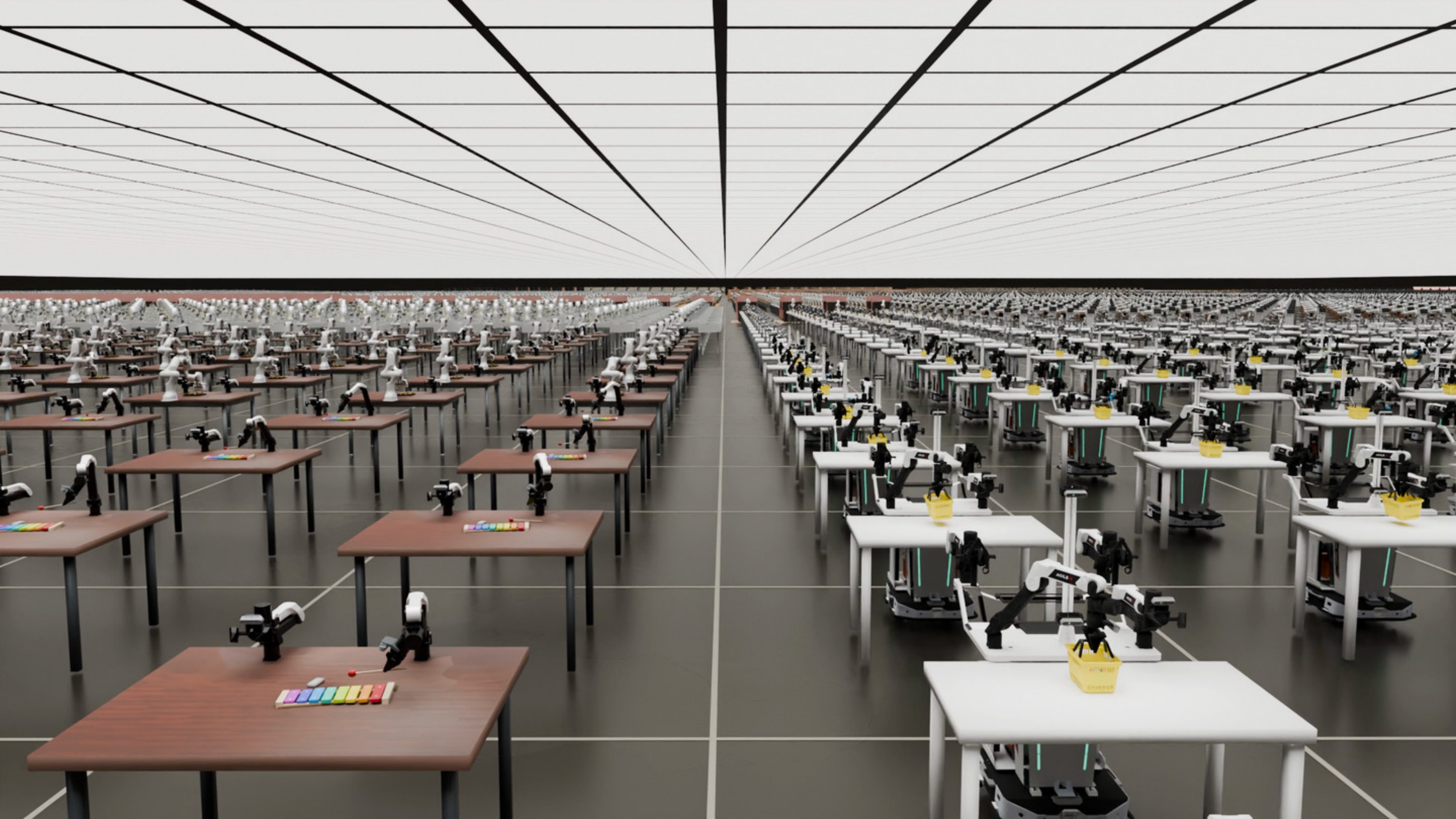} &
        \includegraphics[width=.49\linewidth]{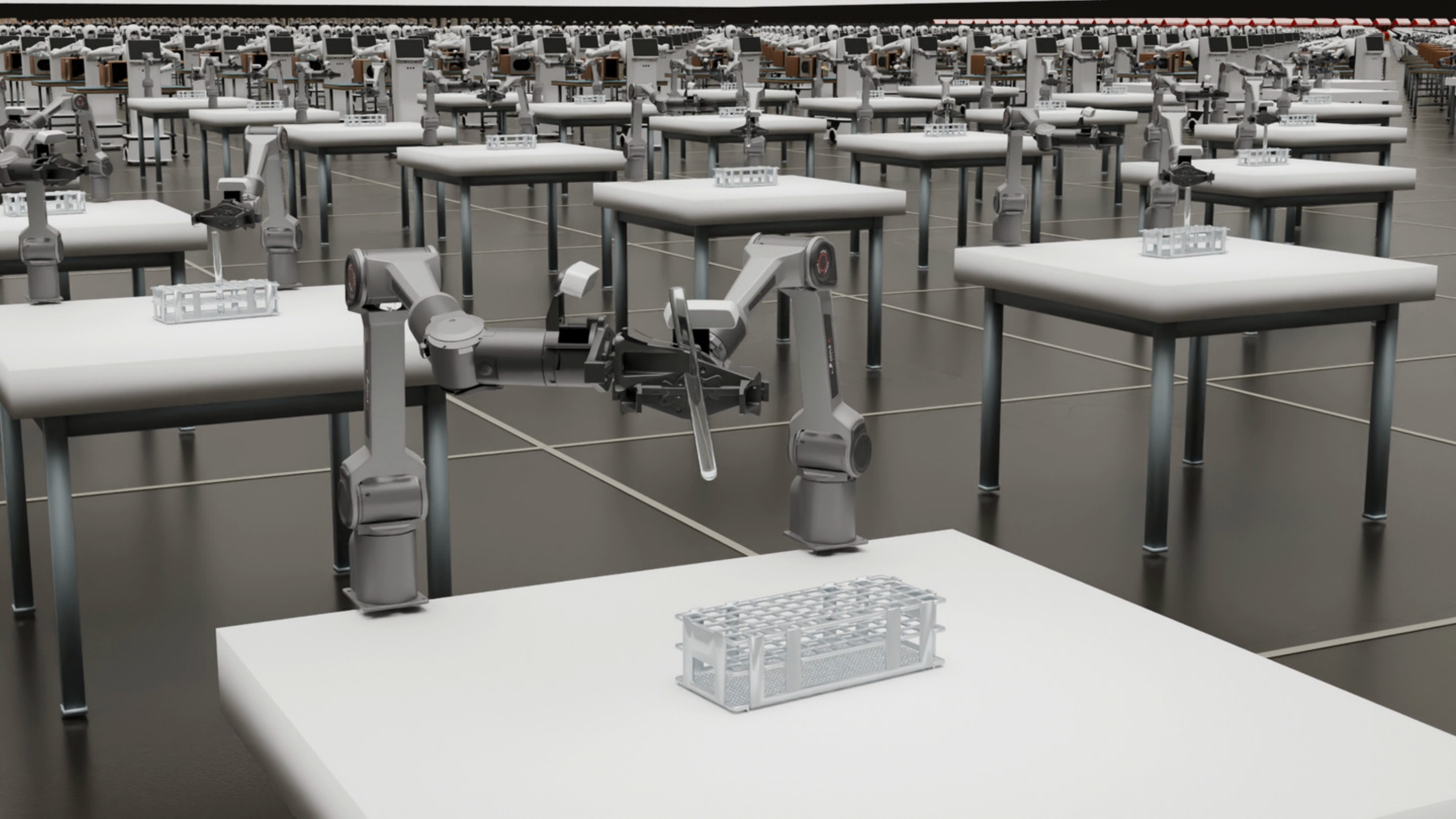} \\
        \small (a) Workcell array & \small (b) Test tube insertion \\[2pt]
        \includegraphics[width=.49\linewidth]{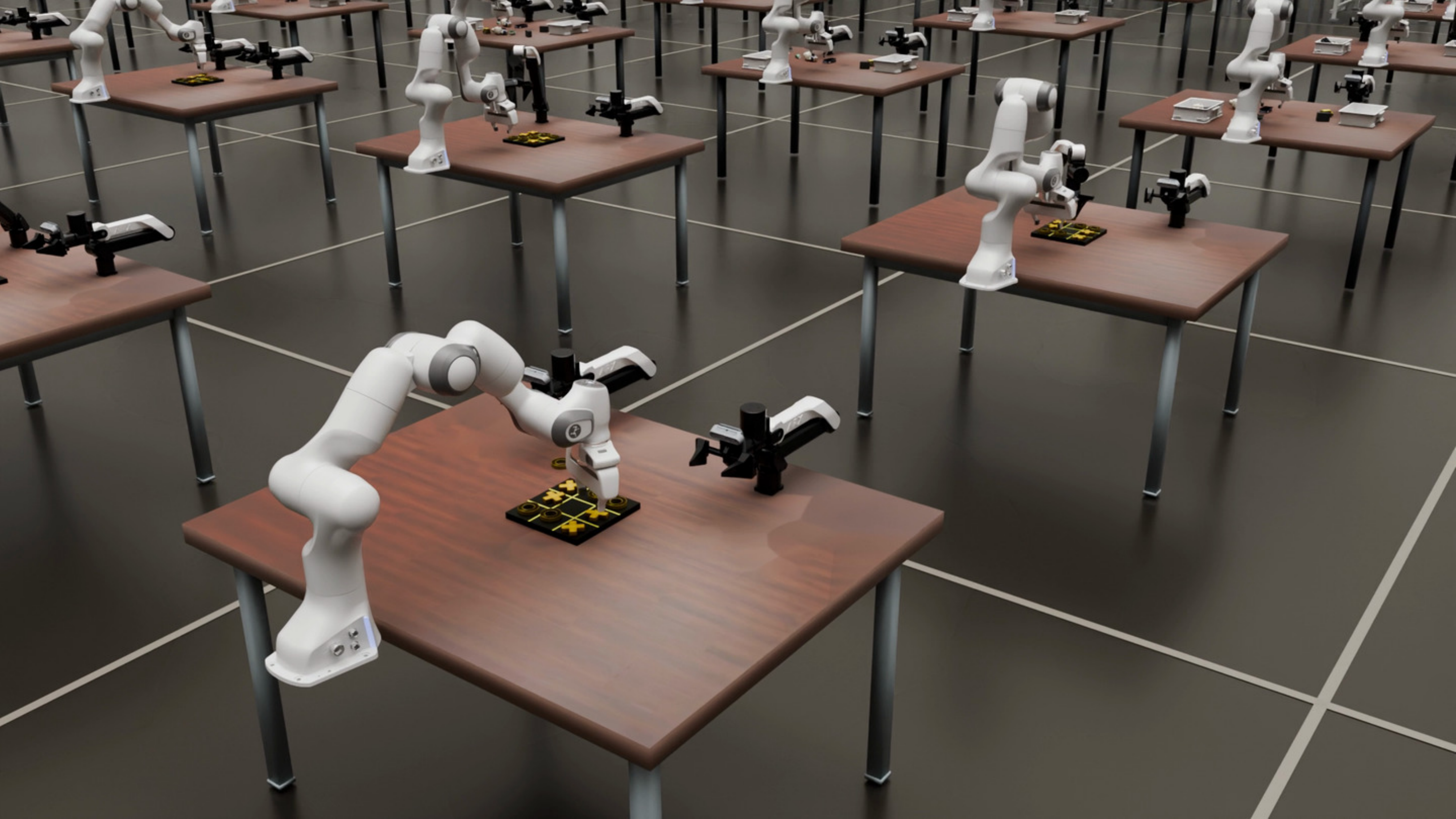} &
        \includegraphics[width=.49\linewidth]{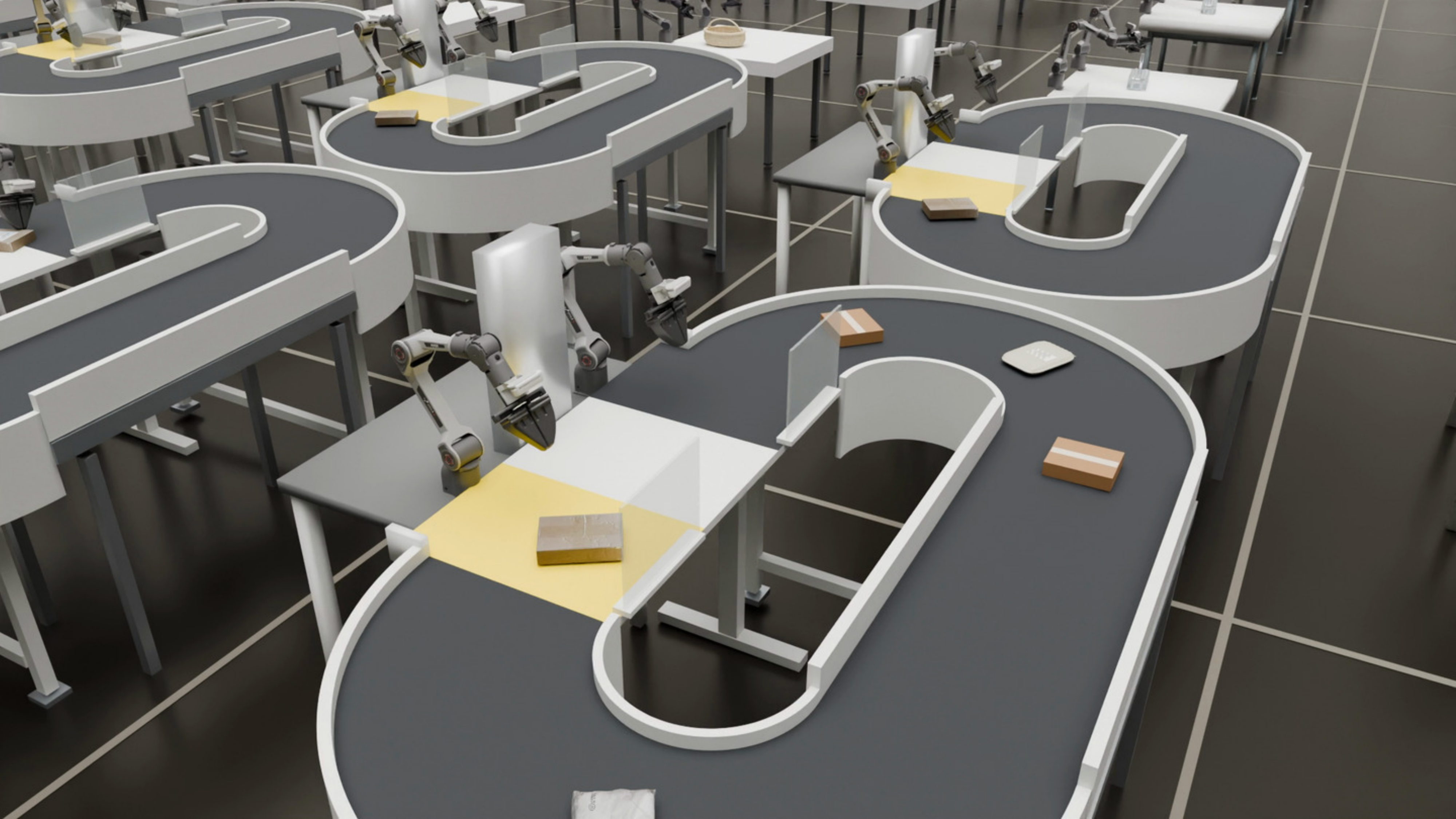} \\
        \small (c) Tic-tac-toe & \small (d) Parcel conveyors
    \end{tabular}
    \caption{Parallel manipulation environments. The array (a) groups workcells by task. Views (b--d) show the robots and objects at individual stations. All four frames come from one simulation recording.}
    \label{fig:parallel_workcells}
\end{figure}

\paragraph{Parallel environments and observation correspondence.}
Replicated arenas expose independent simulation states, controls, and camera bindings while sharing compatible resources. A common environment index aligns each physical transition with its observations during batched execution. \Cref{fig:parallel_workcells} illustrates this organization for three manipulation tasks.

For $N$ arenas, let $\mathbf{S}_k=(s_{i,k})_{i=1}^{N}$ collect the states and solver histories at control interval $k$. With scene parameters $\xi_i$ and controls $U_{i,k}$, batched state advancement and camera acquisition are
\begin{equation}
    \begin{aligned}
        \mathbf{S}_{k+1}
        &= \bigl(\Phi_{\Delta t}(s_{i,k},U_{i,k};\xi_i)\bigr)_{i=1}^{N}, \\
        \mathbf{O}^{\mathrm{cam}}_m
        &= \bigl(\mathcal{R}(\widehat{s}_i(\tau_m);\kappa_{i,c},\xi_i)\bigr)_{(i,c)\in\mathcal{V}_m}.
    \end{aligned}
    \label{eq:dexsim_parallel_observation}
\end{equation}
Here $\Phi_{\Delta t}$ advances a control interval through $K$ physics substeps of duration $h=\Delta t/K$, with controls $U_{i,k}=(u_{i,k}^{(j)})_{j=0}^{K-1}$. Camera acquisition uses a separate index $m$: $\tau_m$ is the simulation timestamp of the completed state published for rendering, $\widehat{s}_i(\tau_m)$ is the arena-specific snapshot, and $\kappa_{i,c}$ contains camera parameters. The set $\mathcal{V}_m$ identifies the requested arena--camera pairs, with compatible views grouped for execution. These ordered batches preserve state--observation correspondence while allowing physics, control, and sensing to run at different rates.

\FloatBarrier
\subsubsection{DexUni: Unified Multiphysics Solver}\label{sec:dexuni_ownership}

The DexUni Solver exposes the Composed and CHA (Coupled High Accuracy) backends through a common multiphysics interface. The default Composed backend couples specialized solvers for articulated, deformable, and particle dynamics, whereas CHA advances interacting bodies and particles through a coupled implicit formulation. Both connect to Newton's model and state infrastructure~\citep{newton2025} while retaining their numerical representations, material laws, and supported interactions.

\begin{figure}[!htbp]
    \centering
    \includegraphics[width=\linewidth]{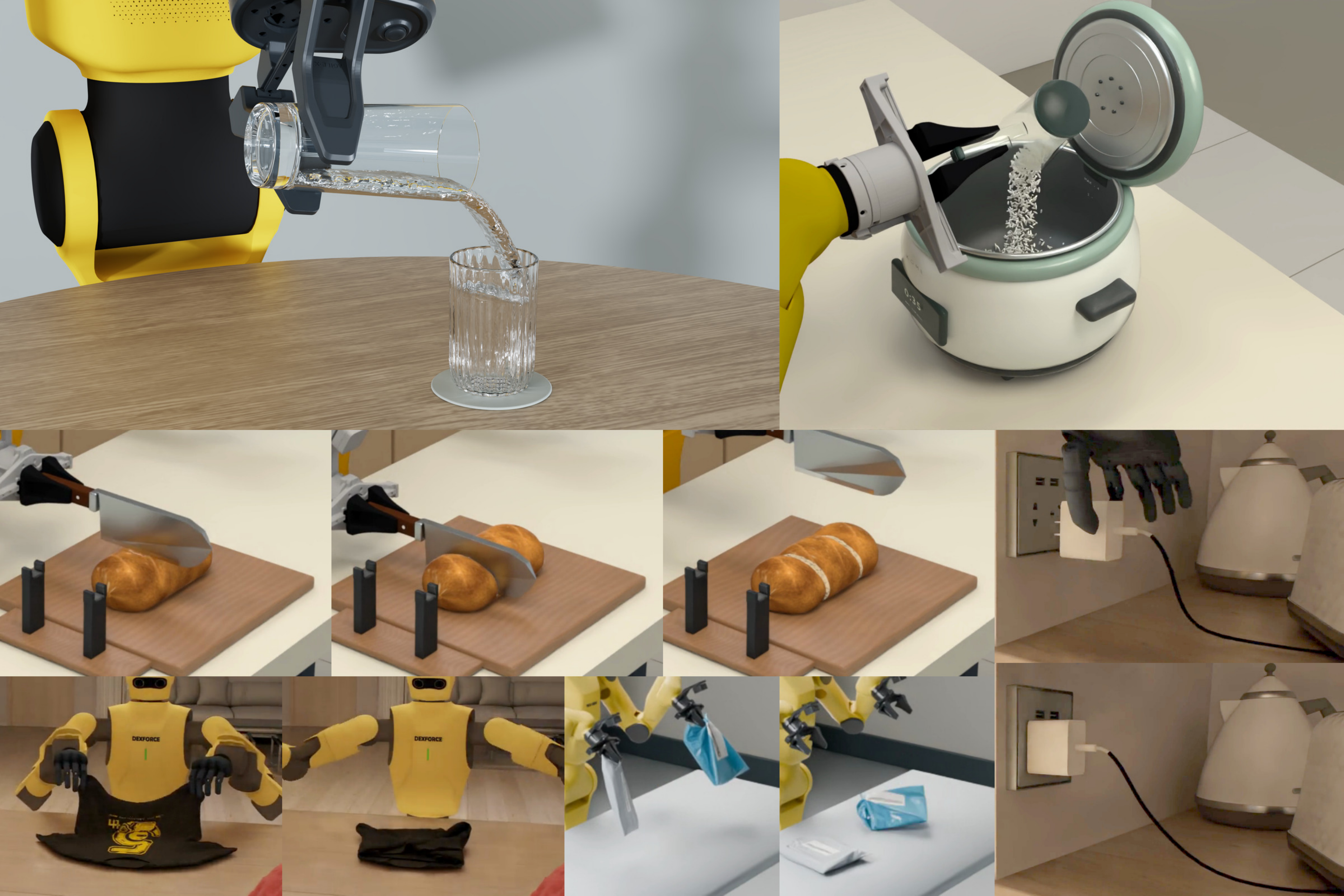}
    \caption{Rendering and physical interaction examples in DexSim. The upper panels show liquid and granular pouring. The lower panels show cutting before, during, and after separation; cloth lifting and folding; deformable-package handling; and cable-connected plug insertion. Frames within each sequence are ordered from left to right or from top to bottom.}
    \label{fig:dexsim_physical_interaction_showcase}
\end{figure}

\paragraph{Physical representations and solver selection.}
DexUni supports rigid and articulated bodies together with triangle surfaces for cloth, tetrahedral volumes for deformable solids, rod models for cables, and particle sets for MPM and fluid simulation. Visual and collision geometry serve rendering and contact detection, respectively. The backend is selected before model assembly and state allocation, determining the supported material laws, contact models, and parallel data layouts.

\paragraph{Composed solver backend.}
Composed selects an articulated--MPM path for material-point particle sets and an articulated--VBD path otherwise, with DFSPH enabled for supported fluid configurations. Articulations use MuJoCo's generalized-coordinate dynamics and GPU implementation~\citep{todorov2012mujoco,mujocowarp2026}. Each degree of freedom has a single integrator; motion proxies connect the numerical domains.

Vertex Block Descent (VBD) minimizes implicit-Euler energy through local vertex updates, using graph coloring for parallel execution~\citep{chen2024vertexblock}. Triangle, tetrahedral, and rod models represent cloth, volumetric elasticity, and cables. For rigid-body contacts and joint constraints, this path uses Augmented Vertex Block Descent (AVBD), which extends VBD with an augmented Lagrangian formulation to handle hard constraints and large stiffness ratios~\citep{giles2025augmentedvbd}. Enabled surface self-contact uses Planar Divide and Truncate to bound displacements for detected vertex--triangle and edge--edge pairs~\citep{chen2026dat}.

The MPM path uses material particles to carry state and a background grid to solve momentum balance~\citep{sulsky1994mpm}. Building on the semi-implicit granular formulation of \citet{daviet2016granularmpm}, the implementation couples momentum balance, material rheology, and contact in an implicit solve for granular and elastoplastic materials. The material model supports Drucker--Prager pressure-dependent yielding, with options for viscosity, dilatancy, and isotropic hardening or softening. Grid updates are transferred back to the particles to advance their motion and material state.

A separate fluid path uses divergence-free smoothed particle hydrodynamics (DFSPH)~\citep{bender2017dfsph}. It combines pressure solves for density error and velocity divergence to maintain approximately incompressible flow.

\paragraph{Composed contact and cross-domain coupling.}
In articulated--VBD coupling, proxies transfer body motion into the interacting domain. One-way coupling imposes motion without returning loads; two-way coupling uses effective articulated inertia and transfers contact forces and torques back to the articulation. The beam and cloth studies in \cref{tab:deformable_timings} exercise these modes. The MPM path additionally supports feedback iterations that recompute domain responses and relax exchanged loads from the same step-start state. An optional articulated-mobility operator propagates contact impulses across linked bodies; the residual velocity mismatch measures coupling consistency.

\paragraph{Composed physical assemblies.}
The attachment-enabled VBD path connects deformable particles to bodies through finite-compliance point attachments. For one particle--body attachment group, the elastic energy is
\begin{equation}
    E_{\mathrm{att}}^{\mathrm{el}}=\frac{k}{2}\sum_{p\in\mathcal{P}}w_p\left\|x_p-(R_b r_p+t_b)\right\|^2,
    \qquad w_p\geq 0,\quad \sum_{p\in\mathcal{P}}w_p=1,
    \label{eq:dexuni_attachment}
\end{equation}
where $x_p$ is particle position, $r_p$ is its fixed anchor in the body's local frame, and $(R_b,t_b)$ is the body pose. The group stiffness $k$ is distributed as $k_p=k w_p$, preserving aggregate stiffness under a common translational displacement; rotational stiffness depends on the anchor distribution. Damping is evaluated separately from the co-rotational change in attachment gaps. The solver accumulates opposite body forces and moments about the center of mass. Particle-pair seams instead use distance springs with nonzero rest lengths and support ordered release; material-curve drives couple deformable guides to dynamic bodies. These mechanisms support soft fingertip mounts, cloth handles, and sewn pockets.

\Needspace{10\baselineskip}
\paragraph{CHA solver backend.}
CHA combines affine rigid-body coordinates~\citep{lan2022affine} and particle positions in a single vector $\mathbf{x}$. Augmented Lagrangian terms~\citep{hestenes1969multiplier} enforce joint constraints and drive each body's affine matrix toward $\mathrm{SO}(3)$. For a substep of duration $h$ from $(\mathbf{x}^n,\mathbf{v}^n)$, CHA solves the implicit Euler force balance~\citep{baraff1998large} $\mathbf{r}(\mathbf{x}^{n+1})=\mathbf{0}$ by approximate Newton iteration initialized by the inertial predictor in \cref{eq:cha_residual}.
\begin{alignat}{4}
    &\mathbf{x}_0 = \widehat{\mathbf{x}} &&= \mathbf{x}^n + h\mathbf{v}^n + h^2\mathbf{g},
    &\qquad &\mathbf{r}(\mathbf{x}) &&= \frac{\mathbf{M}}{h^2}(\widehat{\mathbf{x}}-\mathbf{x})
    + \mathbf{f}\!\left(\mathbf{x},\frac{\mathbf{x}-\mathbf{x}^n}{h}\right), \label{eq:cha_residual}\\[0.65ex]
    &\mathbf{H}_\ell\,\delta\mathbf{x}_\ell &&= \mathbf{r}(\mathbf{x}_\ell),
    &\qquad &\mathbf{x}_{\ell+1} &&= \mathbf{x}_\ell + \sigma_\ell\,\delta\mathbf{x}_\ell .
    \label{eq:cha_newton}
\end{alignat}
In \cref{eq:cha_residual}, $\mathbf{M}$ is the mass matrix, $\mathbf{g}$ the gravity vector, and $\mathbf{f}$ the sum of nongravitational forces. In \cref{eq:cha_newton}, $\mathbf{H}_\ell$ approximates the negative Jacobian of the residual and $\sigma_\ell$ sets the step length. CHA uses preconditioned conjugate gradients to compute the correction $\delta\mathbf{x}_\ell$.

A shared linearization couples rigid bodies, deformable solids, and fluids through contact. CHA models anisotropic cloth, volumetric elasticity in tetrahedral solids, and single-phase viscous fluids with finite compressibility. Dynamic bodies and fluid particles exchange equal and opposite contact forces within the same solve. After each substep, DexSim recovers joint positions and velocities from body poses and spatial velocities.

\subsubsection{Unified Rendering Architecture}\label{sec:dexsim_rendering}

\begin{figure}[!htbp]
    \centering
    \includegraphics[width=\linewidth]{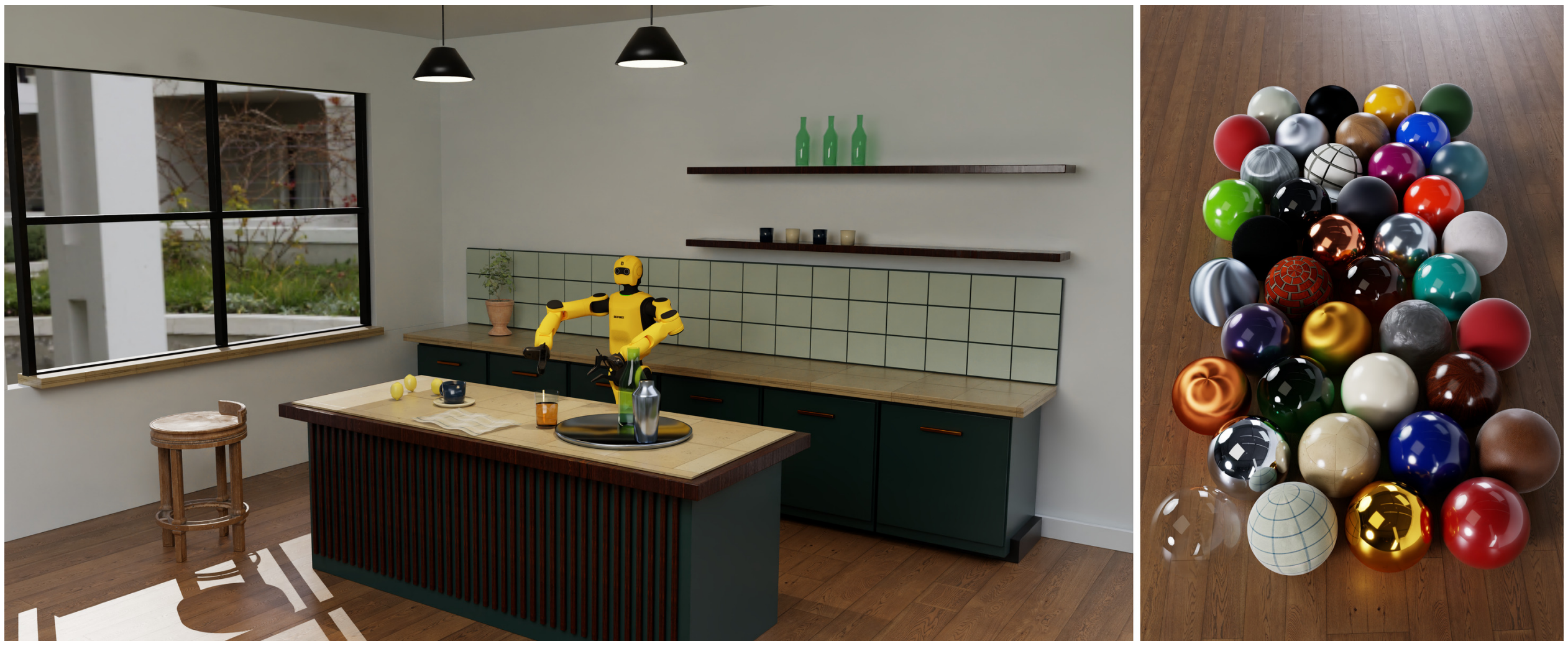}
    \caption{OfflineRT renderings of a workstation under environment lighting (left) and material samples (right). Both views used 1,024 samples per pixel, OptiX denoising, and a fitted ACES tone-mapping curve, with DLSS disabled. See Appendix~\ref{sec:asset_credits} for asset sources.}
    \label{fig:dexsim_rendering_showcase}
\end{figure}

\paragraph{Unified rendering pipelines.}
Windows and offscreen camera groups share scene state and select pipelines independently. Rasterization produces solid or wireframe views~\citep{khronos2026vulkan}. Real-time ray tracing favors low latency~\citep{parker2010optix}, while offline path tracing accumulates samples per pixel (\cref{fig:dexsim_rendering_showcase}). A pipeline switch takes effect only after the first successful frame. A separately configured hybrid renderer rasterizes meshes to determine visibility and traces secondary rays from visible surfaces.

\paragraph{Denoising and image reconstruction.}
Each target can return raw ray-traced images or apply denoising and reconstruction. OptiX defaults to spatial denoising~\citep{nvidia2026optixdenoiser}. An experimental temporal mode uses motion vectors and the previous denoised frame in OfflineRT groups with one offscreen camera. NVIDIA RELAX uses geometry and motion vectors for spatiotemporal filtering~\citep{nvidia2026nrd}. DLSS Ray Reconstruction jointly denoises and reconstructs images from sparse ray samples~\citep{nvidia2026dlssrr}. Temporal histories are specific to each render target.

\paragraph{High-throughput batch rendering.}
DexSim renders views in parallel, one per framebuffer layer. Views in a batch share the output resolution, pipeline, and reconstruction settings but retain individual camera poses, intrinsics, and Arena visibility. Non-deforming instances with the same mesh and material can share geometry and bottom-level acceleration structures. Deforming instances maintain separate geometry buffers and acceleration structures. GPU buffers provide co-registered color, depth, instance IDs, surface normals, and world-space positions at the requested resolution (\cref{sec:simulated_sensors}). \Cref{fig:batch_rendering} shows how throughput scales with camera count.

\begin{figure}[!htbp]
    \centering
    \includegraphics[width=0.66\linewidth]{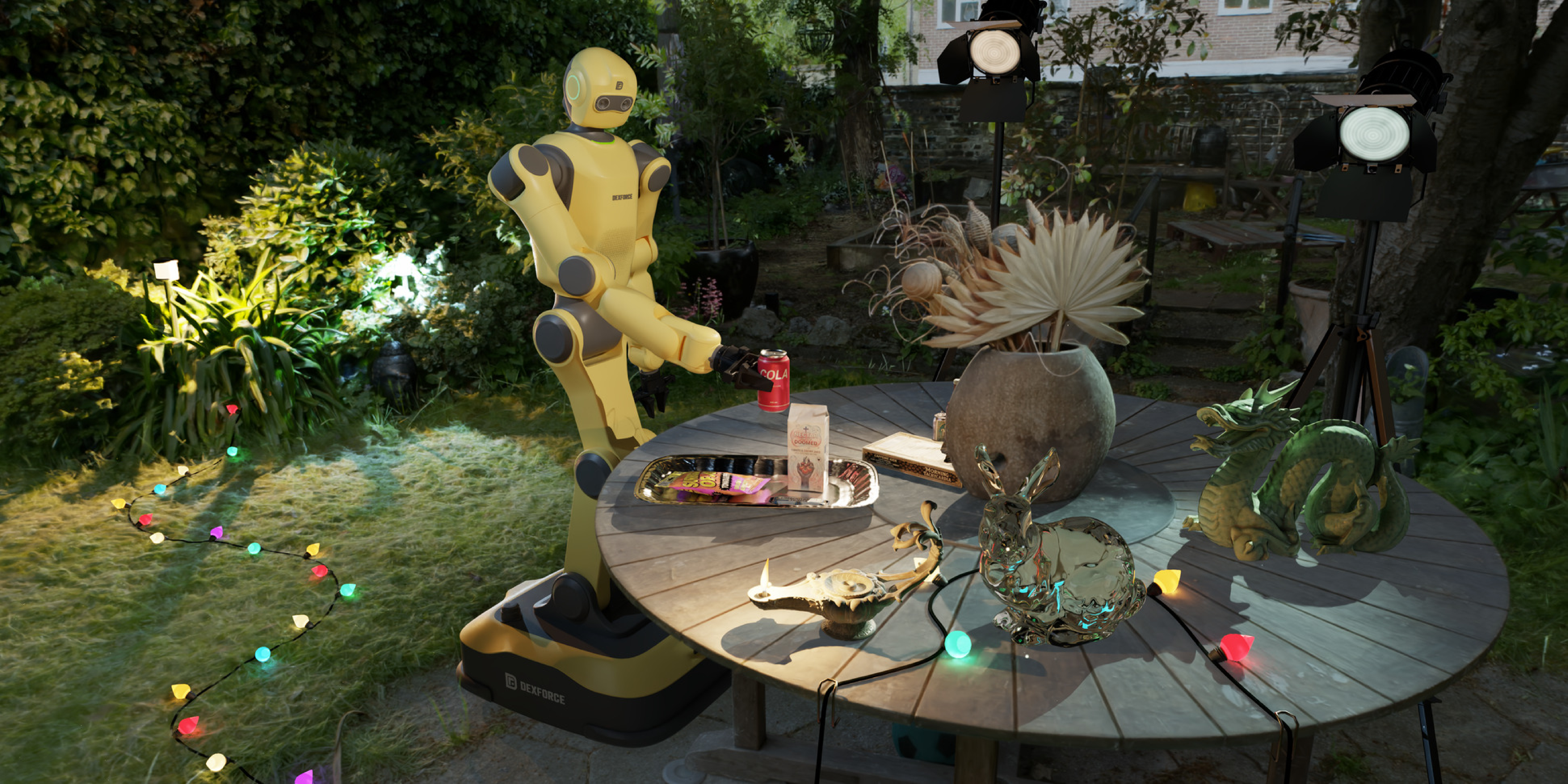}\hfill%
    \includegraphics[width=0.33\linewidth]{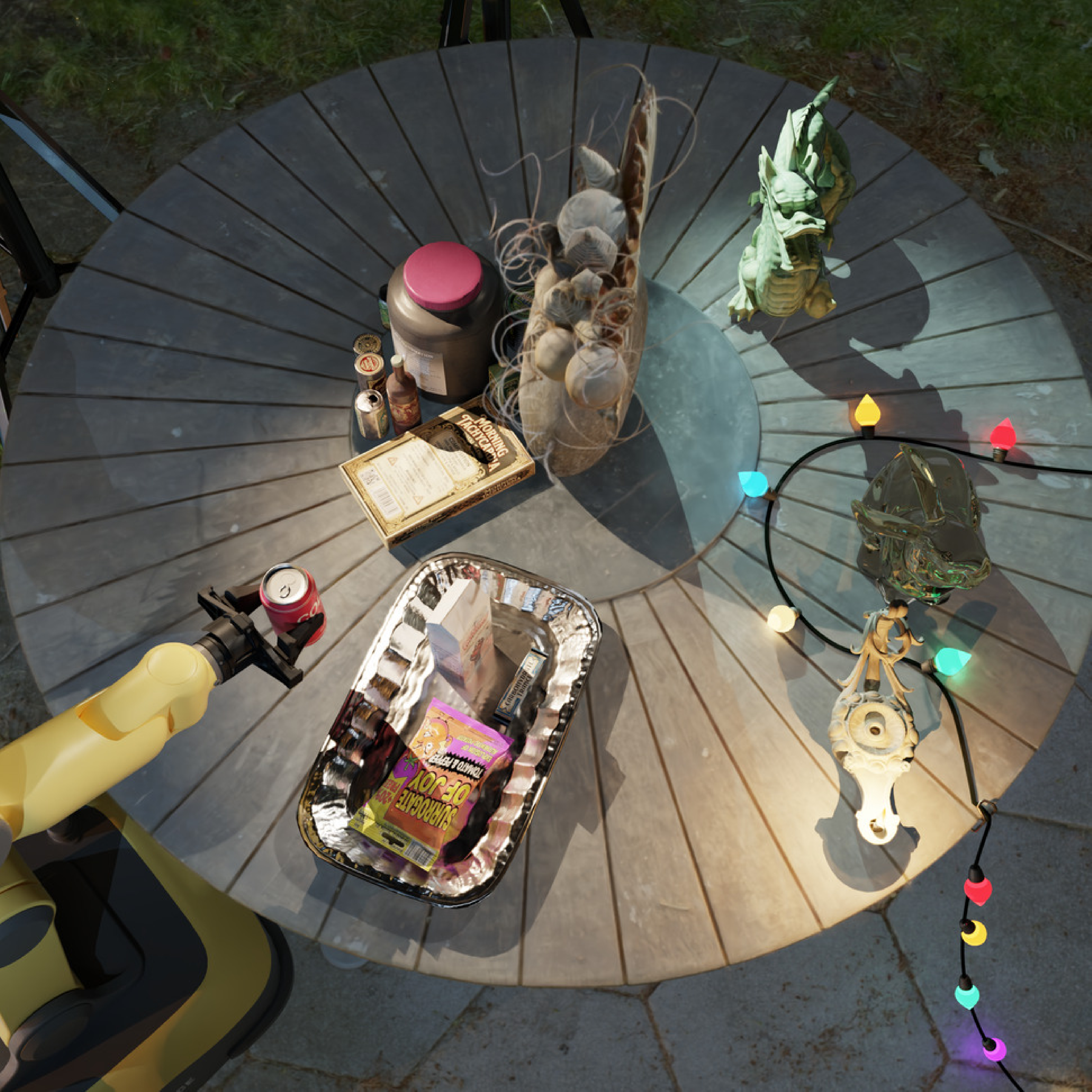}
    \caption{Gaussian--mesh rendering under scene lighting. The Garden overview includes a posed robot and mesh props (left). The tabletop detail shows metallic and dielectric surfaces (right).}
    \label{fig:dexsim_garden_composition}
    \caption*{\scriptsize Third-party asset credits and licenses are provided in Appendix~\ref{sec:asset_credits}.}
\end{figure}

\paragraph{Gaussian light transport and relighting.}
Relightable Gaussian methods model how appearance changes with illumination~\citep{gao2024relightable}. DexSim distinguishes captured-appearance rendering from light transport in mixed Gaussian and mesh scenes.
To reproduce captured appearance, 3D Gaussian Splatting (3DGS) projects Gaussians onto the image plane and composites their view-dependent colors in depth order~\citep{kerbl2023gaussians}. In mixed scenes, the hybrid path clips splats against mesh depth and traces secondary rays for shadows and reflections~\citep{wu2025gut}. Direct Gaussian ray tracing integrates emission and extinction along both primary and secondary rays~\citep{moenneloccoz2024grt}. Both paths can use surface normals for approximate Lambertian relighting under scene lights (\cref{fig:dexsim_garden_composition}).

\Needspace{6\baselineskip}
\Cref{tab:gs_transport} compares light transport in mixed Gaussian--mesh scenes. In Isaac Sim, the fixed-light Garden scene uses a diffuse material for the Gaussian field. Omniverse RTX also supports Gaussian self-shadowing and shadows cast by Gaussians onto meshes, both disabled by default~\citep{nvidia2026particlefields}. In the Genesis Nyx configuration, scene lights illuminate the meshes while the Gaussians retain their captured, view-dependent colors~\citep{genesis2026nyxsplats}.

\begin{table}[!htbp]
    \centering\small
    \newcommand{\gsSupported}{\textcolor[HTML]{16723A}{\ding{52}}}
    \newcommand{\gsUnsupported}{\textcolor[HTML]{B5272D}{\ding{56}}}
    \begin{tabular}{@{}lccc@{}}
        \toprule
        Interaction & DexSim & Isaac Sim & Genesis (Nyx) \\
        \midrule
        Gaussians receive scene lighting       & \gsSupported & \gsSupported & \gsUnsupported \\
        Meshes cast shadows onto Gaussians     & \gsSupported & \gsSupported & \gsUnsupported \\
        Gaussians cast shadows onto Gaussians  & \gsSupported & \gsSupported & \gsUnsupported \\
        Gaussians cast shadows onto meshes     & \gsSupported & \gsSupported & \gsUnsupported \\
        Gaussians appear in mesh reflections   & \gsSupported & \gsSupported & \gsUnsupported \\
        Meshes appear in Gaussian reflections  & \gsSupported & \gsSupported & \gsUnsupported \\
        \bottomrule
    \end{tabular}
    \caption{Reported light transport capabilities. A check denotes support, including optional settings. A cross indicates no reported support in the specified rendering path. \Cref{fig:gs_garden}d illustrates only the response to light placement.}
    \label{tab:gs_transport}
\end{table}

\paragraph{Differentiable Gaussian splatting.}
Differentiable rendering connects image objectives to scene parameters, as demonstrated by Mitsuba~2~\citep{nimier2019mitsuba}. The supported renderer inputs define which quantities an application can optimize.
For Gaussian-only views, DexSim's differentiable CUDA rasterizer returns premultiplied RGB and alpha before display mapping. At each pixel, splat $i$ contributes $T_i\alpha_i c_i$, where $\alpha_i$ is its opacity, $c_i$ its view-dependent color, and $T_i=\prod_{j<i}(1-\alpha_j)$ the transmittance through nearer splats. The backward pass uses the recorded splat order and transmittance to differentiate projection and compositing. With local Gaussian geometry fixed, multiview color and silhouette losses in PyTorch yield first-order gradients with respect to instance poses, opacities, spherical harmonic coefficients, camera poses, and pinhole intrinsics.

\FloatBarrier
\subsubsection{Simulated Sensors}\label{sec:simulated_sensors}

\begin{figure}[!htbp]
    \centering
    \includegraphics[width=\linewidth]{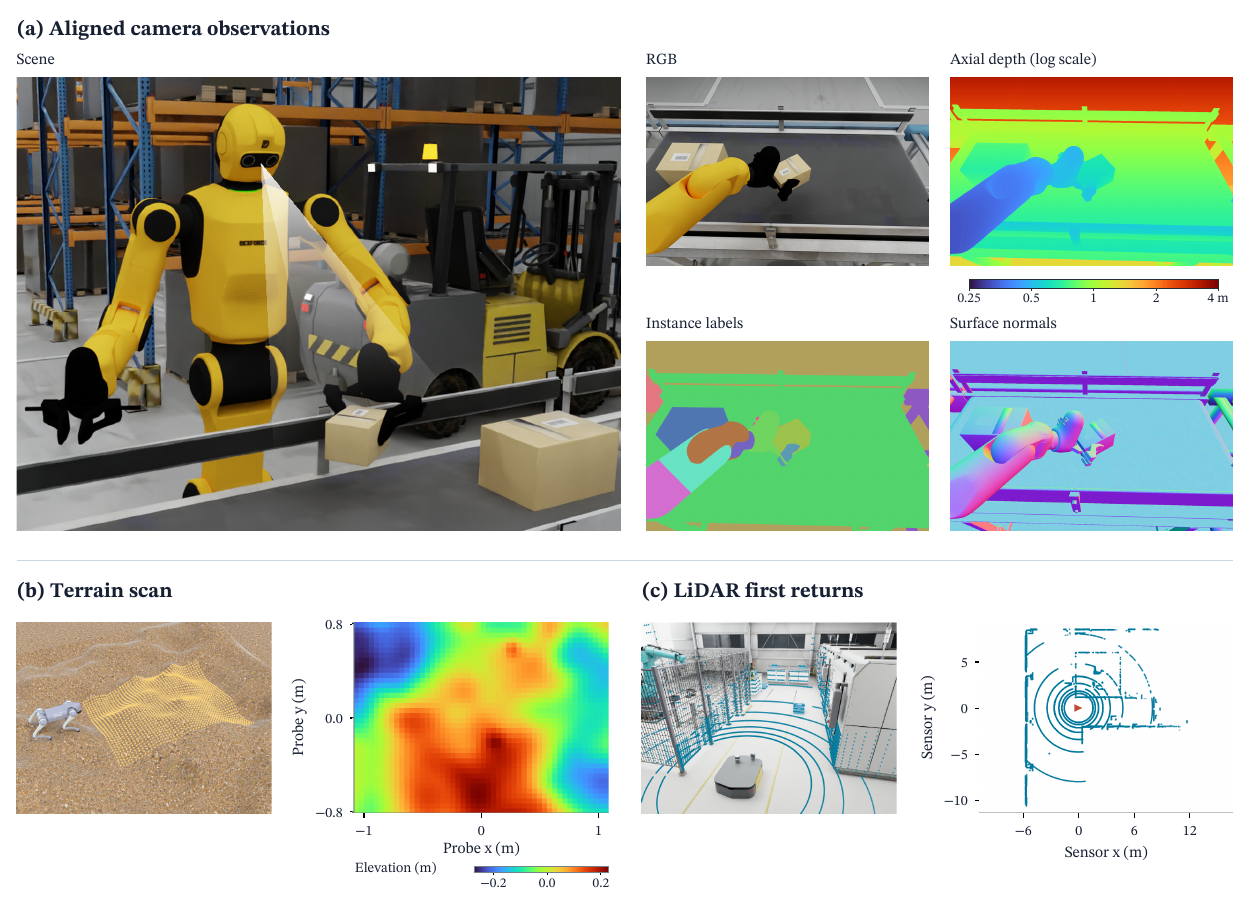}
    \caption{Visual and geometric observations. (a) W1 Pro parcel induction with aligned RGB, log-scaled axial depth, instance labels, and camera-frame normals. (b) Go2 terrain probes and the resulting elevation map. (c) RidgeBack LiDAR returns and the corresponding plan-view point cloud. \Cref{fig:sensors_camera,fig:sensors_range} show additional camera views, terrain profiles, and angular range measurements.}
    \label{fig:sensor_visual_range}
\end{figure}

\begin{figure}[!htbp]
    \centering
    \resizebox{\linewidth}{!}{%
        \begin{tikzpicture}[x=1bp,y=1bp,every node/.style={inner sep=0pt}]
            \path[use as bounding box] (0,0) rectangle (600,292);
            \node[anchor=north west,font=\small\sffamily\bfseries] at (8,290) {(a) Go2 foot contact};
            \node[anchor=north west,font=\small\sffamily\bfseries] at (328,290) {(b) GelSight Mini tactile response};
            \node[circle,draw,minimum size=14bp,font=\small\sffamily] at (108.5,272) {1};
            \node[circle,draw,minimum size=14bp,font=\small\sffamily] at (248.5,272) {3};
            \node[anchor=north west] at (0,261) {\contactTactilePanel{8 260 183 484}{175bp}};
            \node[anchor=north west] at (181,261) {\contactTactilePanel{323 260 458 484}{135bp}};
            \node[font=\small] at (177,28) {Body $x$ (m)};
            \node[anchor=south] at (177,1) {\contactTactilePanel{201 221 449 242}{248bp}};

            \node[anchor=north] at (463,274) {\contactTactilePanel{38 37 167 174}{82bp}};
            \node[font=\small] at (394,174) {Indentation (mm)};
            \node[font=\small] at (532,174) {Normal force (mN)};
            \node[anchor=north west] at (328,165) {\contactTactilePanel{205 33 396 176}{132bp}};
            \node[anchor=north west] at (466,165) {\contactTactilePanel{403 33 593 176}{132bp}};
            \node[anchor=south west] at (328,56) {\contactTactilePanel{206 23 395 33}{132bp}};
            \node[anchor=south west] at (466,56) {\contactTactilePanel{404 23 592 33}{132bp}};
            \foreach \tickx/\tickvalue in {331/0,394/0.3,456/0.6,469/0,532/0.8,594/1.6}
                \node[font=\small] at (\tickx,47) {\tickvalue};
            \node[font=\small] at (532,29) {Arrows show shear force};
        \end{tikzpicture}%
    }
    \caption{Contact and tactile observations. (a) Go2 poses and normal impulse maps in the body frame at instants 1 and 3. \Cref{fig:sensors_contact} shows the force traces and the other two instants. (b) Nut contact on a simulated GelSight Mini, with geometric indentation, modeled normal force, and shear arrows (reference arrow: $0.5\,\mathrm{mN}$).}
    \label{fig:sensor_contact_tactile}
\end{figure}
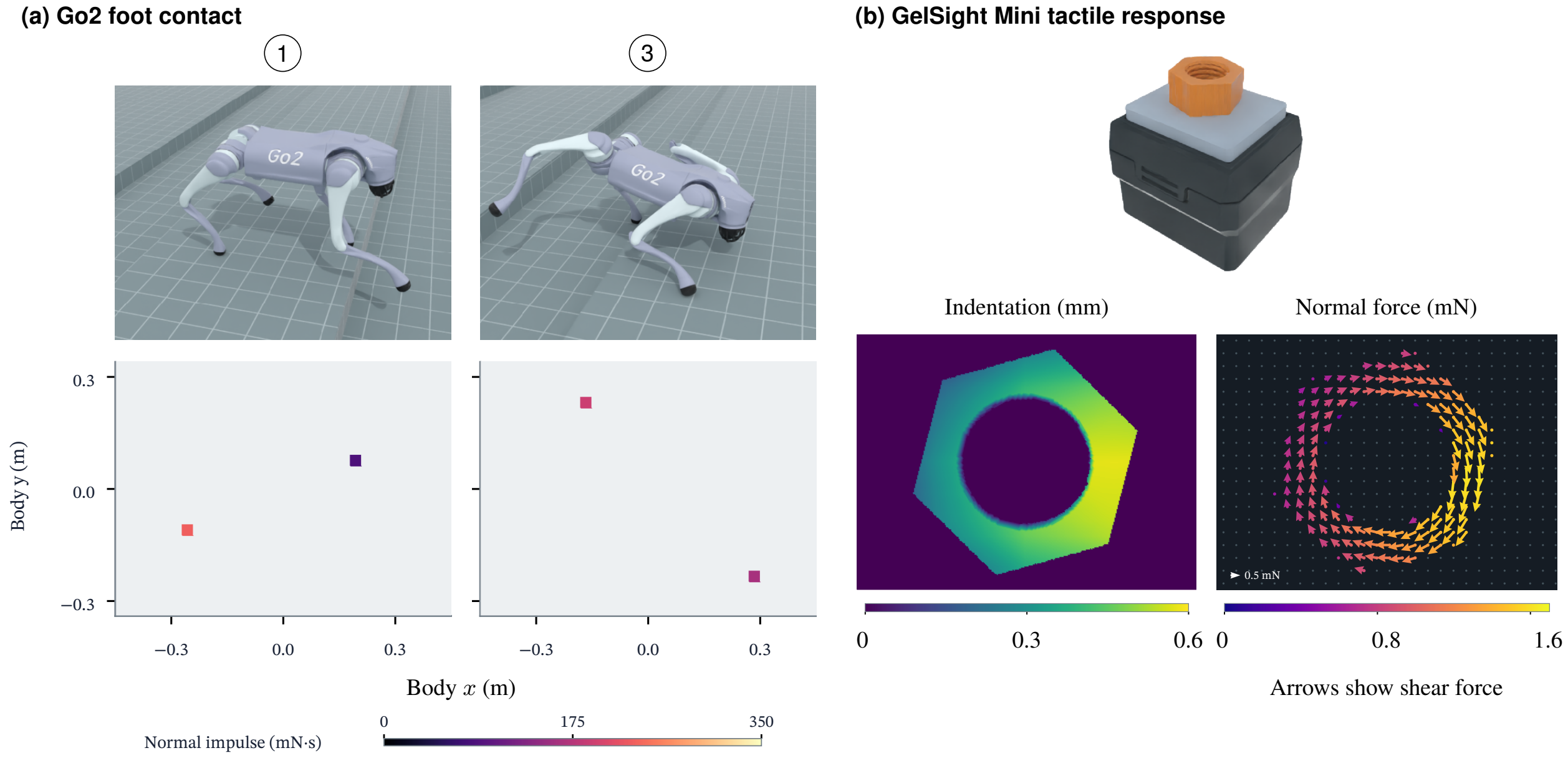

EmbodiChain exposes visual, geometric, kinematic, inertial, contact, and tactile observations through a shared batched sensor interface. Each sensor binds to a scene object or robot link with an explicit measurement frame and sampling period. Acquisition follows completed physics or rendering boundaries. Reading a scheduled sample does not advance simulation. Timestamps and validity masks identify incomplete or reset-dependent observations. \Cref{tab:simulated_sensors} groups the 14 built-in types by acquisition principle. \Cref{fig:sensor_visual_range,fig:sensor_contact_tactile} illustrate representative outputs. Appendix~\ref{sec:appendix_sensor_outputs} provides additional scenes, signal profiles, and quantitative comparisons.

\begin{table}[!htbp]
    \centering\small
    \setlength{\tabcolsep}{4pt}
    \renewcommand{\arraystretch}{1.10}
    \begin{tabularx}{\linewidth}{@{}>{\raggedright\arraybackslash}p{2.4cm}>{\raggedright\arraybackslash}p{4.4cm}L@{}}
        \toprule
        \textbf{Measurement family} & \textbf{Built-in types} & \textbf{Acquisition and outputs} \\
        \midrule
        Visual & Camera, StereoCamera & Calibrated image channels; paired views and depth-derived disparity. \\
        Kinematic and inertial & JointEncoder, FrameTransform, PVA, IMU & Joint and frame state; mounted-point motion, acceleration, and specific force. \\
        Geometric range & TerrainScan, RayLidar, RayDepthCamera & First-hit ray queries; ranges, positions, hit masks, and optical-axis depth. \\
        Contact and force & ContactSensor, ContactResultant, ContactGrid, JointWrench & Native contact or joint reports; geometry, available impulses, spatial distributions, and resultant loads. \\
        Tactile & TactileIndentation & Geometric indentation with optional synthetic RGB, modeled normal/shear loads, and marker displacement. \\
        \bottomrule
    \end{tabularx}
    \caption{Sensor families and their measurement models. VLP16 is a RayLidar preset. Available outputs depend on geometry, solver and renderer capabilities, and enabled fields; modeled tactile loads and native contact forces have distinct meanings.}
    \label{tab:simulated_sensors}
\end{table}

\paragraph{Visual and geometric perception.}
Camera generates aligned RGBA color, depth, instance labels, surface normals, and per-pixel positions. The W1 Pro example in \cref{fig:sensor_visual_range}(a) shows complementary views of one interaction: color records appearance, instance labels separate objects, depth locates surfaces, and normals describe their orientation. StereoCamera additionally supplies calibrated paired views and ideal disparity $d=f_x b/z$, using horizontal focal length $f_x$, baseline magnitude $b$, and positive depth $z$; this quantity is derived geometrically rather than estimated by image matching. Gaussian output support remains rendering-path dependent and does not imply compatibility with every channel or stereo configuration.

TerrainScan, RayLidar, and RayDepthCamera share geometric first-hit queries over selected collision shapes or visual meshes. Their ray patterns provide a local terrain grid, angular ranges, or pinhole depth, respectively (\cref{fig:sensor_visual_range}(b,c)). Target poses track scene motion, and the query can run with image rendering disabled. RayDepthCamera distinguishes radial range from optical-axis depth. The VLP16 preset supplies nominal 16-channel elevations and a configurable azimuth span up to $360^\circ$; optical intensity and rolling acquisition are outside this instantaneous query model.

\paragraph{Kinematic and inertial measurements.}
JointEncoder samples ordered joint positions and velocities; FrameTransform reports $T_{\mathrm{source}}^{-1}T_{\mathrm{target}}$ with configured offsets. PVA reads mounted-point pose and velocity, including the rotational contribution to point motion, and normally estimates acceleration from successive completed samples. IMU expresses angular velocity and specific force in the sensor frame, $f_s=R_{ws}^{\mathsf{T}}(a_w-g_w)$. Initialization and reset invalidate acceleration until sufficient history is available; qualified solver configurations can alternatively provide native acceleration. Joint/frame consistency and PVA--IMU comparisons are detailed in Appendix~\ref{sec:appendix_sensor_kinematic}.

\paragraph{Contact and force measurements.}
ContactSensor filters native contact reports and retains geometry and available impulse components. ContactGrid maps these measurements onto a local spatial grid, as illustrated by the changing foot-contact pattern in \cref{fig:sensor_contact_tactile}. ContactResultant reduces signed normal and friction impulses over their represented duration to obtain forces; optional histories preserve contact events, peaks, and airborne intervals. JointWrench separately reads the parent-on-child reaction in the sensor frame. These outputs require the corresponding native quantities and complete acquisition: geometric contact alone does not establish force. The MPM composition exposes final-substep material and rigid reaction impulses through a separate interface, rather than generic contact reports or net articulated feedback. Full contact-force traces and wrist-load comparisons appear in Appendices~\ref{sec:appendix_sensor_contact} and~\ref{sec:appendix_sensor_wrench}.

\paragraph{Tactile transduction.}
TactileIndentation probes overlap with closed, consistently oriented meshes to construct an indentation-depth grid. An optional calibrated response maps depth slopes to synthetic RGB. An elastic model estimates normal load, friction-limited shear, and marker displacement from indentation and relative tangential motion. In the GelSight Mini example in \cref{fig:sensor_contact_tactile}(b), the nut leaves a hexagonal imprint with a peak indentation of $0.58\,\mathrm{mm}$. The modeled normal force and shear magnitude peak at $1.62\,\mathrm{mN}$ and $0.97\,\mathrm{mN}$ per taxel, respectively. These loads are distinct from native solver measurements. When the collision pipeline exposes hydroelastic contact surfaces, a separate interface projects them onto the pad. Appendix~\ref{sec:appendix_sensor_tactile} compares the load distributions for four object shapes.

\Needspace{24\baselineskip}
\subsubsection{GS-World: A Composable Neural Simulator Abstraction}\label{sec:gsworld_integration}

\begin{figure}[H]
    \centering
    \includegraphics[width=\linewidth]{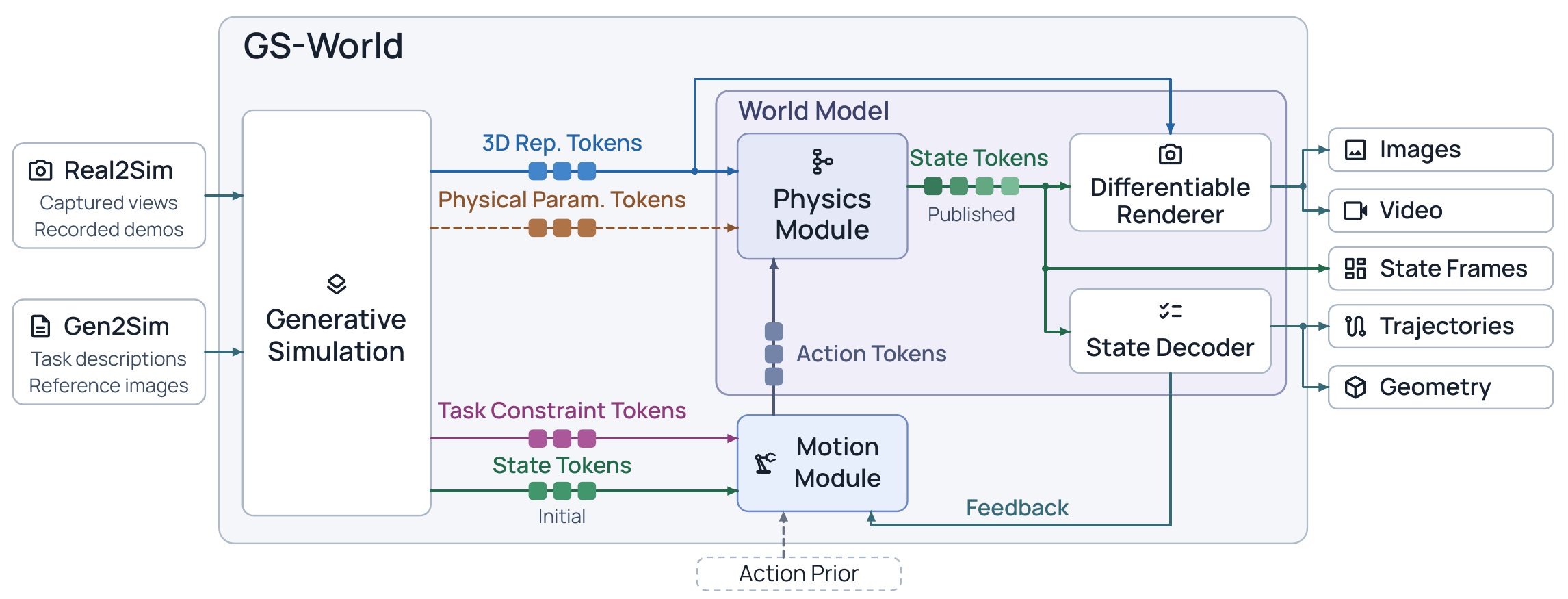}
    \caption{GS-World architecture in \method, adapted from \citet[Fig.~2]{GS-World}. The World Model groups the Physics Module, Differentiable Renderer, and State Decoder. Published states are available directly as state frames and through rendering and field decoding. Dashed arrows indicate optional inputs.}
    \label{fig:gsworld_architecture}
\end{figure}

GS-World~\citep{GS-World} defines a composable neural simulator abstraction within \method. \Cref{fig:gsworld_architecture} uses token notation to describe the representations exchanged between modules. The current interfaces carry these representations as scene descriptions, physical parameters, task references, control tensors, and structured state frames.

\paragraph{Generative Simulation.}
In \method, Generative Simulation (\cref{sec:gen_sim}) provides the scene and task preparation stage corresponding to the Multi-Modal Generative Module in the GS-World proposal~\citep[Fig.~2]{GS-World}. It prepares scenes and task specifications from Real2Sim and Gen2Sim inputs. A deployment binds them to the 3D representations, physical parameters, task constraints, and initial state required by the selected modules. Deployments can also supply these inputs directly. Atlas links reconstruction and generation through camera-conditioned view synthesis. Atlas-3D also predicts depth and Gaussian splats~\citep[Sec.~4.3]{atlasteam2026atlas}. SceneSmith combines scene layout, asset synthesis and retrieval, and physical property estimation for simulation-ready scenes~\citep{pfaff2026scenesmith}. PhysDreamer uses video generation priors to estimate material fields for elastic objects~\citep{zhang2024physdreamer}. These works illustrate how visual scene representations and physical inputs can be prepared by complementary methods before binding them to a simulator.

\paragraph{Motion and physics.}
The Motion Module uses Task Constraint Tokens, such as goal poses and waypoints, and state feedback to generate control commands, optionally guided by an Action Prior. A policy model can replace the Motion Module together with its optional Action Prior by mapping observations and task references directly to commands with the same drive semantics. The Physics Module advances an execution or prediction branch. Each accepted step publishes a state frame containing a state value, a stream identifier, a step index, and physical time. The two branches may use different physics implementations with compatible commands, coordinate frames, units, and timing.

\paragraph{Rendering and decoding.}
The Differentiable Renderer uses the 3D representation, a published state, and camera parameters to produce images, which can be collected into video. The State Decoder reads available fields for feedback and evaluation, including poses and geometry. Recording decoded values across steps yields a trajectory. Rendering and decoding preserve the source frame's identity. Image-based optimization requires a mapping from state to render inputs that preserves gradients. Backpropagation to actions also requires compatible derivatives through the dynamics and control path (\cref{sec:reinforcement_learning,sec:neural_dynamics}).

\paragraph{Current implementations.}
The current configuration uses the Neural Motion Generator (NMG)~\citep{yang2026nmg} for motion, the unpublished Neural Dynamics Model (NDM) for physics, and DexSim's differentiable 3DGS for rendering (\cref{sec:dexsim_rendering}).
\Cref{sec:eval_gsworld} evaluates this composition in two tabletop tasks.

\subsection{Embodied Interaction and Task Execution}\label{sec:execution_stack}\label{sec:embodichain_details}

\begin{figure}[!htbp]
    \centering
    \includegraphics[width=\linewidth]{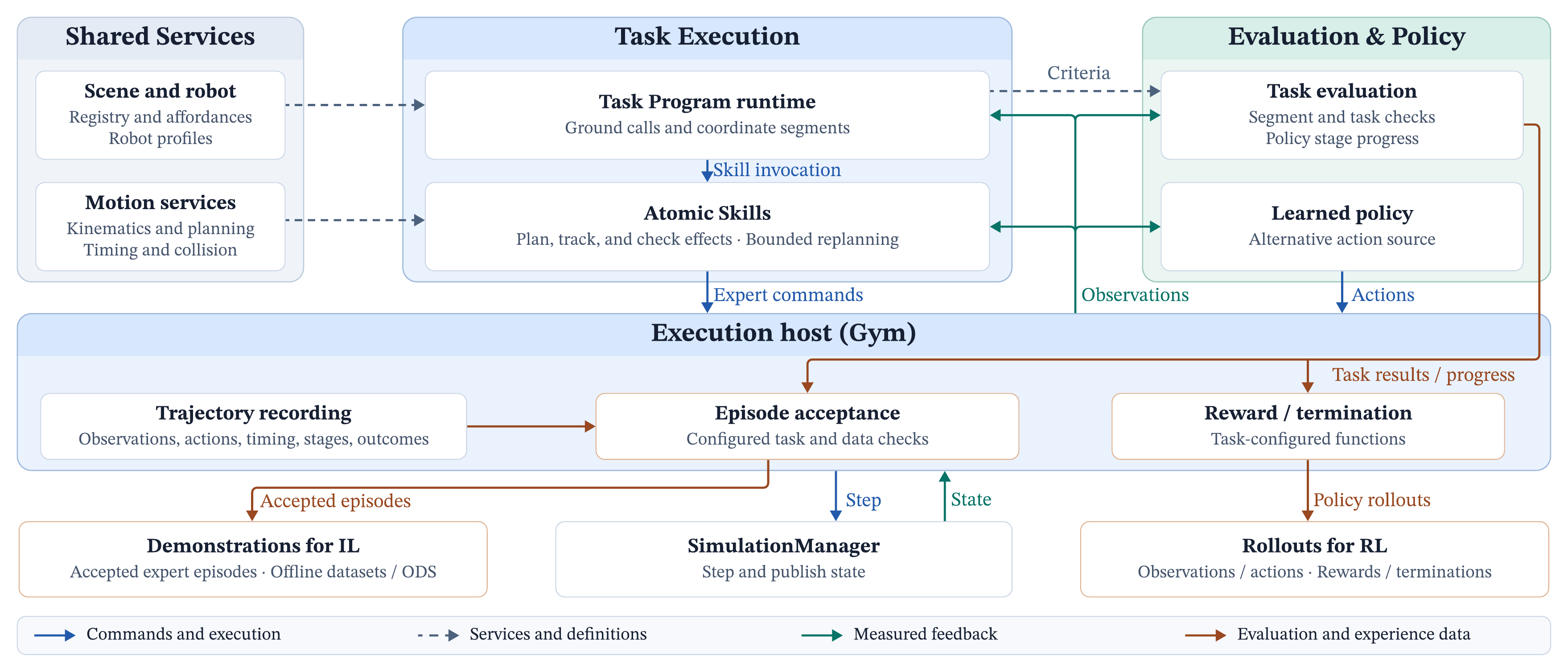}
    \caption{Task execution and experience production. Expert commands and policy actions drive the same simulated environment. Measured progress informs episode acceptance, rewards, and termination. Accepted demonstrations enter offline datasets or reach the learner through Online Data Streaming (ODS). Policy rollouts retain observations, actions, rewards, and termination signals. Brown arrows trace evaluation results and recorded experience.}
    \label{fig:execution_stack}
\end{figure}

Embodied interaction links a robot's actions to measurable changes in its environment. In \method, a shared spatial representation of the robot and surrounding objects guides motion planning (\cref{fig:execution_stack}). Atomic Skills coordinate arm and gripper motions and use feedback to verify the effects of each monitored interaction. Task Programs compose these skills and specify when each stage can advance.

Task and motion planning combines symbolic goals with continuous feasibility queries, as in PDDLStream~\citep{garrett2020pddlstream}. Code as Policies expresses procedures through perception and control APIs, while SayCan uses skill feasibility to guide language-conditioned selection~\citep{liang2023codepolicies,ichter2023saycan}. In \method, Task Programs separate skill composition and outcome criteria from the robot-specific motions that realize them.

Expert demonstrations and policy rollouts share the same task criteria. Each recording pairs actions with observations and outcomes. Accepted demonstrations can be stored for offline training or delivered through Online Data Streaming (ODS), which allows imitation learning to proceed while simulation generates further demonstrations (\cref{sec:ods}).

\Needspace{8\baselineskip}
\subsubsection{Object Abstraction and Scene Representation}\label{sec:simulation_runtime}\label{sec:task_scene_binding}

\paragraph{Objects and robot state.}
\method groups object states into batches indexed by environment. Rigid bodies are described by their poses and velocities, and articulated systems additionally by their joint positions and velocities. Robot joints form control groups for individual arms and grippers. The same environment index identifies the corresponding nodal states of deformable bodies, segment poses of cables, and particle positions and velocities of fluids.

\paragraph{Scene composition.}
Reusable scene fragments describe objects and named reference frames in local coordinates. Placing a fragment in a scene transforms its objects and reference frames together, preserving their relative poses. For example, moving a tray during scene construction also moves any placement targets defined in its frame. The same representation supports scene variations in \cref{sec:domain_expansion}.

\paragraph{Geometry-based grasp pose generation.}
An object's surface geometry determines where a parallel-jaw gripper can make contact. Ray casting samples surface points and normals, then searches along or near each normal for an opposing contact. Candidate pairs must satisfy normal alignment and jaw opening constraints.

The contact pair \((\mathbf p_1,\mathbf p_2)\) defines the grasp center \(\mathbf c\), opening \(w\), and closing axis \(\mathbf x\). A sampled approach direction \(\mathbf a\) nonparallel to \(\mathbf x\) completes the grasp frame \((R,\mathbf c)\),
\begin{equation}
    \begin{aligned}
        \mathbf c &= \tfrac{1}{2}(\mathbf p_1+\mathbf p_2), &
        w &= \lVert\mathbf p_2-\mathbf p_1\rVert_2, &
        \mathbf x &= (\mathbf p_2-\mathbf p_1)/w, \\
        \mathbf y &= \frac{\mathbf a\times\mathbf x}{\lVert\mathbf a\times\mathbf x\rVert_2}, &
        \mathbf z &= \mathbf x\times\mathbf y, &
        R &= [\,\mathbf x\;\mathbf y\;\mathbf z\,].
    \end{aligned}
    \label{eq:grasp_contact_frame}
\end{equation}
The approach axis \(\mathbf z\) is the normalized projection of \(\mathbf a\) onto the plane orthogonal to \(\mathbf x\).

The closing axis must be nearly perpendicular to the desired unit approach direction \(\mathbf a_0\). After duplicate suppression and optional collision checks with the open gripper, candidates are ranked by angular deviation and distance to the selected region's center \(\mathbf m\). The cost of candidate \(i\) is
\begin{equation}
    J_i = \lambda\,\frac{\left|\arccos(\mathbf x_i^\top\mathbf a_0)-\pi/2\right|}{\pi/2}
    +(1-\lambda)\,\frac{d_i}{\max(\varepsilon,\max_j d_j)},
    \qquad d_i=\lVert\mathbf c_i-\mathbf m\rVert_2,
    \label{eq:grasp_candidate_cost}
\end{equation}
where \(\lambda\in[0,1]\) weights angular deviation and \(\varepsilon>0\) prevents division by zero. Lower costs indicate preferred grasps. Calibration maps each selected pose to the tool frame. Reachability, path clearance, and grasp retention require separate checks.

\paragraph{Scene state and physical validation.}
Geometric checks screen candidate layouts before simulation. During settling, velocity measurements indicate whether the objects have come to rest. Changes in layout require updated collision geometry and observations before replanning. During execution, each control interval may span several physics steps, and sensors sample the resulting state at their configured rates (\cref{sec:simulated_sensors}). Selected rigid and articulated states can be restored within the same simulation if the scene topology and environment selection match. Solver history and task progress require separate handling.

\subsubsection{Motion Generation and Atomic Skills}\label{sec:robot_motion}\label{sec:atomic_skills}

\paragraph{Kinematics and motion generation.}
A grasp pose specifies where the gripper must arrive, but several arm configurations may realize it. \method solves inverse kinematics (IK) for batches of targets using geometric methods that exploit the kinematic chain~\citep{ssik2026,elias2025ikgeo} or iterative methods that reduce pose error through the Jacobian. Among configurations that satisfy joint limits and forward kinematics checks, the solver can favor proximity to a reference configuration or high manipulability.

The approach path depends on the surrounding geometry. Collision-aware planning~\citep{sundaralingam2023curobo,curobov2fast2026} can route the arm around obstacles, while Cartesian interpolation can prescribe a straight final approach through successive IK solutions. The Neural Motion Generator (NMG)~\citep{yang2026nmg} uses a robot-specific feedback policy to generate joint commands from the current state and an ordered sequence of joint or Cartesian goals. Interpolated and learned motions require separate collision checks.

\paragraph{Trajectory parameterization.}
For a fixed joint path \(\mathbf q(s)\), a monotone time law \(s(t)\) determines the speed of traversal~\citep{pham2018toppra}. With primes denoting derivatives with respect to path progress \(s\), joint velocities and accelerations satisfy
\[
    \dot{\mathbf q}=\mathbf q'(s)\dot s,
    \qquad
    \ddot{\mathbf q}=\mathbf q''(s)\dot s^2+\mathbf q'(s)\ddot s.
\]
On a curved path, the term \(\mathbf q''(s)\dot s^2\) can limit the admissible speed even when \(\ddot s=0\). Sampling the timed trajectory at the control rate yields reference commands for each phase of a skill. \Cref{sec:eval_toolkit} evaluates IK, motion generation, and timing separately.

\begin{figure}[!htbp]
    \centering
    \includegraphics[width=.9\linewidth]{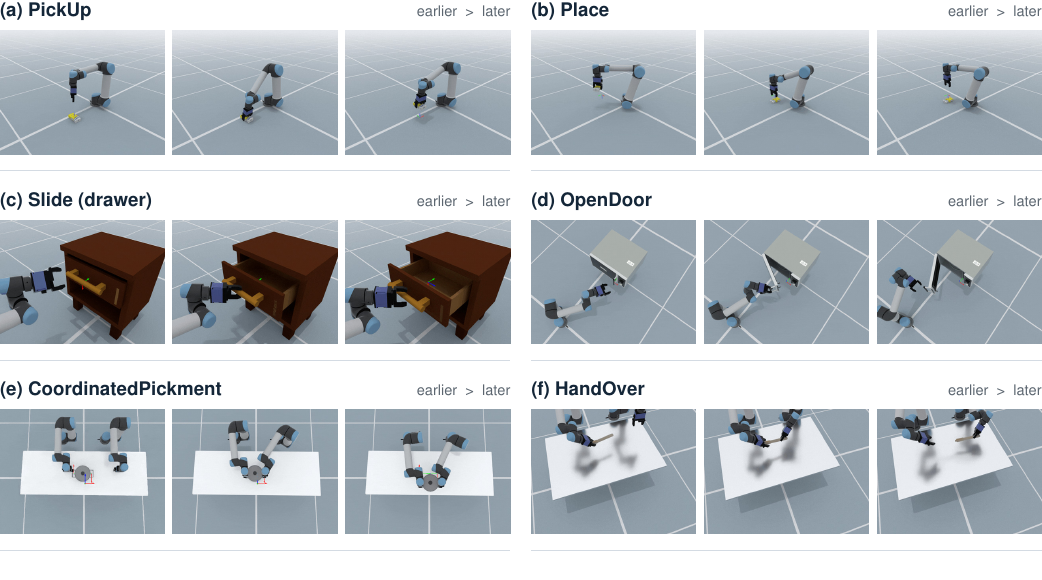}
    \caption{Atomic Skills for (a,b) pickup and placement, (c,d) prismatic and revolute joint motion, and (e,f) coordinated pickup and handover. Each triplet shows three frames in temporal order from one demonstration. Frame spacing varies by clip.}
    \label{fig:atomic_skill_gallery}
\end{figure}

\paragraph{Atomic Skills and interaction planning.}
An Atomic Skill coordinates arm and gripper motions to achieve a physical effect. In a bimanual handover, the receiving arm must grasp the object before the other arm releases it. This ordering is shared across compatible robots, while their kinematics and controllers determine the individual trajectories. \Cref{fig:atomic_skill_gallery} illustrates representative interactions. \Cref{tab:kinematic_solver_catalog,tab:motion_planner_catalog,tab:atomic_skill_catalog} summarize the available methods and skills.

In Real2Sim, \emph{DemoSkill} turns a recorded demonstration into a single Atomic Skill by associating motion phases with scene objects, reference frames, and key events. For example, when the same object is repositioned on a table, an approach defined in its local frame can be translated and rotated in yaw within prescribed limits. Inverse kinematics updates the arm trajectory while preserving reference timing and gripper positions. Measured contacts and relative poses provide evidence for the specified events and final outcome (\cref{sec:gen_sim}).

\paragraph{Feedback and adaptive execution.}
Offline planning uses the expected outcome of one phase to prepare the next. During verified execution, observations must confirm each required effect. In a handover, the receiving arm can begin delivery once the object has detached from the releasing gripper. Tracking errors or changes in target or obstacle geometry can trigger replanning, whereas the expected motion of a grasped object alone does not. The skill replans from the measured state while its prerequisites hold and attempts remain. The Task Program coordinates recovery across skills (\cref{sec:task_program}).

\FloatBarrier
\subsubsection{Task Program: Declarative Composition, Execution, and Evaluation}\label{sec:task_program}\label{sec:task_parallel_expansion}\label{sec:task_execution_evaluation}

\paragraph{Declarative task representation and compilation.}
Task Program is a typed, declarative domain-specific language (DSL) that separates task logic from robot-specific motion. A program refers to robots and objects by role and groups Atomic Skill calls into segments with explicit completion criteria.

\begin{figure}[!htbp]
    \centering
    \includegraphics[width=\linewidth]{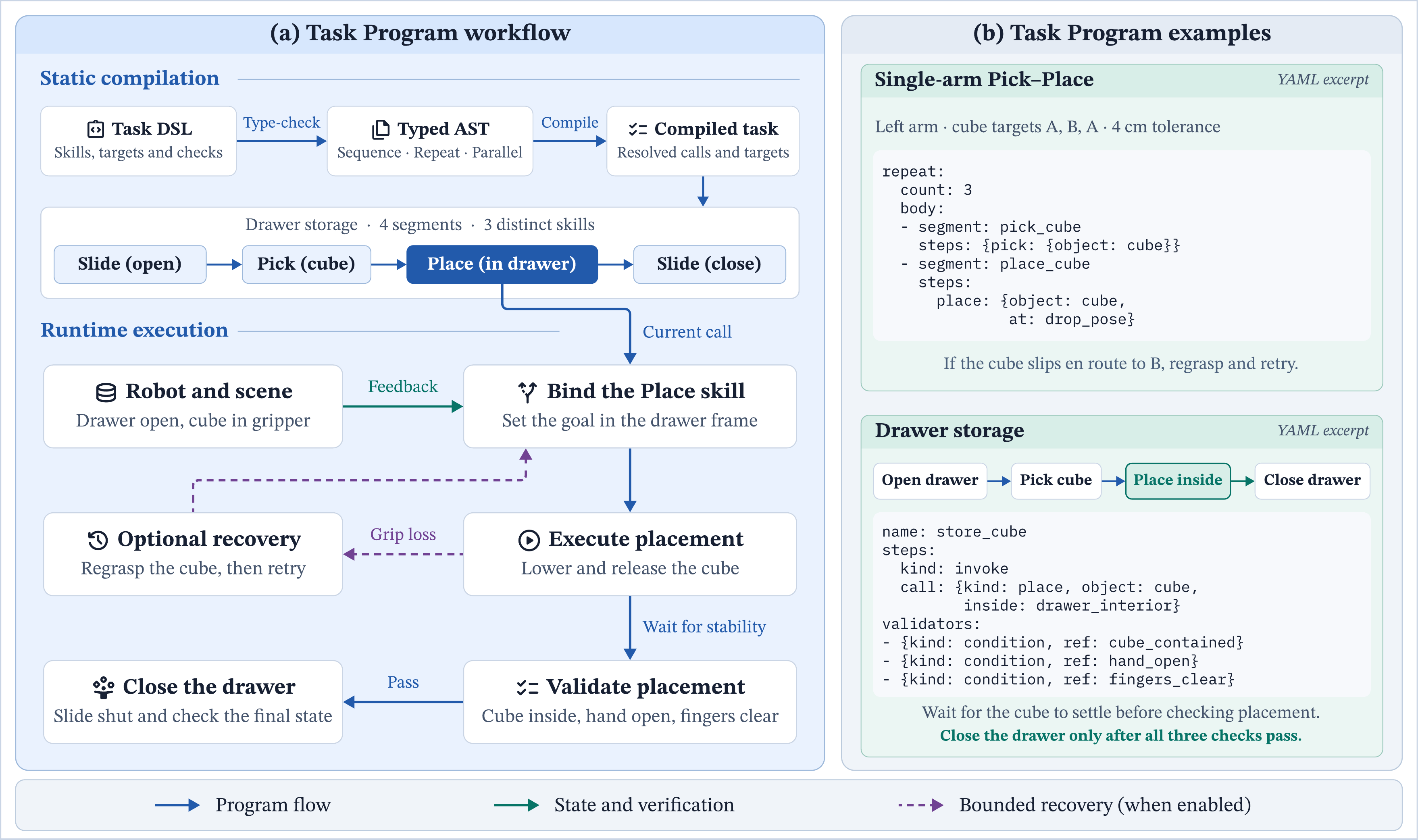}
    \caption{Task Program compilation and execution. (a) The highlighted \texttt{Place} call links the compiled drawer sequence to runtime binding, execution, and validation. Dashed arrows show optional recovery, disabled in the illustrated drawer configuration. (b) YAML excerpts illustrate bounded repetition and the checks required before the drawer can close.}
    \label{fig:task_program_execution}
    \label{fig:task_evidence_brief}
\end{figure}

The front end converts YAML shorthand into a typed abstract syntax tree (AST) with sequences, bounded repetitions, and parallel branches. The compiler resolves references and expands loops. In \cref{fig:task_program_execution}, three pick-and-place iterations yield six segments with placement targets A, B, and A. The four-segment drawer program calls \texttt{Slide} with different joint targets before and after \texttt{Pick} and \texttt{Place}.

\paragraph{Runtime grounding and state propagation.}
Bindings map roles to scene entities, affordances, and robot control groups. After checking skill and monitor availability, the runtime grounds each call using the current scene and the effects of earlier calls. For instance, \texttt{Place} requires the gripper to hold the cube. The drawer configurations carry this expected effect of \texttt{Pick} forward as a projected state and check observed outcomes at segment boundaries. Under verified execution, a grasp monitor must confirm the grasp before the runtime records the cube as held.

The runtime resolves \texttt{inside: drawer\_interior} in the current drawer frame. Let \(T_{AB}\) map coordinates from frame \(B\) to frame \(A\). For a rigid grasp, the desired object pose \(T^{\star}_{WO}\) in the world frame and the end-effector pose \(T_{OE}\) in the object frame determine the end-effector goal
\[
    T^{\star}_{WE}=T^{\star}_{WO}\,T_{OE}.
\]
Moving the drawer changes \(T^{\star}_{WO}\). A different grasp changes \(T_{OE}\). Both are resolved from the same \texttt{Place} call.

\paragraph{Feedback-driven execution and recovery.}
Recovery-aware task graphs such as AgentChord make corrective transitions explicit~\citep{agentchord2026}. The runtime described here uses observed effects and configured retry policies to decide when an interaction must be repeated or replanned.
An Atomic Skill can replan its trajectory while its prerequisites hold (\cref{sec:atomic_skills}). Losing the cube invalidates the prerequisite for \texttt{Place}. When the skill requests recovery and the execution policy allows it, the runtime inserts a new \texttt{Pick} at the observed cube pose before retrying \texttt{Place} (\cref{fig:task_program_recovery}). If the grasp remains confirmed, the runtime can retry placement directly.

Only affected environments retry. They rejoin the batch at a synchronization point or fail when their recovery budgets are exhausted. Within an environment, parallel branches must use disjoint resources, share a control schedule, and produce compatible state updates. Branches cannot be nested. The system checks command conflicts before execution. Collision avoidance requires a separate geometric check.

\paragraph{Unified task evaluation.}
Within a skill, a phase check permits the next motion. At a segment boundary, execution and all declared checks must succeed. For drawer storage, the evaluator waits for the cube to settle and checks that all eight corners lie inside the drawer, the gripper is open, and both fingers are clear of the cube. Only then can the final \texttt{Slide} begin. Once the program ends, the evaluator checks that the drawer is closed and all three placement conditions still hold. Missing observations leave the corresponding conditions unresolved.

Generative Simulation applies the same task criteria to expert executions across scene and motion variants (\cref{sec:domain_expansion}). Accepting a successful episode for imitation learning also requires data-quality checks. Storage is confirmed separately. For learned policies, the evaluator tracks completed stages and conditions that still hold. These measurements inform rewards and termination, while the learning objective sets reward weights and shaping terms (\cref{sec:learning_infrastructure}).

\FloatBarrier

\subsection{Generative Simulation for Task Construction and Experience Expansion}\label{sec:gen_sim}

Generative Simulation in \method separates the specification of a task from its instantiation in a simulated world. The specification fixes the intended outcome, object roles, and required events. Each instance binds a candidate procedure to a scene, a robot, and an initial state. This separation allows the same objective and evaluation criteria to govern repeated trials while the runtime adapts motions to each instance and measures their effects in DexSim.

\subsubsection{Real2Sim and Gen2Sim Settings}\label{sec:gensim_settings}

In \emph{Real2Sim}, observations constrain the simulated counterpart of a particular scene or interaction. Calibration determines which poses, distances, and events can be compared with the source. Reconstruction methods recover interactive environments from observations~\citep{rialto2024,real2gym2026}, infer physical properties and initial states~\citep{chen2026agenticreal2sim}, and assess whether the resulting environments can be reset and executed~\citep{liu2026robouniverse}.

In \emph{Gen2Sim}, instructions and optional visual references constrain scene content, spatial relations, and task outcomes. Multiple layouts and procedures can satisfy the same specification. Prior approaches generate task programs and training environments~\citep{wang2024gensim,wang2024robogen}, impose physical constraints on scene synthesis~\citep{yang2024physcene}, and use agent feedback to refine scenes and curricula~\citep{pfaff2026scenesmith,xia2026sage,kang2026simworldstudio}.

The distinction depends on the constraints imposed by the source (\cref{tab:gensim_sources}). An image can constrain the reconstruction of a specific configuration or specify a set of admissible objects and relations.

\begin{table}[!htbp]
    \centering\small
    \setlength{\tabcolsep}{4pt}
    \renewcommand{\arraystretch}{1.12}
    \begin{tabularx}{\linewidth}{@{}>{\raggedright\arraybackslash}p{1.68cm}LLL@{}}
        \toprule
        \textbf{Level} & \textbf{Real2Sim} & \textbf{Gen2Sim} & \textbf{Shared representation or check} \\
        \midrule
        Asset & Observed geometry, scale, and available joint information & Geometry and articulation consistent with the requested object & Visual and collision geometry, physical properties, and their sources \\
        \addlinespace[2pt]
        Scene & Observed poses, support relations, and camera alignment & A layout satisfying the specified object roles and spatial relations & Named entities, reference frames, and an initial state for simulation \\
        \addlinespace[2pt]
        Motion & Recorded poses, gripper signals, and event times where available & Planned motions or skill sequences satisfying the instruction & A procedure or trajectory with explicit robot and object bindings \\
        \addlinespace[2pt]
        Evaluation & Agreement with the recorded scene or interaction where measurable & Compliance with the requested task and generation constraints & Measured task outcomes and the evidence for each decision \\
        \bottomrule
    \end{tabularx}
    \caption{Real2Sim and Gen2Sim constraints at each stage of task construction. Both settings require physical execution to establish task success. A single task can draw on both sources.}
    \label{tab:gensim_sources}
\end{table}

A task can combine reconstructed and synthesized assets, scenes, and motions. Each component retains its source, coordinate frame, and transformations. Object-relative constraints can then be transferred across layouts, subject to renewed feasibility checks.

\subsubsection{Composable Generation Engines and Agent Orchestration}\label{sec:gensim_orchestration}

\begin{figure}[!htbp]
    \centering
    \includegraphics[width=\linewidth]{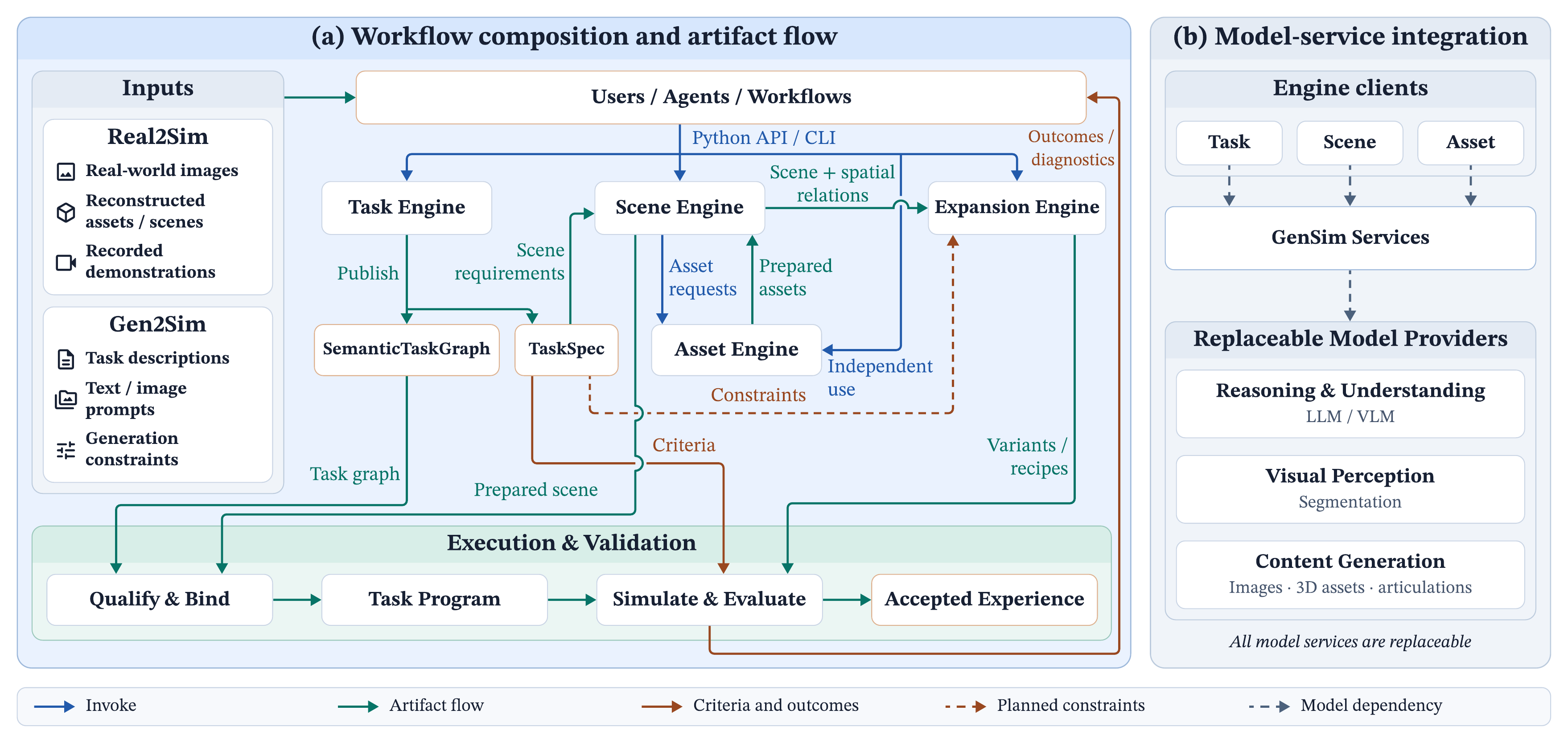}
    \caption{Generative Simulation in \method. (a) Callers compose four engines. The runtime binds a task graph to a scene and robot, then returns measured outcomes and diagnostics. The dashed arrow denotes planned propagation of expansion constraints. (b) GenSim Services maps engine requests to compatible model providers.}
    \label{fig:gensim_workflow}
\end{figure}

Coding agents can synthesize interaction programs and revise them using simulation feedback~\citep{wang2026demofoundry,sato2026orcas}. \Cref{fig:gensim_workflow} shows how \method supports this process. A user, agent, or scripted workflow invokes the generation engines through a common Python or command-line interface. The caller chooses which plans and scenes to reuse. Four engines construct and vary task instances, drawing on a shared layer of model services.

\paragraph{Task objectives and candidate procedures.}
The Task Engine represents the objective in a \emph{TaskSpec} that specifies object roles, goals, and ordered milestones. A \emph{SemanticTaskGraph} encodes a candidate procedure through skill calls, resource assignments, and dependencies. Structural checks determine whether the graph covers the required events in the specified order. Runtime observations establish whether those events occurred. This separation allows the procedure to be revised under a fixed objective.

\paragraph{World construction and reuse.}
The Scene Engine records object identities, task roles, and spatial requirements in a \emph{Scene Blueprint}. It can prepare meshes in the context of a scene or request articulated objects from the Asset Engine. The Asset Engine also accepts independent requests to prepare imported, reconstructed, or generated objects. The Expansion Engine takes a scene, procedure, or demonstration as a reference and proposes variants that preserve selected task conditions.

\paragraph{Model services.}
The Task, Scene, and Asset Engines request capabilities such as instruction interpretation, image segmentation, and geometry reconstruction. \emph{GenSim Services} maps each capability to a model profile and a compatible provider adapter (\cref{fig:gensim_workflow}(b)). This indirection allows providers to change independently of task definitions and evaluation criteria.

\paragraph{Feedback and task refinement.}
Within a rollout, the execution policy governs recovery from observed failures (\cref{sec:task_execution_evaluation}). Between attempts, the caller can use diagnostics to revise a scene or procedure, repeat the binding checks, and execute the revised instance under the original criteria. The runtime checks each variant against the task criteria, even when it reuses an accepted procedure.

\subsubsection{From Generated Worlds to Executable Tasks}\label{sec:gensim_binding}

In both Real2Sim and Gen2Sim, an executable task instance comprises a prepared scene, a Task Program bound to a robot, and checks derived from the task specification. The specification separates the initial conditions that guide scene construction from the goals and milestones that the robot must achieve during execution.

\paragraph{Simulation-ready world construction.}
The Asset Engine aligns visual and collision geometry in a common coordinate frame and records the scale and physical properties of each object. Estimated parameters, such as friction, remain modeling assumptions. For articulated objects, single-view reconstruction can provide candidate part geometries and joint definitions~\citep{liu2026pact}. The Scene Engine uses the Scene Blueprint to place objects and preserve their identities and support relations. Geometric checks detect intersections, settling tests assess stability, and reachability queries screen targets for the selected robot. These checks distinguish geometric plausibility from readiness for interaction~\citep{li2026robosimready}.

\begin{figure}[!htbp]
    \centering
    \includegraphics[width=.94\linewidth]{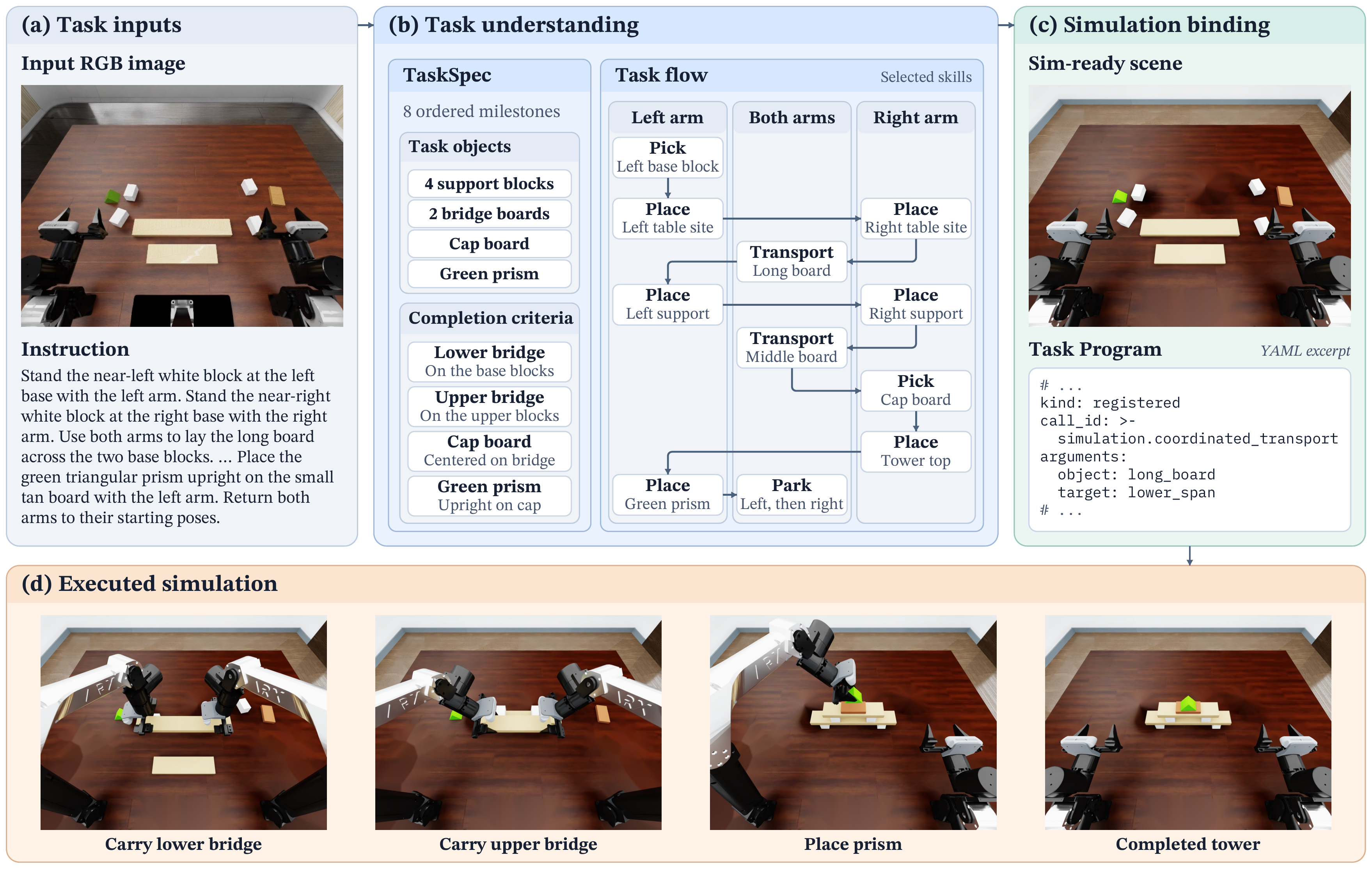}
    \caption{Gen2Sim on RoboDojo Build Tower (task~06). (a,b) The image and instruction determine the pieces and assembly order. (c,d) The program assigns both ARX5 arms to carry the long board across the supports placed earlier. See Appendix~\ref{sec:asset_credits} for the input source.}
    \label{fig:gensim_tower_pipeline}
\end{figure}

\paragraph{Semantic grounding and embodiment binding.}
Grounding maps object roles and spatial targets to scene entities, affordances, and reference frames. Embodiment binding maps the manipulator roles in the SemanticTaskGraph to available arms, grippers, and controllers. Before compiling the graph into a Task Program, the system checks that each call has the required objects, resources, and capabilities (\cref{sec:task_program}). Across compatible embodiments, the goals and call dependencies can remain fixed while the resource assignments and motion plans change. In RoboDojo Build Tower (\cref{fig:gensim_tower_pipeline}), the instruction sets the assembly order. The task graph assigns both ARX5 arms to carry the long board only after the supports are in place.

\begin{figure}[!htbp]
    \centering
    \includegraphics[width=.94\linewidth]{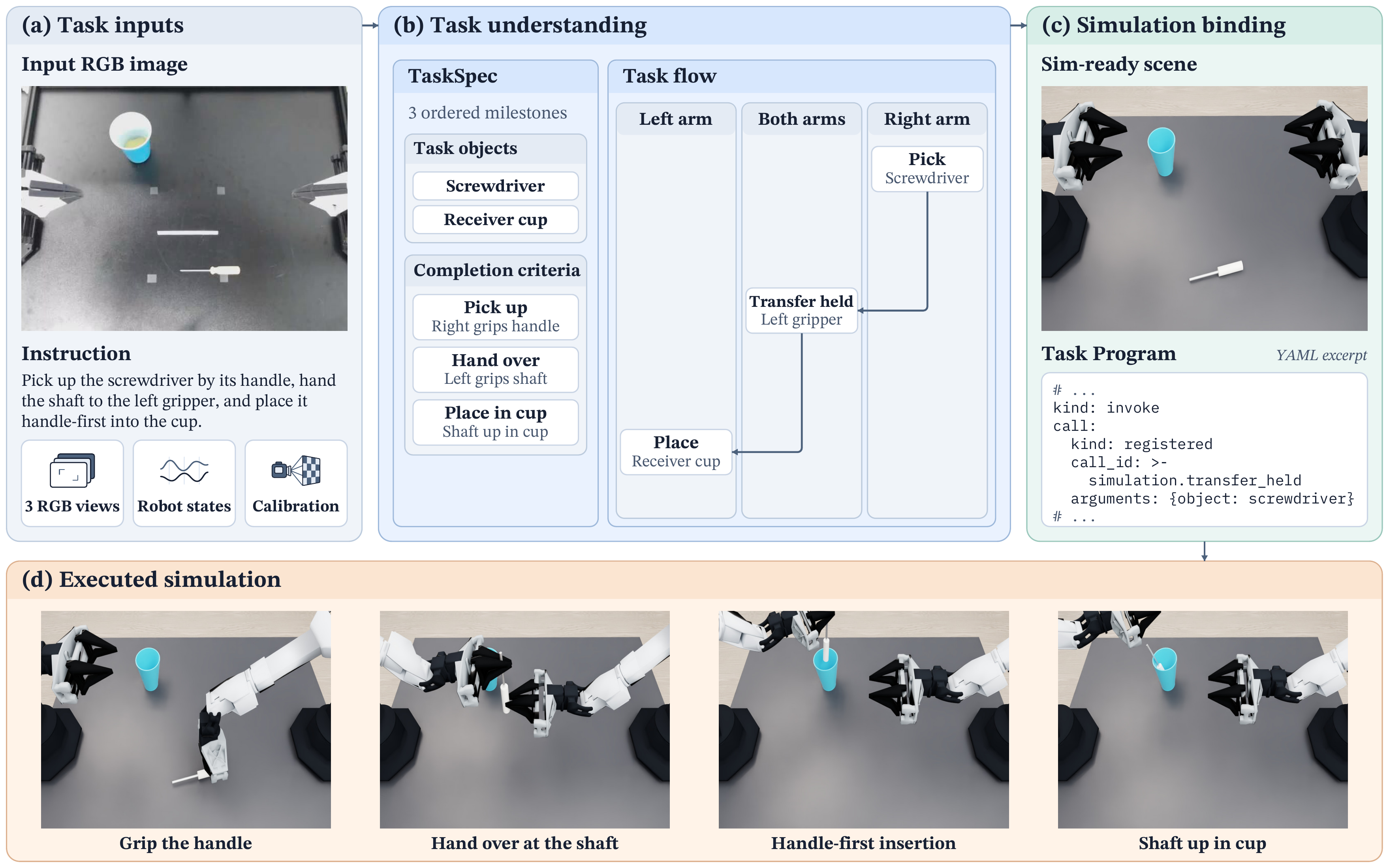}
    \caption{Real2Sim on the ALOHA Static handover (episode~0). (a,b) Three calibrated views and synchronized robot states guide reconstruction. (c,d) The left gripper grasps the shaft before the right releases the handle, then places the tool handle first in the cup. See Appendix~\ref{sec:asset_credits} for the recording source.}
    \label{fig:gensim_screwdriver_pipeline}
\end{figure}

\paragraph{Motion synthesis and demonstration adaptation.}
For planned motions, Atomic Skills resolve targets in the current scene and compute trajectories from the measured robot state. Adapting a demonstration requires aligning source and simulation frames and associating motion phases with the objects and events they involve. The adapter distinguishes recorded commands from measured joint states and tool poses inferred by forward kinematics. For supported changes in object pose, \emph{DemoSkill} adapts the object-relative approach while preserving timing and gripper commands (\cref{sec:atomic_skills}). Motion extracted from human video provides another source of trajectories~\citep{zhou2025yoto,zhou2026yotoplus}. In the ALOHA Static handover (\cref{fig:gensim_screwdriver_pipeline}), three calibrated views and synchronized robot states constrain the reconstructed motion. The receiving gripper must secure the screwdriver shaft before the other gripper releases the handle.

Agreement with an observed interaction depends on source calibration. Task success in either setting depends on the effects measured during execution (\cref{sec:eval_gen2sim,sec:eval_real2sim}).

\subsubsection{Structured Experience Expansion}\label{sec:domain_expansion}

An expansion recipe specifies which properties of a reference interaction may vary, their admissible ranges, and the conditions that every variant must satisfy. Object-relative motion adaptation and skill composition support reuse of recorded behavior~\citep{mandlekar2023mimicgen,skillgen2025} across task variations~\citep{robotwin2_2025,liu2025dexscale}. In \method, the properties that change determine which parts of the interaction can be reused and which require new measurements.

Expansion profiles and source adapters supply the restrictions for each recipe. The dashed link in \cref{fig:gensim_workflow}(a) shows the planned interface for passing constraints directly from TaskSpec.

\begin{figure}[!htbp]
    \centering
    \includegraphics[width=\linewidth]{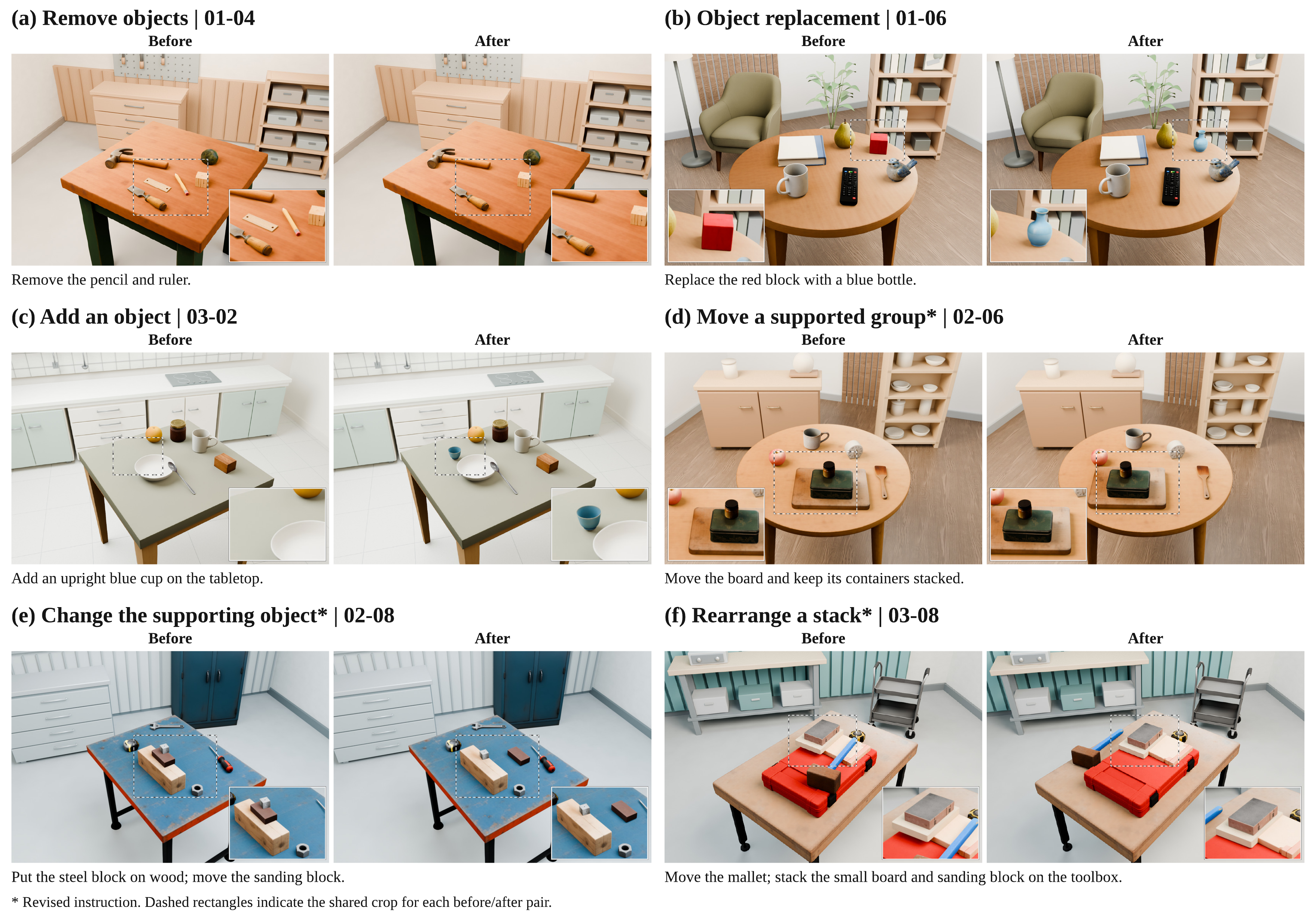}
    \caption{Instruction-guided scene edits. Each pair shows the original scene on the left and the edited scene on the right. Insets enlarge the regions marked by dashed boxes. Asterisks indicate revised instructions. These views document layout changes before task evaluation. See Appendix~\ref{sec:asset_credits} for image provenance.}
    \label{fig:scene_engine_editing}
\end{figure}

\paragraph{Asset and scene expansion.}
Asset substitution, instruction-guided editing, and layout sampling vary scene content and geometry. The layout adapter uses entity identities and support relations to preserve relative poses within jointly transformed groups. Changes to placement or geometry require renewed feasibility checks and physical execution. \Cref{fig:scene_engine_editing} illustrates how an instruction can change object placement and support relations.

\paragraph{Affordance expansion.}
An affordance specifies the admissible contacts between a robot and an object. For a rigid grasp, scene expansion can change the object's world pose \(T_{WO}\) while preserving the grasp relative to the object. Affordance expansion varies the end-effector pose \(T_{OE}\) in the object's frame (\cref{sec:task_program}). Depending on the skill, the sampler can select alternative contact points, antipodal grasps, or orientations allowed by a declared symmetry. The first branch retains the nominal or lowest-cost pose. Additional branches select geometrically distinct alternatives when available. The Atomic Skill then checks reachability and trajectory feasibility for each candidate. Simulation determines whether the interaction achieves the task objective.

\paragraph{Motion and temporal expansion.}
Even with a fixed grasp, the robot can vary its approach path, intermediate joint configurations, and timing. A trajectory template identifies phase boundaries and protected intervals. Operators perturb intermediate waypoints, exploit kinematic redundancy, or retime free motion while preserving the specified contacts. Task-space changes require inverse kinematics and replanning. When stitching segments from multiple demonstrations, the connecting motion must satisfy both global and phase-specific constraints. Geometric checks precede physical execution.

\paragraph{Appearance expansion.}
Rendering a recorded trajectory under different lighting, backgrounds, or camera viewpoints adds observations linked to the same physical episode. Each view must preserve the visibility required for supervision. If a policy acts on the modified observations, the resulting commands and states must be collected in a new rollout.

\paragraph{Physical parameter expansion.}
Mass, friction, and damping affect the response to a command. Varying any of these parameters requires a new rollout, even when the initial state and command sequence are fixed. The resulting states and contact events determine whether the original task conditions still hold.

\begin{figure}[!htbp]
    \centering
    \includegraphics[width=\linewidth]{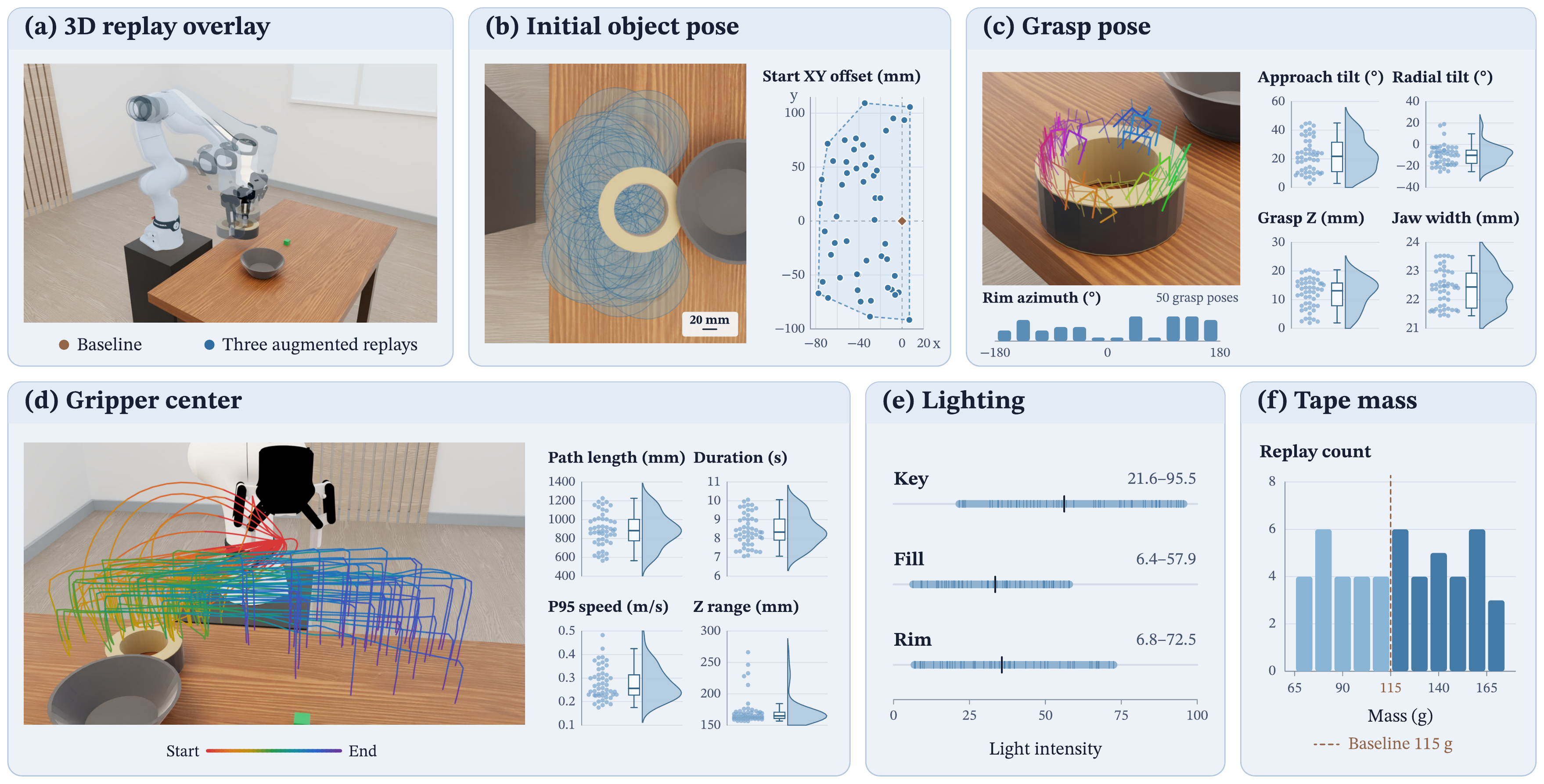}
    \caption{Compositional expansion of the DROID tape-roll task across 50 accepted rollouts. (a) The reference motion and three variants during transport. (b--d) Initial object poses, grasps around the rim, and gripper-center paths illustrate scene, affordance, and motion expansion, respectively. (e,f) Distributions of light intensity and tape mass.}
    \label{fig:gensim_tape_expansion}
\end{figure}

\paragraph{Compositional expansion.}
Compositional expansion propagates dependencies among the selected variations. For a rigid grasp, changes to the object pose $T_{WO}$ and grasp transform $T_{OE}$ jointly determine the world-frame target $T_{WE}$ (\cref{sec:task_program}). The planner resolves the new target before checking the resulting motion. The same outcome criteria apply to every combination (\cref{sec:eval_expansion}). In the DROID tape-roll demonstration~\citep{khazatsky2024droid}, the robot moves the roll to the left and lays it flat. Varying its starting pose and the grasp point on the rim changes the approach trajectory while preserving this goal (\cref{fig:gensim_tape_expansion}).

\paragraph{Validation and experience acceptance.}
The Expansion Engine filters duplicate proposals and manages the sampling budget. For each candidate, the execution host records its source, the applied variations, and the outcome of each check. Rejected candidates retain the reason for rejection. Missing observations leave the corresponding checks unresolved. The host counts feasible plans, executed attempts, accepted episodes, and confirmed writes separately. A storage retry preserves the episode identity, while a repeated rollout creates a new attempt.

Demonstrations that pass task and data-quality checks can reach learners through offline datasets or Online Data Streaming (ODS). Aligned states, applied controls, and successor states from unsuccessful attempts can still support dynamics learning (\cref{sec:learning_infrastructure}).

\subsection{Composable Infrastructure for Neural Policy and Dynamics Model Learning}\label{sec:learning_infrastructure}

\begin{figure}[!htbp]
    \centering
    \includegraphics[width=\linewidth]{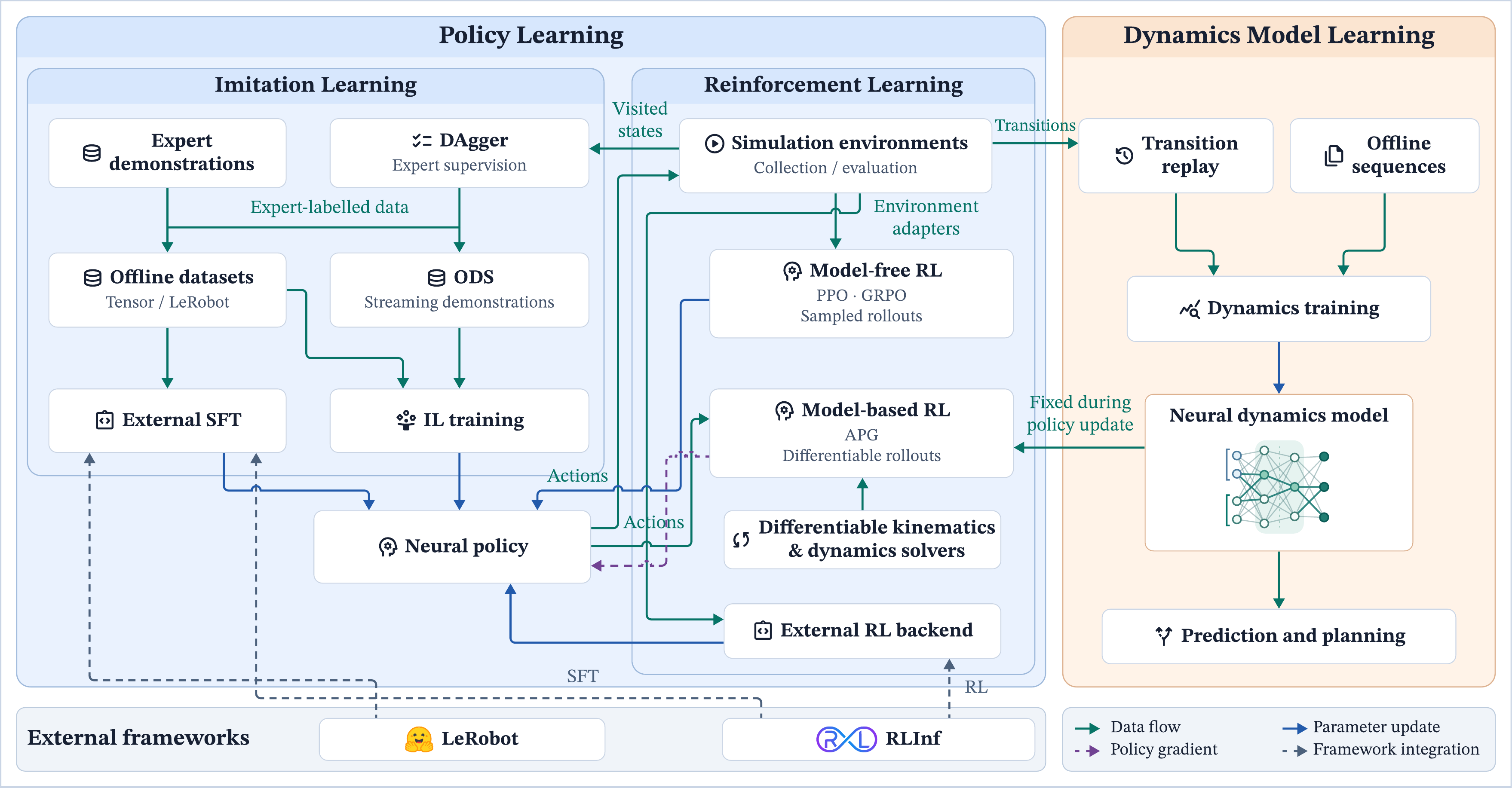}
    \caption{Policy and dynamics learning in \method. Imitation learning (left) uses demonstrations and DAgger labels. Model-free RL (center) uses sampled trajectories for PPO and GRPO updates. The model-based approach shown here computes analytic policy gradients (APG) through differentiable kinematics, dynamics solvers, or learned dynamics models. The learned model (right) is fitted to replayed transitions or offline sequences and held fixed during policy updates. The purple arrow denotes the policy gradient, and dashed gray arrows mark external framework connections.}
    \label{fig:learning_paths}
\end{figure}

\method connects policy and dynamics learning through shared data and environment interfaces (\cref{fig:learning_paths}). Simulated interactions provide demonstrations for imitation learning, trajectories for model-free RL, and state transitions for supervised dynamics fitting. A fitted model can then predict the consequences of new actions for planning or model-based RL.

\subsubsection{Imitation Learning and Online Data Streaming}\label{sec:experience_interfaces}\label{sec:ods}

\paragraph{Demonstration sampling.}
Behavior cloning learns a policy from expert actions paired with observations available at decision time. In Action Chunking with Transformers (ACT)~\citep{zhao2023act}, the policy predicts a sequence of actions. The sampling interface in \method pairs $L$ observations with $K$ target commands. The policy can execute a prefix of the predicted sequence before replanning.

Offline datasets and Online Data Streaming (ODS) share the same sequence format. Each window spans $L+K-1$ frames because the last observation and first command share a timestamp. Sampling preserves temporal continuity and episode boundaries. Separate masks identify available observations and valid targets. All fragments from a source episode remain in the same dataset split.

\begin{figure}[!htbp]
    \centering
    \includegraphics[width=\linewidth]{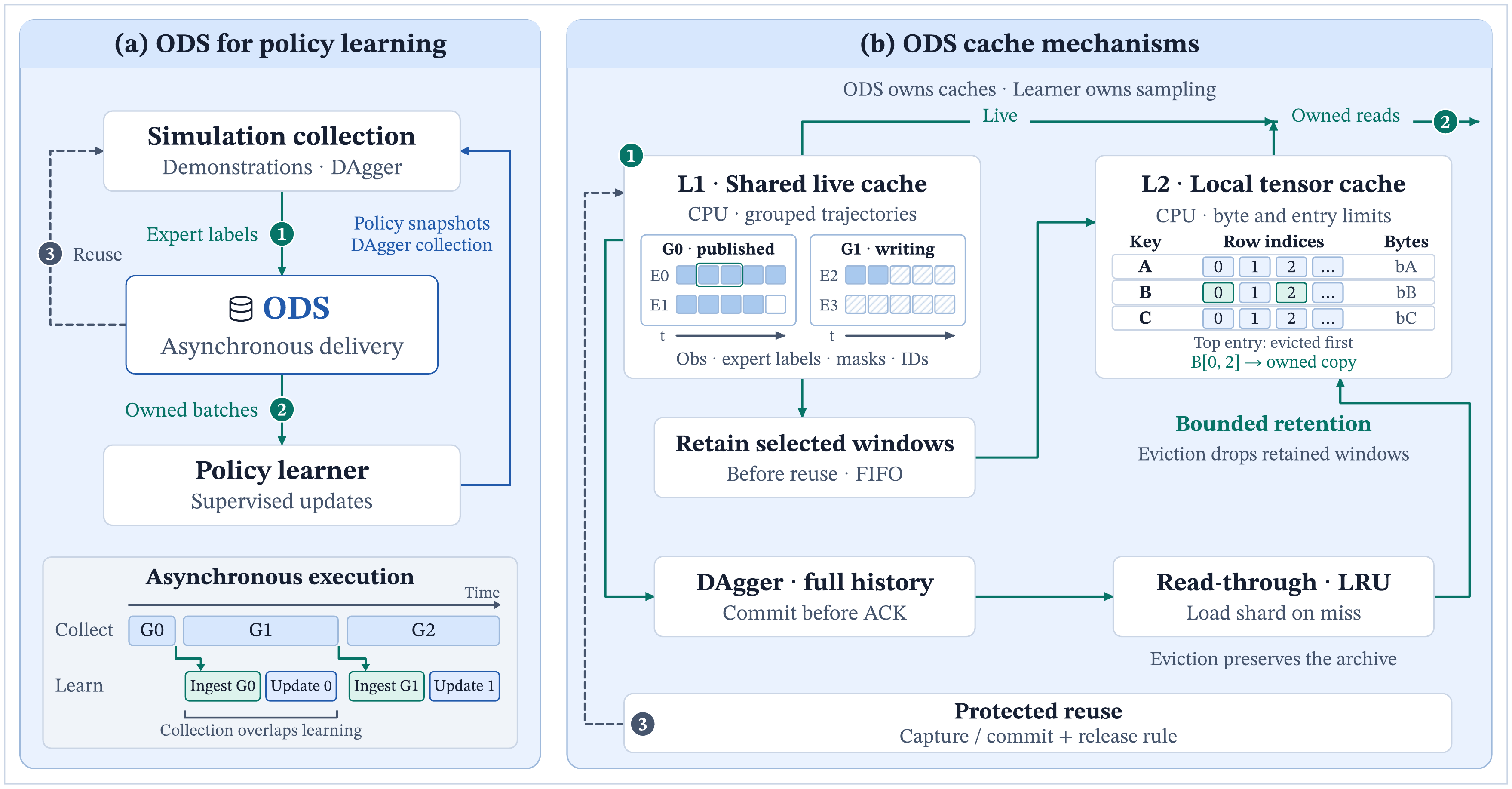}
    \caption{Online demonstration delivery and policy feedback. (a) The bracket marks the overlap between collection of G1 and the learner's sequential ingestion of G0 and policy update. A refreshed policy guides the next collection group. (b) Shared storage (L1) holds live trajectories. Local storage (L2) retains a finite history or caches reads from the DAgger archive. Markers 1--3 denote publication, delivery, and protected slot reuse. Blank cells indicate padding, hatching denotes unfinished writes, and green outlines mark selected data. Timing and cache contents are schematic.}
    \label{fig:learning_mechanisms}
\end{figure}

\paragraph{Concurrent collection and replay.}
ODS decouples demonstration collection from policy updates (\cref{fig:learning_mechanisms}), following the separation of acting, replay, and learning in distributed learning systems~\citep{acme2020,reverb2021}. The collector publishes complete trajectory groups to shared CPU memory (L1). The learner selects valid windows and copies them into a private batch. Write protection during the copy allows the collector to reuse the slots without altering a batch in training.

The local tensor cache (L2) supports two retention policies. With finite replay, first-in, first-out (FIFO) eviction bounds the history available for training. With archival replay, the learner samples uniformly by default from a cumulative archive of expert labels. Least recently used (LRU) eviction frees cache space while preserving the archived labels for later retrieval.

\paragraph{Expert corrections and policy refresh.}
Dataset Aggregation (DAgger) extends the training set with expert labels at states visited during interaction~\citep{dagger2011}. A mixing probability determines whether the expert or the learner supplies the executed action. In either case, the expert labels the pre-action observation. The system records label validity separately from task success.

Streaming DAgger uses a fixed policy snapshot for each trajectory group. Collection overlaps with the learner's sequential ingestion and optimization steps. The learner sends an acknowledgment (ACK) to the collector only after committing valid expert labels to the archive. Limiting the number of updates between policy refreshes bounds the lag between the collecting and training policies.

\subsubsection{Model-Free and Model-Based Reinforcement Learning}\label{sec:reinforcement_learning}\label{sec:differentiable_paths}

\paragraph{Model-free policy optimization.}
In model-free reinforcement learning, the simulator supplies trajectories and the learner estimates policy gradients from sampled experience. Proximal policy optimization (PPO)~\citep{schulman2017ppo} uses a clipped probability ratio and estimated advantages. Group relative policy optimization (GRPO)~\citep{shao2024deepseekmath} estimates advantages by normalizing returns within each group. Both methods require only forward simulation. \Cref{sec:eval_policy} reports the corresponding PPO studies.

\paragraph{Model-based policy optimization.}
Model-based reinforcement learning (MBRL) uses a known or learned transition model to guide policy improvement~\citep{moerland2023mbrl}. A planner can rank candidate action sequences using forward rollouts alone. With differentiable transitions and rewards, the learner can also compute analytic policy gradients (APG) by backpropagating the predicted return through the rollout~\citep{analytic_policy_gradients}.

\Needspace{8\baselineskip}
\method supports basic APG and APG Actor--Critic. The two variants differ in how they estimate the return beyond the rollout horizon. For an interval of $H$ valid steps within one episode, we write the actor objective relative to the start of the interval, omitting entropy regularization and overall scaling.
\begin{align}
    a_t &= \pi_\theta(o_t,\epsilon_t),\qquad s_{t+1}=f_\phi(s_t,a_t,c_t), \label{eq:apg_path}\\
    J_H(\theta) &= \mathbb{E}\!\left[\sum_{t=0}^{H-1}\gamma^t w_t r_t
                      +\gamma^H w_H B_H\right],\qquad
    B_H=\begin{cases}
        0 & \text{for basic APG by default},\\
        V_\psi(z_H) & \text{for APG Actor--Critic}.
    \end{cases} \label{eq:apg_bootstrap}
\end{align}
In \cref{eq:apg_path}, the policy generates a stochastic action by reparameterizing the sample as a function of observation $o_t$ and noise $\epsilon_t$. Deterministic actions omit the noise term. The transition $f_\phi$ converts the action to a control and advances state $s_t$ under context $c_t$. Gradients can pass through forward kinematics, a differentiable physics solver~\citep{hu2020difftaichi,mora2021pods}, or a learned dynamics model~\citep{liao2026supermimic}. In \cref{eq:apg_bootstrap}, $\gamma$ discounts future rewards and $w_t$ accumulates continuation factors according to $w_0=1$ and $w_{t+1}=w_t\kappa_t$.

\paragraph{Basic APG.}
The actor differentiates the discounted sum of rewards through the simulated states and actions, with $w_t=1$ for each valid reward. This update requires no critic. For complete rollouts, the caller may optionally supply a differentiable terminal value for trajectories that reach the horizon without termination or truncation.

\paragraph{APG Actor--Critic.}
As in Short-Horizon Actor-Critic (SHAC)~\citep{xu2022shac}, the critic estimates the remaining return from its observation $z_H$ at the rollout boundary. A terminal transition sets $\kappa_t=0$, suppressing the bootstrap term while retaining the final reward. If a time limit truncates the episode, the critic evaluates the observation before reset. During the actor update, the critic parameters remain fixed while gradients flow through $z_H$ and any differentiable continuation factors. The learner then fits the critic to detached $\lambda$-return targets computed within each episode.

\paragraph{Full and truncated backpropagation.}
Both variants support complete rollouts and truncated backpropagation through time (TBPTT). In a complete rollout, each environment contributes rewards up to its first episode boundary or the rollout horizon. With TBPTT, the trainer backpropagates through one segment at a time and accumulates gradients before updating the policy. At each segment boundary, it detaches the state from the computation graph while preserving its numerical value and task progress.

Both variants restart discounting at the start of each optimizer update and after each episode reset. Basic APG carries the discount across segment boundaries. If $d$ steps have elapsed since discounting last restarted, the next interval contributes $\gamma^d J_H$. APG Actor--Critic restarts both discounting and continuation weights at every segment boundary and uses the critic to bootstrap the return when the episode continues.

\paragraph{Differentiable kinematics and retiming.}
\method provides three standalone PyTorch layers for learning objectives defined on robot motion. The forward kinematics (FK) layer maps batched joint positions to tool poses and can also return geometric Jacobians. The inverse kinematics (IK) layer returns joint positions after a fixed number of damped least-squares updates, retaining derivatives with respect to the target pose and joint seed. The retiming layer applies TOPPRA~\citep{pham2018toppra} to a joint path under velocity and acceleration limits. On the selected solver branch, first-order derivatives connect timing quantities such as duration to the waypoints and motion limits.

\subsubsection{Neural Dynamics Model Learning}\label{sec:neural_dynamics}\label{sec:future_model_learning}

\paragraph{Unified neural dynamics modeling.}
A neural dynamics model predicts how a system evolves in a chosen representation. The prediction target may be an articulated state, a geometric configuration~\citep{sanchez2020gns,pfaff2021meshgraphnets}, or a visual embedding~\citep{maes2026lewm}. In \method, each model defines its inputs, history, prediction target, and error measure. For models that support supervised fitting, the shared trainer handles optimization, validation, and checkpointing. In distributed training, each worker's contribution to the mean loss is proportional to its number of valid targets.

For controlled systems, the learner pairs the measured state $s_t$ and applied control $u_t$ with the successor $s_{t+1}$ recorded before reset. The controller converts the policy action $a_t$ into $u_t$. Consistent joint ordering, units, coordinate frames, and control intervals preserve the meaning of each transition across data collection and model rollout.

\paragraph{One-step and autoregressive training.}
In one-step training, the model predicts the next state from a measured state and the applied control. An autoregressive rollout starts from a measured state and uses each prediction as input to the next step, together with the recorded control. Subsequent measurements serve only as targets, so the loss captures how errors accumulate over time. Each model defines how to normalize and weight prediction errors. Validity masks exclude padded steps from the loss, and gradients propagate through all valid steps in the training window.

\paragraph{Model deployment and policy optimization.}
A deployed model must reconstruct the inputs needed at each step from the available state, history, and context. For native simulation, a solver adapter maps predictions to the simulator's state variables and resets the corresponding history at episode boundaries. For example, \texttt{newton-neural}~\citep{newtonneural2026} deploys learned dynamics models for articulated robots through Newton's solver interface, reusing its state and control representations. For planning, a controller uses the model to score candidate action sequences against a goal and replans from new observations. GS-World exposes execution and prediction branches through a common physics-module interface (\cref{sec:gsworld_integration}); the chosen model and adapter determine which prediction and gradient operations are available.

For policy optimization, a differentiable model supplies the transition in \cref{eq:apg_path}. Measured transitions supervise model updates and initialize policy rollouts. During each policy update, the model stays fixed while gradients flow through its predictions to the actor. Independent simulation then tests whether the learned policy achieves its objective. \Cref{sec:eval_prediction,sec:eval_model_based} evaluate prediction, planning, and policy performance.

\subsubsection{Integration with External Learning Frameworks}\label{sec:rlinf}

\method provides two interfaces for external training (\cref{tab:external_learning_interfaces}). Demonstrations exported in LeRobot format~\citep{cadene2026lerobot} can serve as training data for vision--action (VA), vision--language--action (VLA), and world action models (WAMs). For online reinforcement learning, the RLinf adapter~\citep{rlinf_embodichain2026} connects distributed learners to simulated environments. Both interfaces preserve observation order, control semantics, and timing.

\begin{table}[!htbp]
    \centering\small
    \begin{tabularx}{\linewidth}{@{}>{\raggedright\arraybackslash}p{1.8cm}LL@{}}
        \toprule
        \textbf{Framework} & \textbf{EmbodiChain interface} & \textbf{External training responsibilities} \\
        \midrule
        LeRobot & Export demonstrations with aligned images, states, actions, and timestamps. & Sample sequences, preprocess observations, and apply model-specific training objectives. \\
        RLinf & Apply actions and return observations, rewards, and termination signals. & Distribute rollouts across actors and optimize the policy. \\
        \bottomrule
    \end{tabularx}
    \caption{Division of responsibilities between \method and external learning frameworks. Each framework manages its own training runtime and checkpoints.}
    \label{tab:external_learning_interfaces}
\end{table}

\FloatBarrier

\addtocontents{toc}{\protect\setcounter{tocdepth}{2}}
\section{Evaluation and Case Studies}\label{sec:validation}

We evaluate simulation fidelity and throughput, task execution across robots, experience generation, and model learning (\cref{tab:contribution_evaluation}). \Cref{sec:eval_composition} examines integrated applications and transfer to physical robots.

\begin{table}[!htbp]
    \centering\small
    \renewcommand{\arraystretch}{1.12}
    \begin{tabularx}{\linewidth}{@{}>{\raggedright\arraybackslash}p{2.9cm}LL@{}}
        \toprule
        Evaluation & Unit of analysis & Outcomes \\
        \midrule
        Simulation (\ref{sec:eval_execution}) & Process launch, camera batch, or physical rollout & Latency, throughput, memory, image fidelity, and physical error \\
        Task execution (\ref{sec:eval_toolkit}) & Motion request, task--robot pair, or fault condition & Valid motions, task outcomes, and recovery cost \\
        Generative Simulation (\ref{sec:eval_generation}) & Task instance, source demonstration, or accepted rollout & Coverage, time to a replayable trajectory, and variation \\
        Learning (\ref{sec:eval_learning}) & Training run, test episode, motion clip, or prediction window & Policy success, tracking and prediction errors, and training cost \\
        \bottomrule
    \end{tabularx}
    \caption{Units of analysis and outcomes for the four core components.}
    \label{tab:contribution_evaluation}
\end{table}

\Needspace{10\baselineskip}
\subsection{Engine Performance and Fidelity}\label{sec:eval_execution}

\subsubsection{Scene Initialization and Batch Rendering}\label{sec:eval_rendering}

We compared scene initialization in \method (DexSim FastRT) and Isaac Lab~\citep{mittal2025isaaclab}, using one $640\times480$ camera on an RTX 5090 D v2 (\cref{tab:startup}). Isaac Lab used Newton~\citep{newton2025} and Omniverse RTX real-time rendering (OVRTX Real-Time).

\begin{table}[!htbp]
    \centering\small
    \begin{tabular}{@{}lr rr rr@{}}
        \toprule
        & & \multicolumn{2}{c}{DexSim FastRT (s)} & \multicolumn{2}{c}{OVRTX Real-Time (s)} \\
        \cmidrule(lr){3-4}\cmidrule(l){5-6}
        Scene & Environments & Physics ready & First RGB & Physics ready & First RGB \\
        \midrule
        \multirow{2}{*}{Single cube}    &   100 &  6.625 &  6.660 & 13.759 & 14.052 \\
                         & 1,000 &  7.556 &  7.608 & 14.205 & 19.590 \\
        \addlinespace[3pt]
        \multirow{2}{*}{Single Franka arm} &   100 &  9.230 &  9.294 & 14.636 & 16.930 \\
                         & 1,000 & 20.412 & 20.629 & 19.472 & 38.313 \\
        \addlinespace[3pt]
        \multirow{2}{*}{Workstation} &    16 & 11.749 & 11.820 & 15.747 & 16.352 \\
                         &    64 & 14.857 & 14.963 & 18.245 & 21.759 \\
        \addlinespace[3pt]
        \multirow{2}{*}{Furnished room} &     4 & 19.325 & 19.503 & 28.095 & 28.704 \\
                         &    16 & 21.844 & 22.043 & 27.406 & 28.942 \\
        \bottomrule
    \end{tabular}
    \caption{Time from process launch to the first physics step with all states available and to the first RGB image in host memory. Each configuration ran once with caches retained. The workstation and room each contained a Franka and 100 objects, all dynamic in the workstation and 20 dynamic in the room. Isaac Lab disabled texture streaming only for rooms.}
    \label{tab:startup}
\end{table}

FastRT delivered RGB sooner, although Newton reached physical readiness first with 1,000 arms. At 16 rooms, \method used less peak host memory (6.74 versus 9.45\,GiB) but more GPU memory (4.32 versus 4.04\,GiB).

\paragraph{Batch throughput and latency.}
Camera throughput~\citep[Sec.~4.2]{mittal2025isaaclab} and GPU memory~\citep[Fig.~2]{gu2023maniskill3} were measured separately from training. Each static Franka workcell had 35 meshes and one fixed camera. For $N$ cameras completing $B$ batches in $T$ seconds, aggregate throughput is $NB/T$ RGB-D frames/s and per-camera frequency is $B/T$\,Hz. Timing includes GPU completion but excludes host readback. Both RTX pipelines used Balanced DLSS Ray Reconstruction (RR).

\begin{figure}[!htb]
    \centering
    \includegraphics[width=\linewidth]{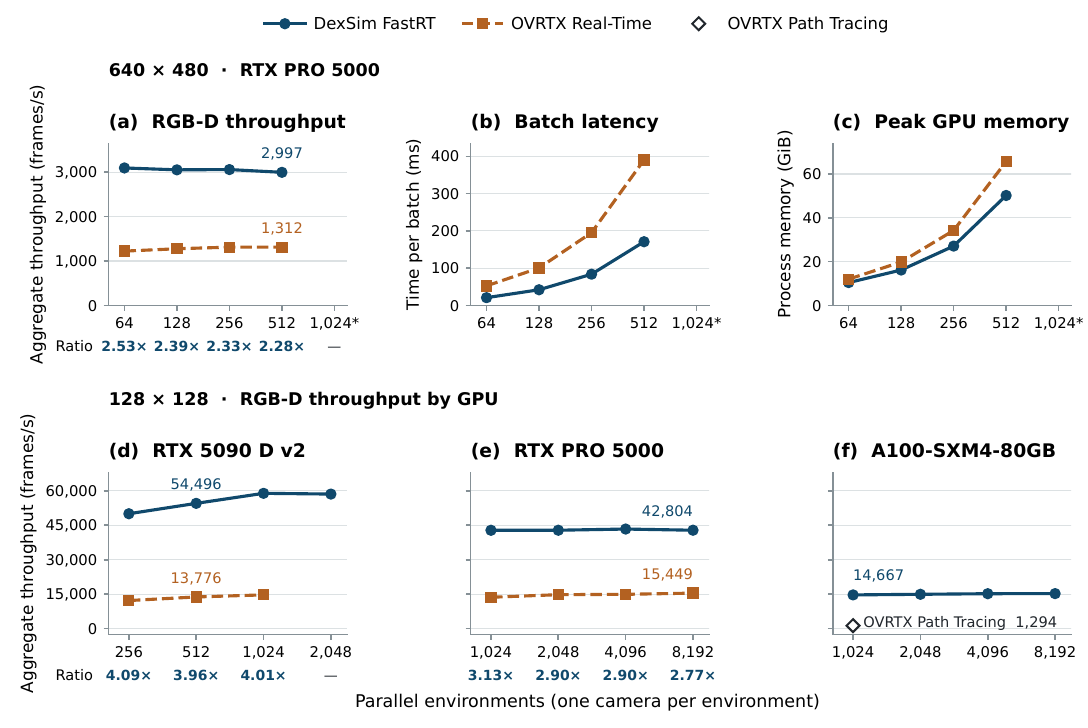}\par\smallskip
    \begin{tabular}{@{}cc@{}}
        \small\textbf{(g) DexSim FastRT} & \small\textbf{(h) OVRTX Real-Time} \\[2pt]
        \includegraphics[width=.31\linewidth]{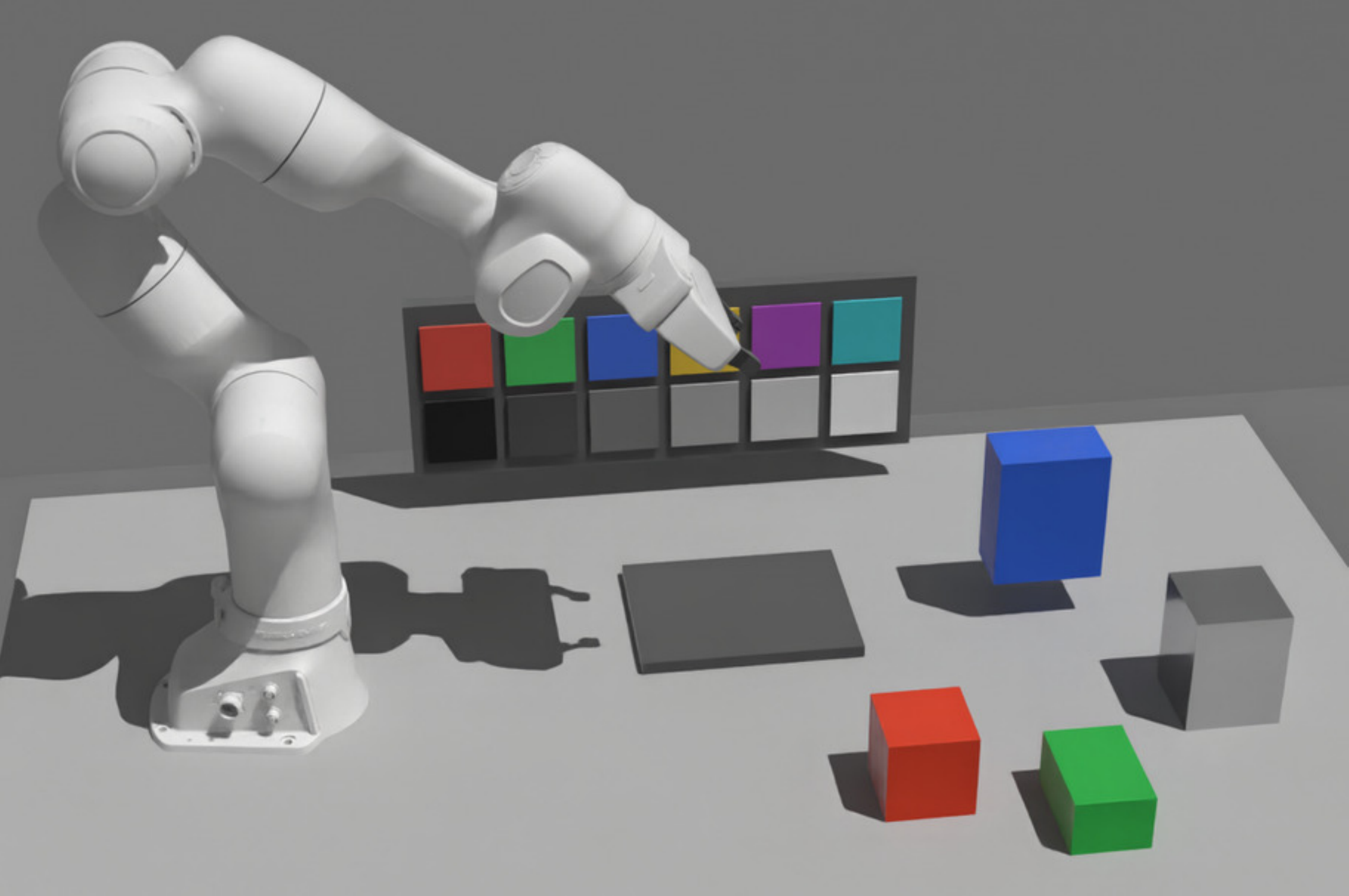} &
        \includegraphics[width=.31\linewidth]{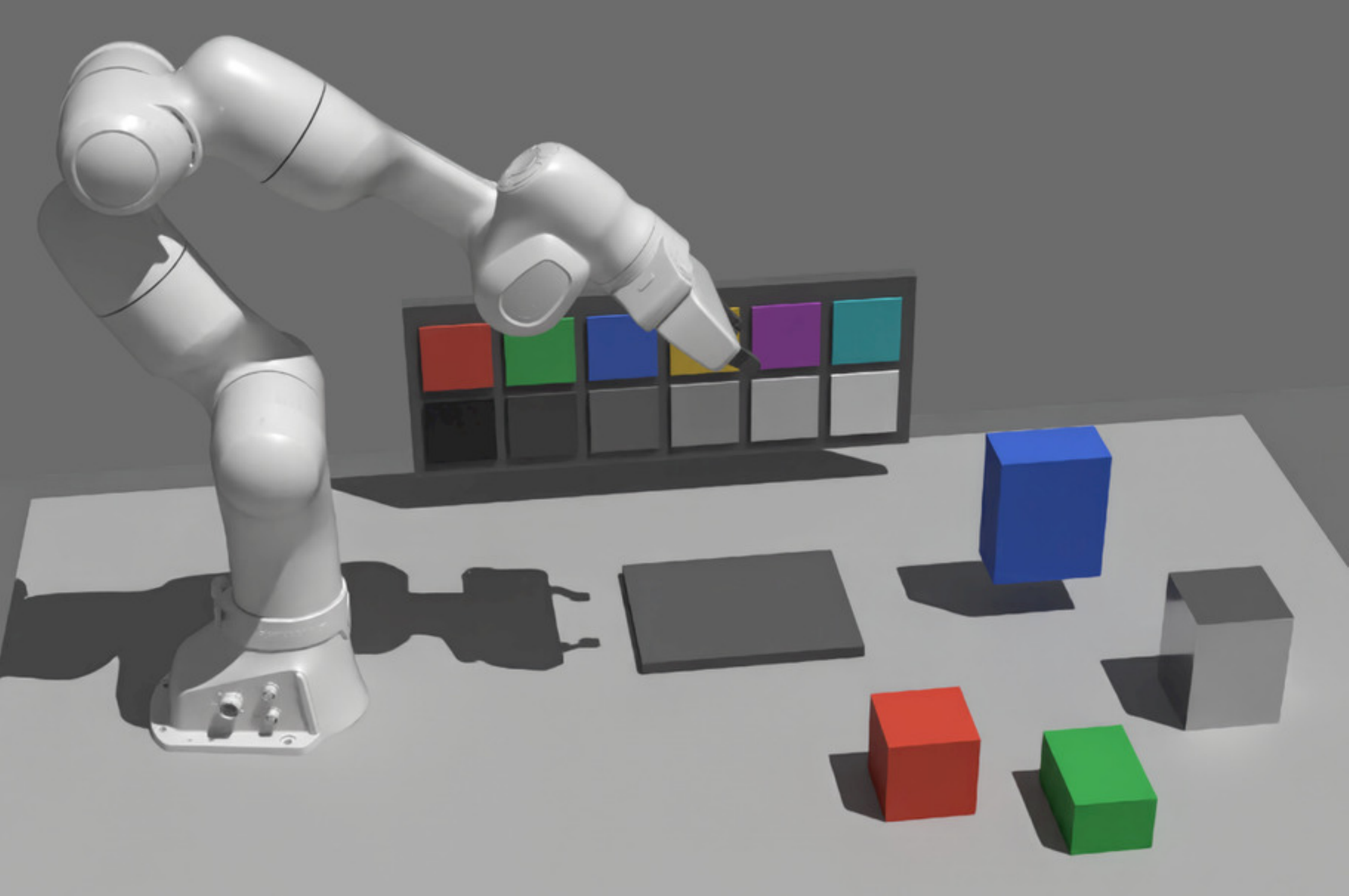}
    \end{tabular}
    \caption{Static RGB-D rendering. Ratios in (a,d,e) divide FastRT throughput by OVRTX Real-Time throughput at the same camera count. A dash indicates a missing comparison. (a--c) RTX PRO 5000 at $640\times480$. Throughput and latency show means $\pm$ sample SD over three runs of 300 batches after 96 warm-ups. Memory shows the highest peak. At 1,024 cameras (*), FastRT failed RR initialization and OVRTX ran out of memory. (d--f) At $128\times128$, points and bars show medians and ranges over three windows, except for separate OVRTX measurements at 1,024 cameras in (d) and 1,024 and 2,048 in (e), and the A100 path-tracing reference. OVRTX failed at 2,048 cameras in (d). (g,h) Untimed $2048\times2048$ RGB crops with matched cameras and Balanced RR on the RTX PRO 5000.}
    \label{fig:batch_rendering}
\end{figure}

At $640\times480$ on the RTX PRO 5000, FastRT maintained higher aggregate throughput as batch latency and memory demand grew (\cref{fig:batch_rendering}a--c).

Adding glass and textured objects at 256 cameras yielded $2{,}842\pm41$ FastRT and $1{,}275\pm4$ OVRTX frames/s (mean $\pm$ sample SD, three processes). Glass appearance differed despite matched output resolution and RR preset; Isaac Lab did not expose its internal shading resolution.

\paragraph{Scaling across GPUs.}
At $128\times128$, aggregate FastRT throughput plateaued as batches grew (\cref{fig:batch_rendering}d--f). The Quality preset stalled at 8,192 cameras on the RTX PRO 5000. Host CPUs and drivers differed across systems.

The A100 comparison used FastRT RR and OVRTX Path Tracing with OptiX denoising because Isaac Lab lacked the required RR mode. The 1,024-camera reference ran on another A100; rendering methods differed and visual quality was not calibrated.

Sharing a render target across three RGB cameras increased throughput from 2,153 to 2,646 frames/s at eight environments and from 3,083 to 3,111 at 64. This separate RTX 5090 test used $640\times480$ images, five alternating pairs per scale, and uncontrolled seeds.

\subsubsection{Gaussian Rendering and Visual Fidelity}\label{sec:eval_gaussian}
We evaluate the fidelity and throughput of forward Gaussian rendering. We use one Garden model for the held-out image comparison and a separate model for the relighting study.

\paragraph{Held-out Garden views.}
We rendered held-out Mip-NeRF 360 Garden views~\citep{barron2022mipnerf360} using the same published 3DGS model~\citep{kerbl2023gaussians}. To match Nyx's centered square-pixel projection, we resampled the photographs horizontally to $1297\times840$ using calibrated intrinsics. We measured peak signal-to-noise ratio (PSNR) and structural similarity (SSIM)~\citep{wang2004ssim} against the photographs and the gsplat classic rasterizer~\citep{ye2025gsplat}, using calibrated poses and retaining native render colors.

\begin{figure}[!htbp]
    \centering
    \includegraphics[width=0.86\linewidth]{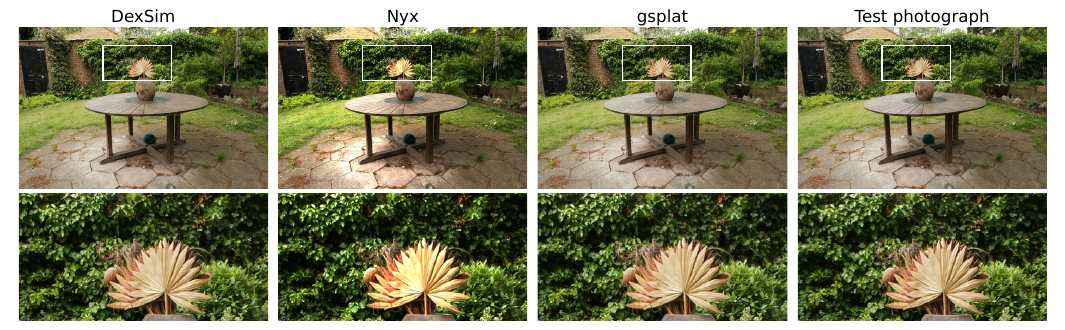}
    \caption{First held-out Mip-NeRF 360 Garden view. The top row compares three renderings with the test photograph. The bottom row enlarges the same region in each image. Scores in \cref{tab:gs_garden_heldout} use the full images. See Appendix~\ref{sec:asset_credits} for asset sources.}
    \label{fig:gs_garden_heldout}
\end{figure}

\begin{table}[!htbp]
    \centering\small
    \begin{tabular}{@{}lrrrr@{}}
        \toprule
        & \multicolumn{2}{c}{Test photographs} & \multicolumn{2}{c}{gsplat reference} \\
        \cmidrule(lr){2-3}\cmidrule(l){4-5}
        Renderer & PSNR (dB) & SSIM & PSNR (dB) & SSIM \\
        \midrule
        DexSim raster & 27.60 & 0.8717 & 51.09 & 0.9988 \\
        Nyx   & 22.78 & 0.8199 & 24.93 & 0.9436 \\
        gsplat classic & 27.60 & 0.8717 & --- & --- \\
        \midrule
        \multicolumn{5}{@{}l}{Aggregate rendering throughput (RGB frames/s) at $648\times420$, including host readback} \\
        Cameras & 1 & 4 & 16 & 32 \\
        \midrule
        DexSim raster & $175.5\pm2.5$ & $187.2\pm7.1$ & $222.1\pm5.4$ & $234.7\pm2.4$ \\
        Nyx & $240.8\pm2.2$ & $259.2\pm3.5$ & $260.9\pm11.1$ & $278.8\pm1.3$ \\
        \bottomrule
    \end{tabular}
    \caption{Garden on an RTX PRO 5000. Quality scores average 24 views of 5,834,784 Gaussians. Nyx disabled tone mapping and antialiasing. Throughput is the mean $\pm$ sample SD over three runs of 36 batches after 12 warm-ups, with matched cameras.}
    \label{tab:gs_garden_heldout}
\end{table}

DexSim and gsplat achieved the same PSNR and SSIM against the photographs to the reported precision. Nyx had lower image agreement and delivered more RGB frames per second to the host at every tested batch size (\cref{tab:gs_garden_heldout,fig:gs_garden_heldout}).

\paragraph{Relighting.}
A second Garden model combined 5,415,491 Gaussians with eight moving mesh props. Each batch repeated one camera under fixed lighting. DexSim used mesh proxies (hybrid) or native Gaussian intersections for secondary rays. Isaac Sim used OVRTX Real-Time with full global illumination. All used one sample per pixel, eight bounces, and native-resolution DLAA with RR. Timing covered 120 frames after 64 warm-up frames. The source records omit the GPU model and variation across runs. \Cref{tab:gs_transport} summarizes the relevant light-transport capabilities.

\begin{figure}[!tb]
    \centering
    \includegraphics[width=.90\linewidth]{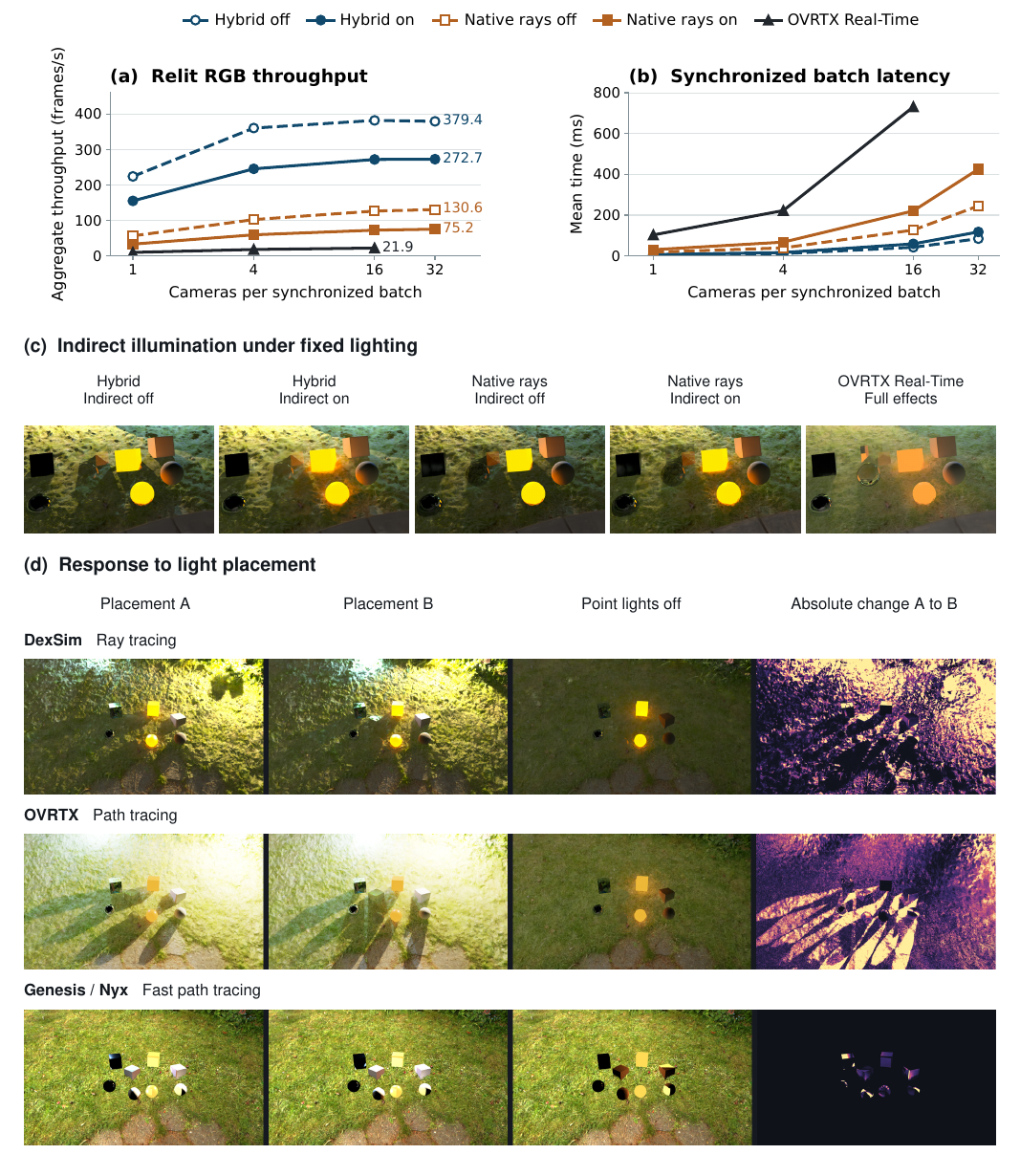}
    \caption{Garden rendering. (a,b) Throughput and latency at $640\times360$. (c) Matched crops from $1920\times1080$ images at frame 184 of the first completed single-camera run. (d) Separate $3840\times2160$ views with lights at A, at B, or off, followed by absolute A-to-B change on a $0$--$48/255$ scale. Amber props remain emissive. OVRTX uses Real-Time in (a--c) and Path Tracing in (d). See Appendix~\ref{sec:asset_credits} for image sources.}
    \label{fig:gs_garden}
    \label{fig:garden_relighting}
\end{figure}

Indirect illumination reduced throughput in both DexSim paths (\cref{fig:gs_garden}a,b). At 16 views, the largest common batch, hybrid rendering was faster but used more GPU memory than native rays (12,641 versus 8,399\,MiB). Instability precluded the 32-view OVRTX run.

Lighting changes affected the Gaussian lawn in DexSim and OVRTX Path Tracing, while Genesis/Nyx pixels outside the props remained unchanged (\cref{fig:gs_garden}d). Different exposure and lighting conventions, and the absence of photographs under the new lighting, limit the comparison to qualitative responses.

\subsubsection{Multiphysics Simulation and Accuracy}\label{sec:eval_physics}

The deformable manipulation and cable studies compare DexUni's Composed backend (\cref{sec:dexuni_ownership}) with Isaac Lab.

\paragraph{Cloth placement and folding.}
The cloth comparisons shared materials, prescribed motions, and ten substeps. DexUni used adaptive iterations, whereas Isaac Lab used fixed VBD budgets~\citep{chen2024vertexblock}. These tasks showed the largest step-time reductions among the repeated comparisons (\cref{tab:deformable_timings}).

Both simulators lifted all four sheets, but the 20\,mm maximum layer-centroid error criterion passed in 5/5 \method runs and 0/5 Isaac Lab runs; all ten contributed to timing. Both passed the folding checks in every retained run, with mean bimanual hem errors of 25.9 versus 46.4\,mm.

\paragraph{Soft solids.}
At a 5\% compression target, \method and Isaac Lab reached 5.14\% and 5.24\%, respectively. Both transferred a 60\,mm block in all five fixed-state runs, with mean placement errors of 1.28 and 2.90\,mm. Despite faster physics steps, \method took longer per attempt including startup and evaluation (54.19 versus 49.13\,s).

With matched joint targets, ten substeps, and 12 VBD iterations per substep, mean beam sag during bimanual transport was 83.65\,mm with DexUni and 83.73\,mm with Isaac Lab.

\paragraph{Bag and pouch manipulation.}
The bag-lift pilot used one 64\,s trajectory per simulator with different controls and solver budgets. The tested Isaac Lab configuration lacked sealed pressure cavities, precluding a paired pneumatic comparison. In \method, a 4\,kg load compressed a pouch from 40.49 to 32.61\,mm. All five packing runs retained both the loaf and the milk pouch without inverted bread tetrahedra.

\paragraph{Cable replay.}
A 32-segment cable deflected 8.247\,mm in \method and 8.246\,mm in Isaac Lab against an 8.190\,mm reference. Axial-load discrepancies were 0.88\% and 0.93\%, respectively.

Each simulator replayed the same commands once per 96-segment task. Both inserted and withdrew the RJ45 plug. \method met 17/17 criteria versus 14/17 for Isaac Lab, with plug-return errors of 2.16 and 40.37\,mm (3\,mm tolerance). Final rope-wrapping angles differed by less than $0.05^\circ$.

\paragraph{Locomotion.}
Go2 stayed upright in all ten 30\,s trials under a 50\,N lateral push lasting 0.2\,s. On rough terrain, peak G1 penetration was 57.58\,mm on the first substep and 5.75\,mm over the interval after the first second (\cref{sec:eval_policy}). In a separate 20\,s Go2 comparison with shared assets and Newton/MuJoCo Warp dynamics~\citep{mujocowarp2026}, both simulators achieved 0.0554\,m/s velocity RMSE over ten starts.

\begin{table}[!htbp]
    \centering
    \begingroup
    \small
    \setlength{\tabcolsep}{2.2pt}
    \newcommand{\tasknamecell}[1]{\parbox[c]{86pt}{\raggedright #1}}
    \newcommand{\taskstill}[1]{\raisebox{\dimexpr-.5\height+.5ex\relax}{\includegraphics[page=#1,width=68.5pt]{assets/figures/deformables/task-frames.pdf}}}
    \newcommand{\leadingreduction}[1]{\textcolor[HTML]{10496C}{\textbf{#1}}}
    \newcommand{\taskscope}[1]{\multicolumn{6}{@{}l}{\itshape #1}}
    \begin{tabular*}{\linewidth}{@{\extracolsep{\fill}}lcrcrr@{}}
        \toprule
        & \multicolumn{2}{c}{\textbf{EmbodiChain (DexUni)}} & \multicolumn{2}{c}{\textbf{Isaac Lab (Newton)}} & \\
        \cmidrule(lr){2-3}\cmidrule(lr){4-5}
        Task & Frame & ms/step & Frame & ms/step & Reduction \\
        \midrule
        \taskscope{Repeated comparisons with five retained runs per simulator} \\[1pt]
        \tasknamecell{Four-layer cloth placement} & \taskstill{15} & $14.653 \pm 0.317$ & \taskstill{16} & $53.748 \pm 1.419$ & \leadingreduction{72.7\%} \\ \addlinespace[1.0pt]
        \tasknamecell{Bimanual T-shirt fold} & \taskstill{17} & $21.672 \pm 0.839$ & \taskstill{18} & $71.486 \pm 2.955$ & \leadingreduction{69.7\%} \\ \addlinespace[1.0pt]
        \tasknamecell{Franka single-arm T-shirt fold} & \taskstill{20} & $16.323 \pm 0.354$ & \taskstill{21} & $36.257 \pm 0.951$ & \leadingreduction{55.0\%} \\ \cmidrule[0.25pt](lr){1-6}
        \tasknamecell{Square-cloth fold} & \taskstill{13} & $9.194 \pm 0.169$ & \taskstill{14} & $12.488 \pm 0.341$ & 26.4\% \\ \addlinespace[1.0pt]
        \tasknamecell{Soft-block compression} & \taskstill{1} & $41.124 \pm 1.385$ & \taskstill{2} & $52.770 \pm 1.704$ & 22.1\% \\ \addlinespace[1.0pt]
        \tasknamecell{Large-deformation block transfer} & \taskstill{5} & $36.476 \pm 1.116$ & \taskstill{6} & $39.002 \pm 1.297$ & 6.5\% \\ \addlinespace[1.0pt]
        \tasknamecell{Cloth-corner lift and release} & \taskstill{7} & $12.722 \pm 0.434$ & \taskstill{8} & $13.463 \pm 0.316$ & 5.5\% \\ \addlinespace[1.0pt]
        \tasknamecell{Soft-block tension} & \taskstill{3} & $35.177 \pm 0.751$ & \taskstill{4} & $37.000 \pm 0.716$ & 4.9\% \\ \addlinespace[1.0pt]
        \tasknamecell{Bimanual soft-beam transport} & \taskstill{11} & $14.275 \pm 0.433$ & \taskstill{12} & $14.852 \pm 0.045$ & 3.9\% \\ \addlinespace[1.0pt]
        \tasknamecell{Rigid and soft block grasp} & \taskstill{9} & $14.839 \pm 0.396$ & \taskstill{10} & $15.098 \pm 0.365$ & 1.7\% \\ \addlinespace[1.0pt]
        \midrule
        \taskscope{Single-trajectory pilot with different controls and solver budgets} \\[1pt]
        \tasknamecell{Bag righting, filling and lifting} & \taskstill{23} & $35.667 \pm 0.123$ & \taskstill{24} & $1{,}408.346 \pm 2.341$ & 97.5\% \\ \addlinespace[1.0pt]
        \midrule
        \taskscope{Full pneumatic scene unavailable in the evaluated Isaac Lab configuration} \\[1pt]
        \tasknamecell{Inflatable pouch under rigid load} & \taskstill{19} & $40.154 \pm 0.274$ & \multicolumn{2}{c}{\emph{No sealed pressure cavity}} & --- \\ \addlinespace[1.0pt]
        \tasknamecell{Bread and milk-pouch packing} & \taskstill{22} & $132.133 \pm 1.562$ & \multicolumn{2}{c}{\shortstack[c]{\emph{Bread only}\\\emph{No pneumatic milk pouch}}} & --- \\ \addlinespace[1.0pt]
        \bottomrule
    \end{tabular*}
    \endgroup
    \caption{Camera-free physics-step times (RTX 5090 D v2) and reductions relative to Isaac Lab. Repeated comparisons show mean $\pm$ SD across independent runs, with the three largest reductions in bold.}
    \label{tab:deformable_timings}
\end{table}

\subsubsection{Simulation Scalability}\label{sec:eval_scalability}

\begin{figure}[!htbp]
    \centering
    \includegraphics[width=\linewidth]{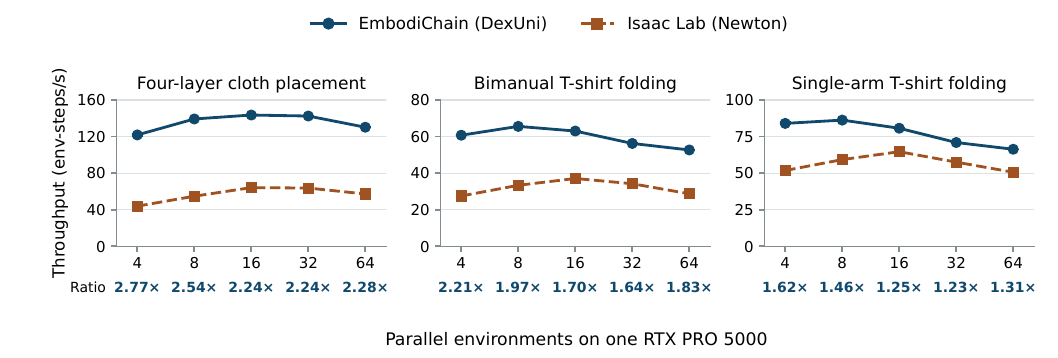}
    \caption{Camera-free cloth simulation throughput on one RTX PRO 5000. Points show means over two or three processes per configuration (39 \method runs and 44 historical Isaac Lab runs). Error bars show $\pm 1$ SD and may be smaller than the markers. Ratios are relative to Isaac Lab. Timing excludes control generation, readback, and I/O.}
    \label{fig:deform_cloth_scaling}
\end{figure}

\paragraph{Cloth.}
\method maintained higher camera-free cloth throughput across the tested configurations, with task-dependent saturation (\cref{fig:deform_cloth_scaling}). Larger batches increased the cache limit without changing solver settings.

\begin{figure}[!htbp]
    \centering
    \includegraphics[width=\linewidth]{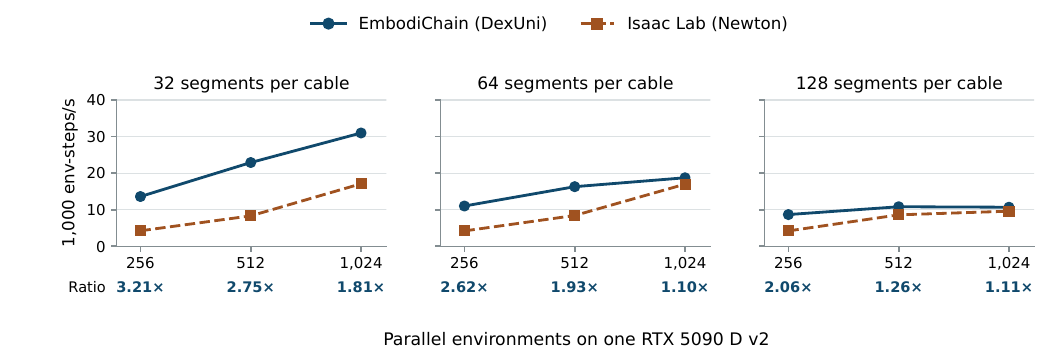}
    \caption{Camera-free cable throughput on one RTX 5090 D v2. Both simulators replayed the same gripper commands for 240 batch steps of $1/240$\,s each, with GPU synchronization at the timing boundaries. Ratios are relative to Isaac Lab.}
    \label{fig:deform_cable_scaling}
\end{figure}

\paragraph{Cables.}
Cable throughput favored \method at smaller batches but reversed at 4,096 environments for 32- and 64-segment cables (\cref{fig:deform_cable_scaling}). The 128-segment \method configuration exhausted memory at that scale.

In a separate placement test with 32 segments per cable, both simulators kept all 256 cables in the target box throughout the final second.

\subsection{Task Execution and Outcome Evaluation}\label{sec:eval_toolkit}

\subsubsection{Kinematics and Motion Generation}\label{sec:eval_kinematics}

Both benchmarks used an RTX PRO 5000. Inverse kinematics (IK) throughput counts all requested targets, while motion-generation throughput counts only trajectories that pass the specified checks.

\paragraph{Inverse kinematics.}
The FR3 comparison matched robot geometry, tool frame, limits, and reachable targets across FEP, PyTorch-DLS, and cuRobo V2~\citep{curobov22026}. Valid solutions respected joint limits and forward-kinematics (FK) tolerances of 1\,mm and 0.01\,rad. Collision checks were disabled.

\begin{table}[!htbp]
    \centering\small
    \newcommand{\ikratio}[1]{\textcolor[HTML]{10496C}{\boldmath$#1\times$}}
    \setlength{\tabcolsep}{4pt}
    \begin{tabular}{@{}llrrr@{}}
        \toprule
        & & \multicolumn{3}{c}{Targets/s at batch size} \\
        \cmidrule(lr){3-5}
        Robot & Solver & 1 & 32 & 256 \\
        \midrule
        UR5 & UR & $2{,}415\,\pm\,72$ & $74{,}425\,\pm\,698$ & $515{,}484\,\pm\,134{,}785$ \\
        W1 V021 & SRS & $983\,\pm\,112$ & $17{,}563\,\pm\,115$ & $47{,}358\,\pm\,74$ \\
        ARX5 & SSIK & $604\,\pm\,213$ & $7{,}834\,\pm\,454$ & $58{,}217\,\pm\,2{,}343$ \\
        \midrule
        Franka FR3 & FEP & $441\,\pm\,11$ & $14{,}187\,\pm\,271$ & $105{,}252\,\pm\,12{,}572$ \\
         & PyTorch-DLS & $14.0\,\pm\,0.2$ & $420\,\pm\,4$ & $3{,}170\,\pm\,322$ \\
         & cuRobo V2 & $386.1\,\pm\,0.3$ & $11{,}821\,\pm\,20$ & $77{,}379\,\pm\,155$ \\
        \midrule
        \multirow{2}{*}{FR3 ratio} & FEP / cuRobo V2 & \ikratio{1.14} & \ikratio{1.20} & \ikratio{1.36} \\
         & FEP / PyTorch-DLS & \ikratio{31.51} & \ikratio{33.81} & \ikratio{33.20} \\
        \bottomrule
    \end{tabular}
    \caption{GPU IK throughput, mean $\pm$ sample SD of three process medians (20 calls after five warm-ups). Timing includes synchronization and solution selection but excludes setup, transfers, and validation. Only FR3 solvers share a common test set. Ratios use unrounded mean throughputs.}
    \label{tab:gpu_ik_throughput}
\end{table}

FEP had higher FR3 throughput (\cref{tab:gpu_ik_throughput}). All FR3 outputs passed validation, whereas seven of 768 UR outputs failed at batch size 256. Solver search budgets and PyTorch versions differed.

\paragraph{Motion generation.}
We compared geometric IK with TOPPRA or trapezoidal timing against cuRobo V2 on matched free-space goals. Valid trajectories met the IK tolerances, stopped at each goal, and respected sampled velocity and acceleration limits of 1\,rad/s and 2\,rad/s$^2$. The study excluded collision checking, torque constraints, and physical execution.

\begin{figure}[!htbp]
    \centering
    \includegraphics[width=\linewidth]{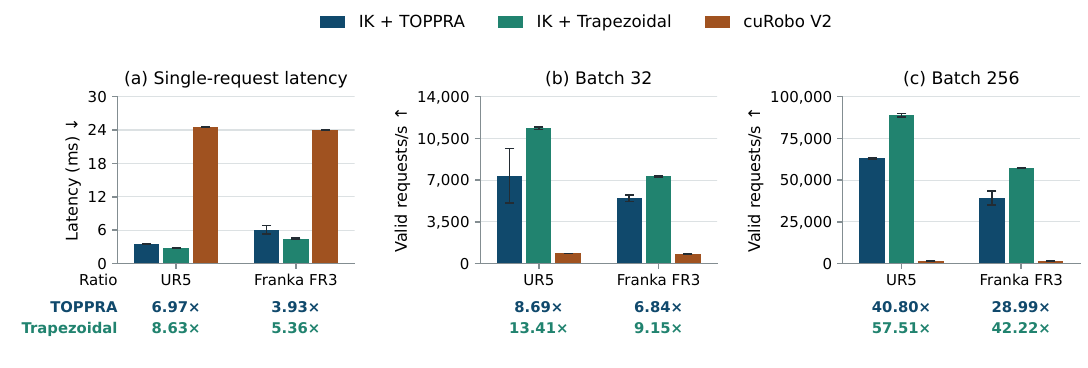}
    \caption{Single-goal motion generation on an RTX PRO 5000. Bars show means $\pm$ sample SD across three process medians (ten calls after three warm-ups). Ratios compare cuRobo V2 latency with each method's latency in (a) and each method's valid throughput with cuRobo V2 throughput in (b,c). Timing includes IK, time parameterization, sampling, and output retention. Search budgets differed across methods.}
    \label{fig:planner_pipeline}
\end{figure}

Geometric IK pipelines led single-goal throughput (\cref{fig:planner_pipeline}), but each passed 708/768 eight-goal UR5 requests versus 766/768 for cuRobo. All methods passed 768/768 on FR3. Appendix~\ref{sec:timing_benchmarks} isolates trajectory timing.

In a separate Franka--Robotiq calibration, 598 of 618 batches passed input and FK checks, up from 567. Physical replay remained unverified.

\subsubsection{Cross-Embodiment Handover and Pouring}\label{sec:eval_reuse}
\begin{figure}[!htb]
    \centering
    \begin{tabular}{@{}c@{\hspace{0.009\linewidth}}c@{\hspace{0.009\linewidth}}c@{}}
        \multicolumn{3}{@{}l}{\small\textbf{Object handover}} \\
        \includegraphics[width=0.325\linewidth]{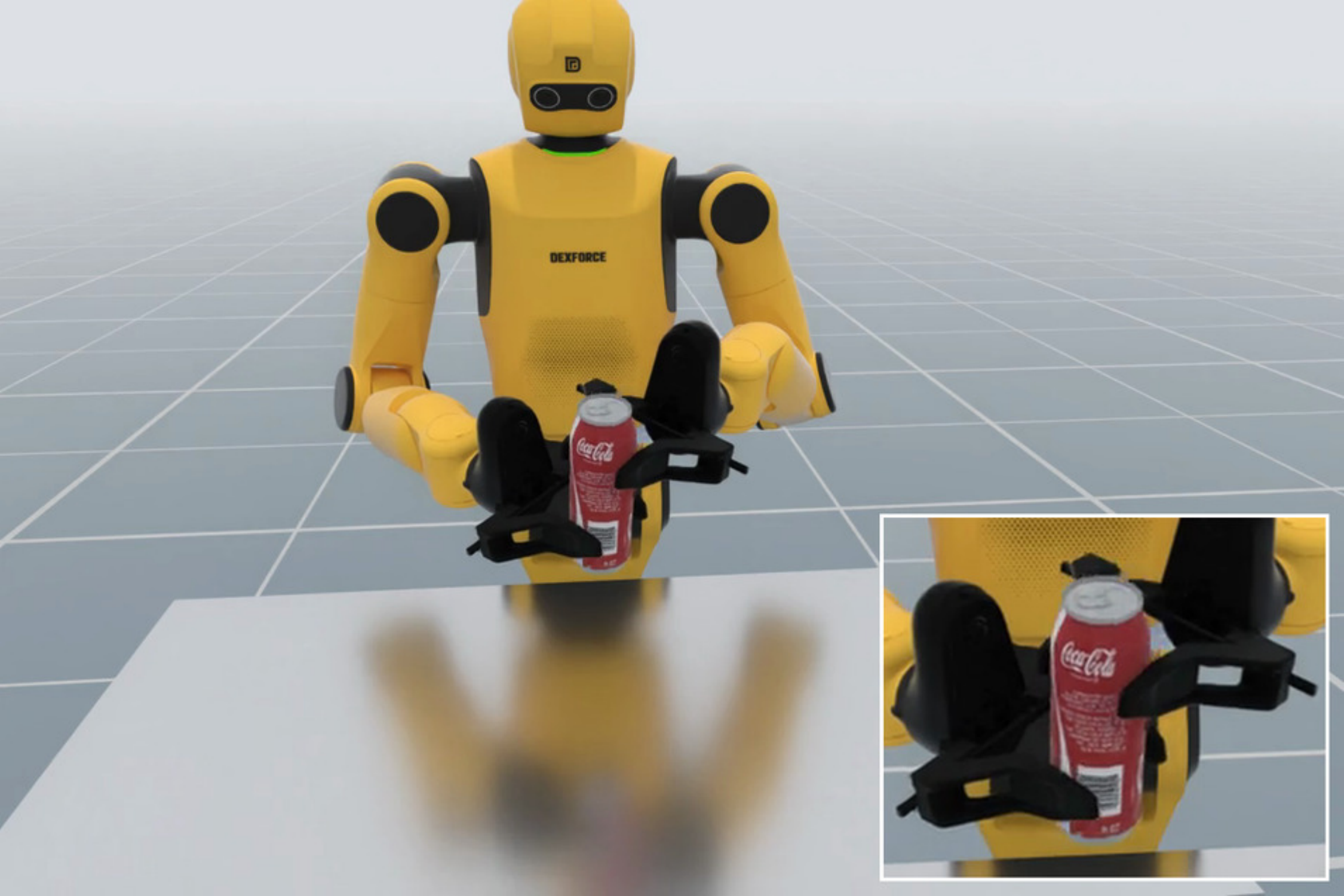} &
        \includegraphics[width=0.325\linewidth]{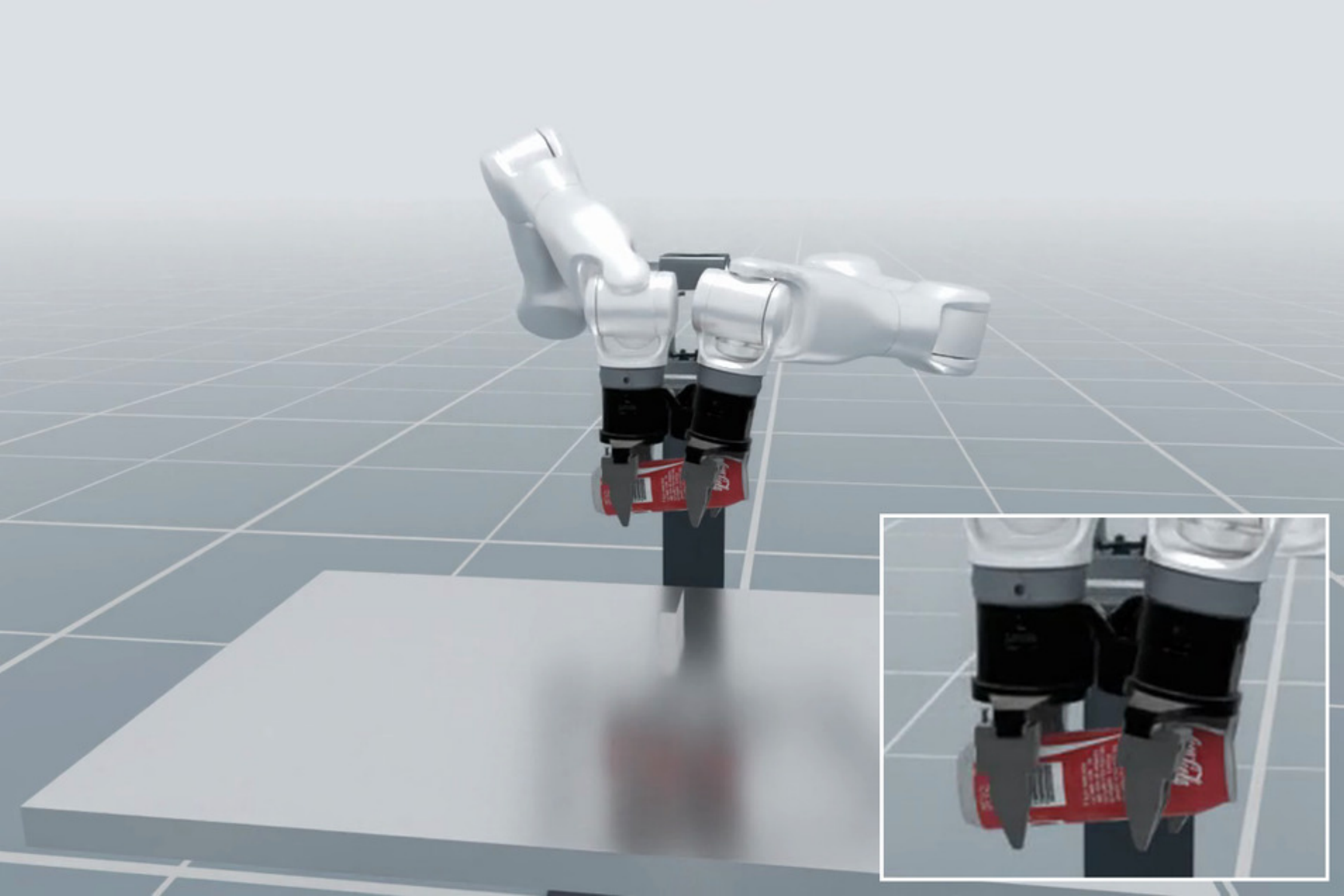} &
        \includegraphics[width=0.325\linewidth]{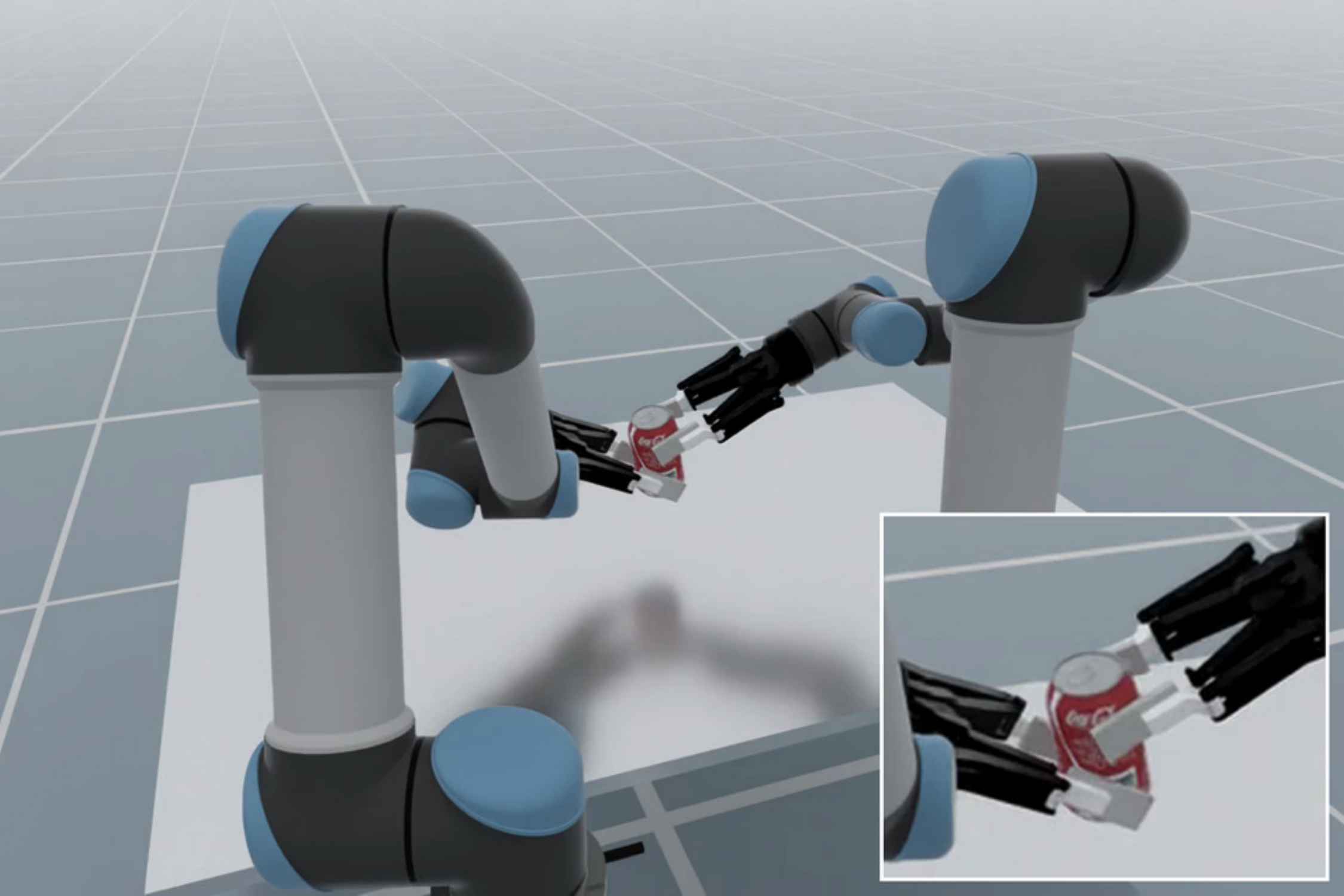} \\
        \small W1 & \small Tianji Marvin & \small Dual UR5 \\[0.5em]
        \multicolumn{3}{@{}l}{\small\textbf{DexUni fluid pouring}} \\
        \includegraphics[width=0.325\linewidth]{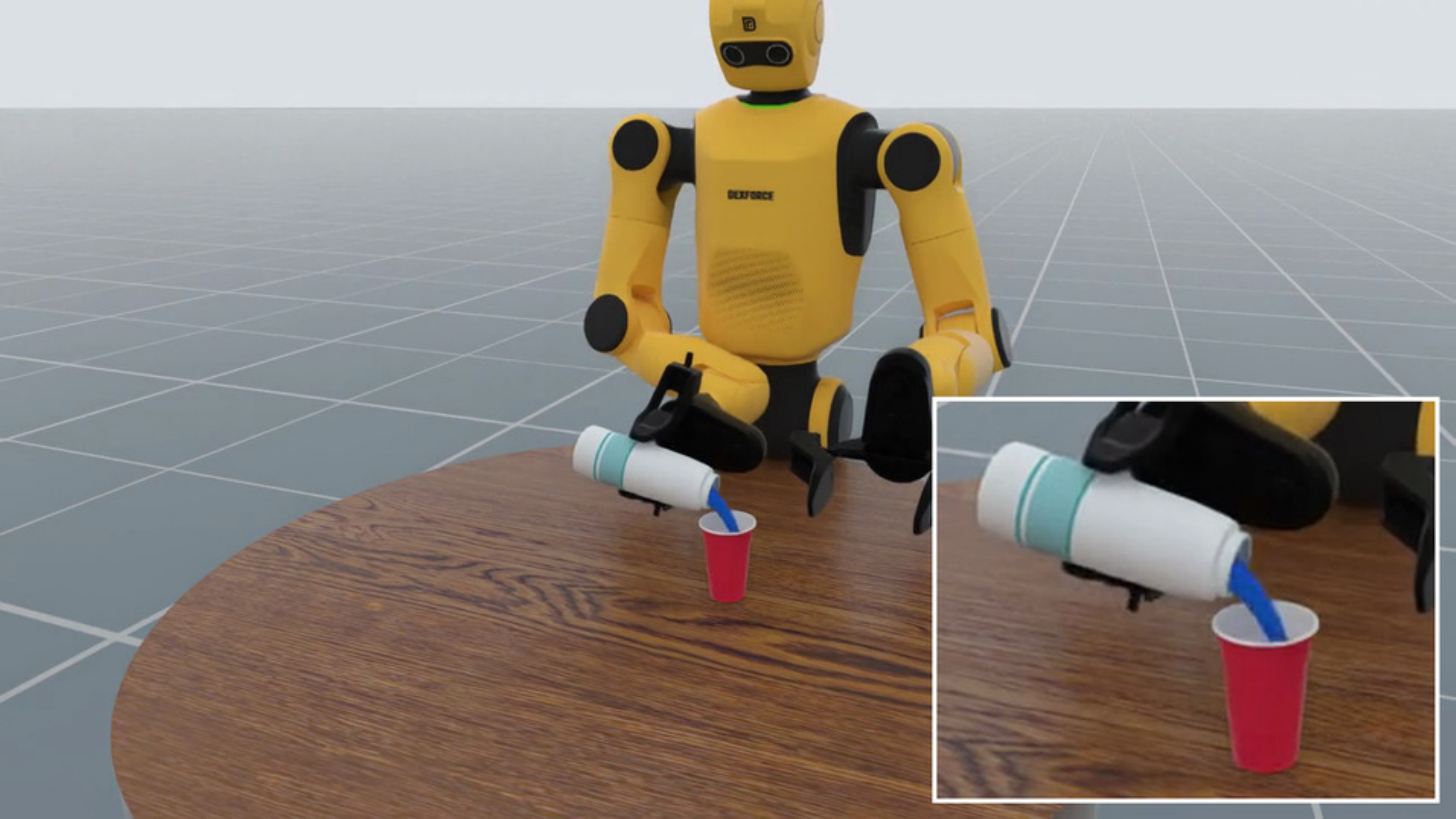} &
        \includegraphics[width=0.325\linewidth]{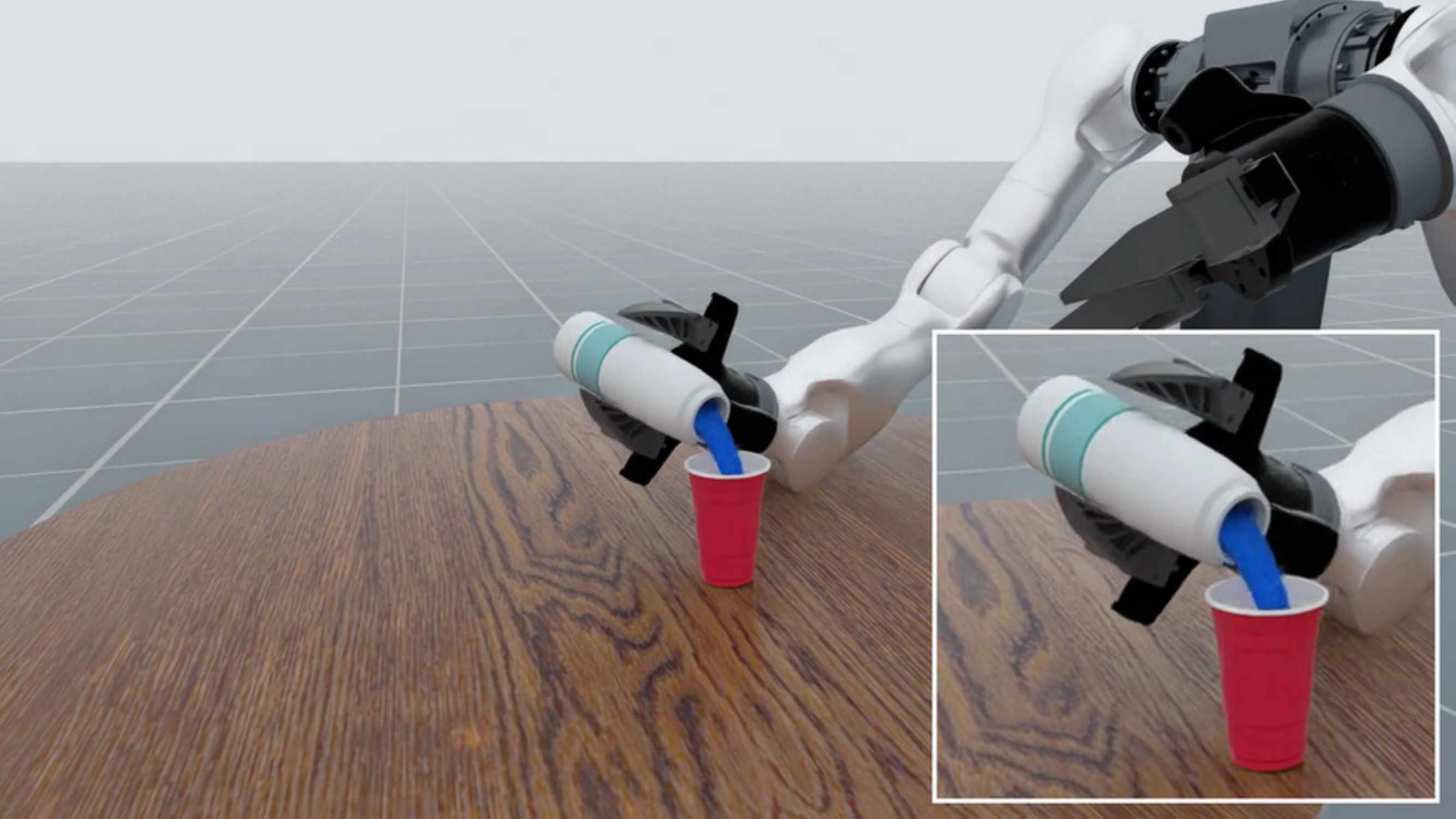} &
        \includegraphics[width=0.325\linewidth]{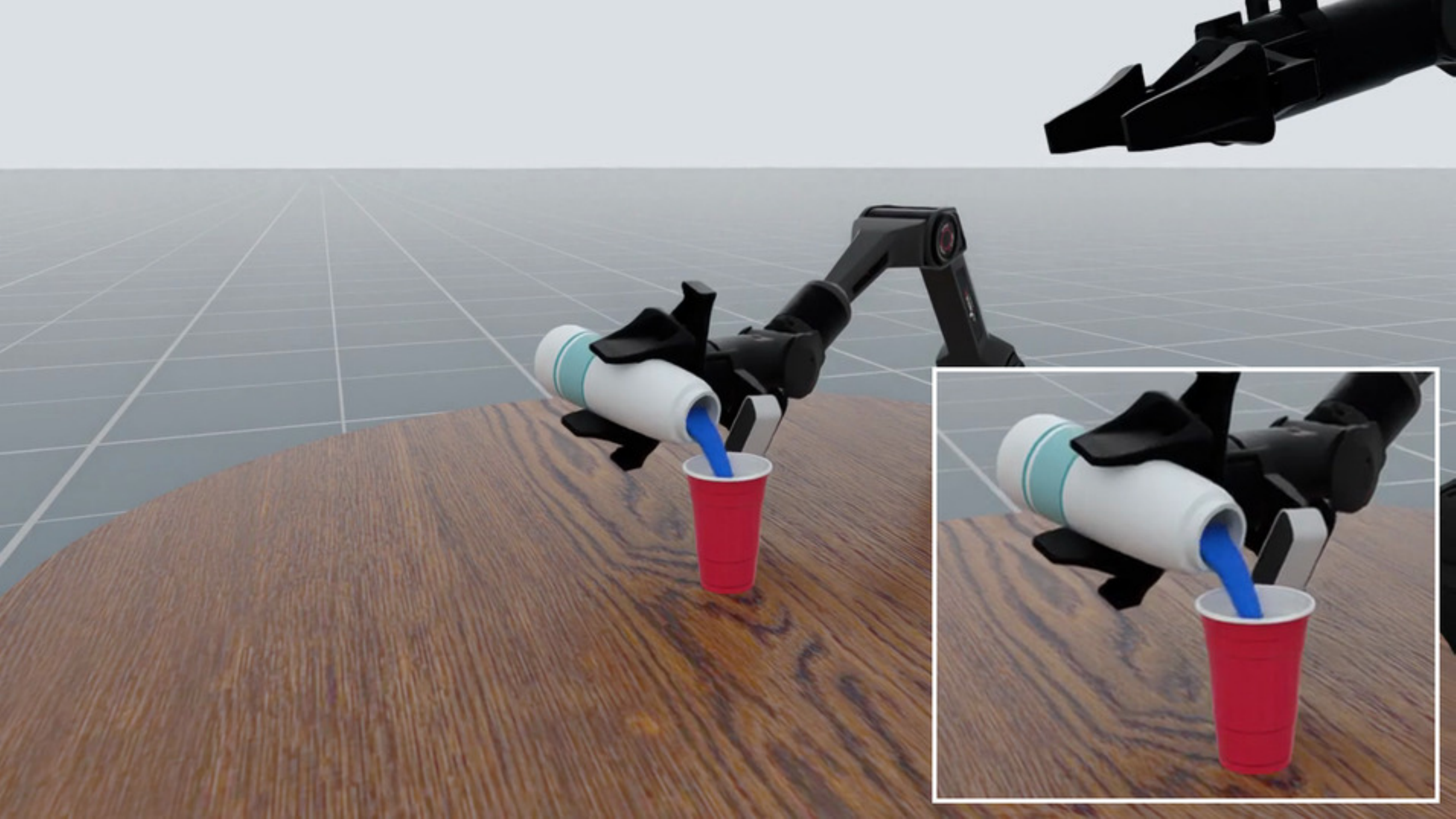} \\
        \small W1 & \small Tianji Marvin & \small CobotMagic
    \end{tabular}
    \caption{Handover (top) and pouring (bottom) on an RTX PRO 5000. Insets enlarge the gripper contact or fluid stream from the same frame.}
    \label{fig:cross_embodiment_execution}
    \caption*{\scriptsize Third-party asset credits and licenses are provided in Appendix~\ref{sec:asset_credits}.}
\end{figure}

Handover placement errors were 34.8\,mm for W1 and 17.5\,mm for Marvin (50\,mm limit), and 44.3\,mm for dual UR5 (120\,mm limit; \cref{fig:cross_embodiment_execution}). Marvin replayed recorded controls. An earlier W1 trial missed placement despite a successful grasp.

The pouring tasks shared a bottle, a cup, and 25,713 liquid particles simulated with DFSPH~\citep{bender2017dfsph}. CobotMagic ran online, while W1 and Marvin followed prescribed wrist trajectories. Sampled particle tracks showed no sidewall or base leakage at 1.5\,mm tolerance. The frames show inflow in progress, with 20.0\,mL in the W1 cup and 19.6\,mL in each of the others.

\Needspace{5\baselineskip}
\subsubsection{Task Outcomes and Failure Recovery}\label{sec:eval_outcomes}

In separate trials, drawer sorting passed after 6,621 control steps (one CPU run, seed 0). W1 completed all four folding stages with both corner-pair distances below 15\,mm in three same-seed runs.

\begin{figure}[!htb]
    \centering
    \includegraphics[width=\linewidth]{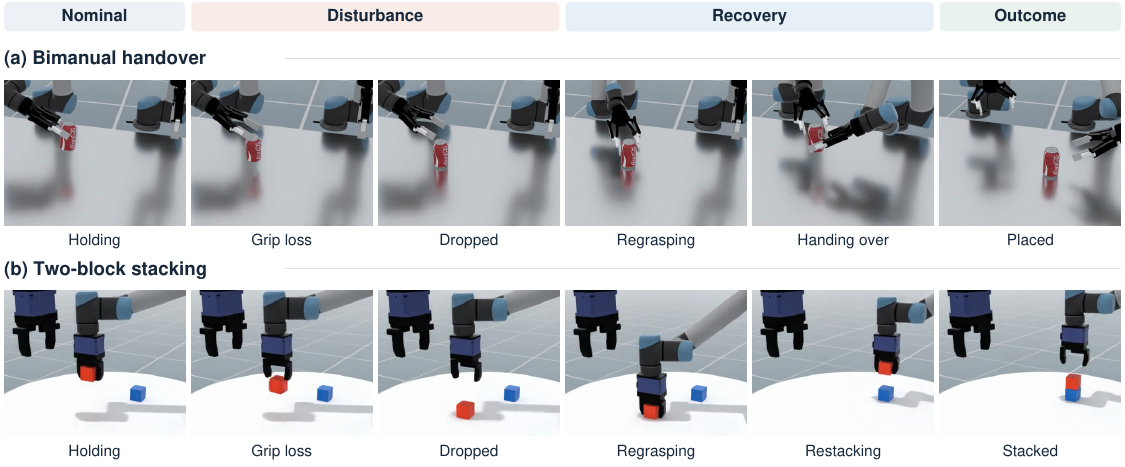}
    \caption{Dual-UR5 recovery after grip loss during (a) handover and (b) stacking. Each row shows one successful recovery with fixed crops and unequal frame spacing.}
    \label{fig:task_program_recovery}
\end{figure}

\paragraph{Feedback-driven recovery.}
We induced a drop during handover and stacking by briefly opening the gripper (\cref{fig:task_program_recovery}).

Under repeated drops in a separate handover, the robot exhausted both recovery attempts and failed the task. Each condition was evaluated in a single rollout, so these cases do not estimate recovery reliability across repeated trials.

\subsection{Generative Simulation and Experience Expansion}\label{sec:eval_generation}

\subsubsection{Gen2Sim Task Construction}\label{sec:eval_gen2sim}

\begin{figure}[!htbp]
    \centering
    \includegraphics[width=\linewidth]{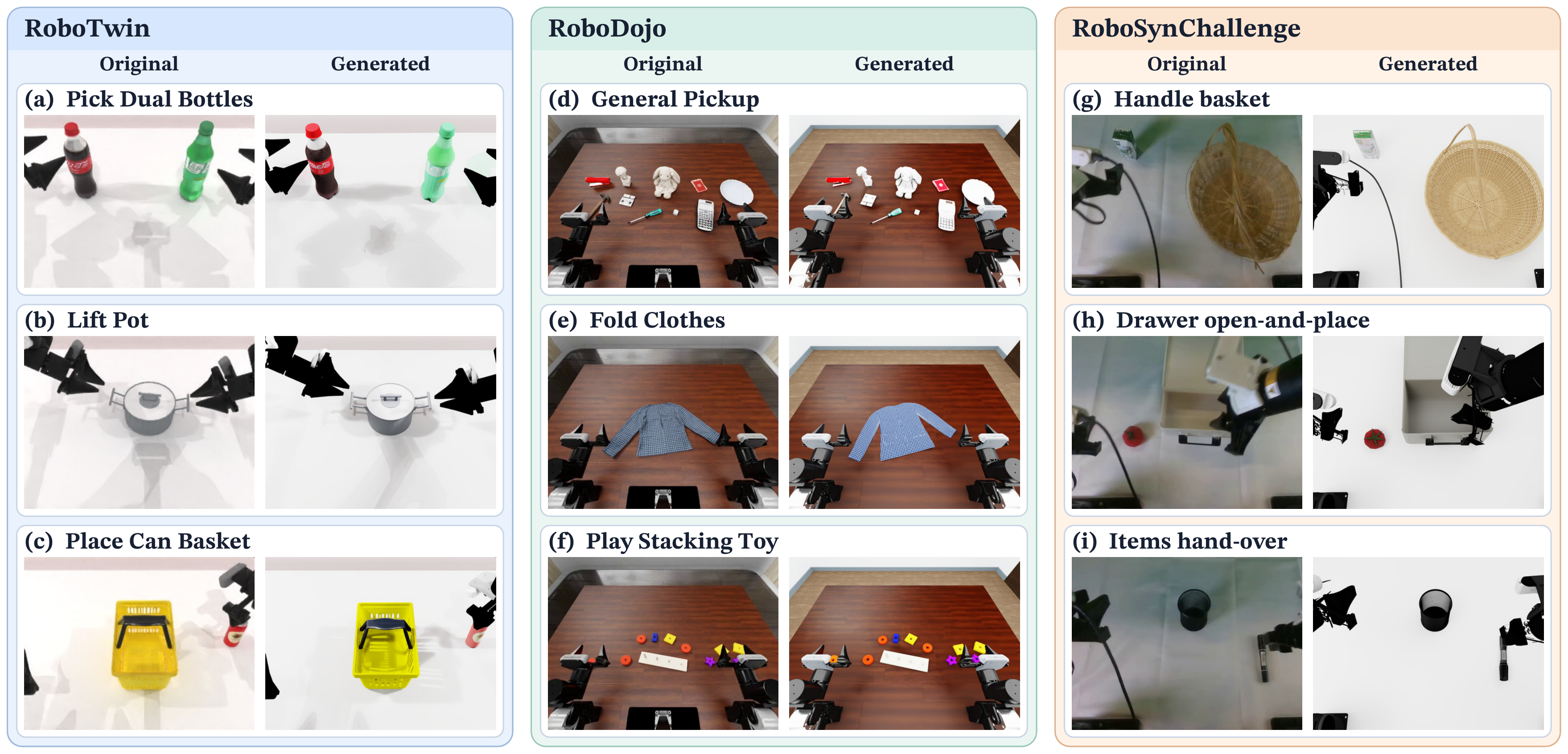}
    \caption{Reference (left) and generated (right) views of RoboTwin approaches (a--c), RoboDojo initial states (d--f), and RoboSynChallenge reconstructions (g--i). The latter show recorded CobotMagic poses. Execution checks used dual-arm Franka FR3. See Appendix~\ref{sec:asset_credits} for the reference images.}
    \label{fig:gen2sim_delivery}
\end{figure}

We assessed Gen2Sim coverage by executing bound Task Programs (\cref{sec:gensim_binding,tab:gen2sim_coverage,fig:gen2sim_delivery}). These counts do not measure first-attempt success or manual intervention.

\begin{table}[!htbp]
    \centering\small
    \renewcommand{\arraystretch}{1.12}
    \begin{tabularx}{\linewidth}{@{}lrL@{}}
        \toprule
        Benchmark and scope & Passed / evaluated & Cases covered \\
        \midrule
        RoboTwin 2.0~\citep{robotwin2_2025} & 50/50 & Single-arm (28/28) and bimanual (22/22) tasks \\
        RoboDojo~\citep{chen2026robodojo} & 39/42 & Standard tasks across five capability groups \\
        \quad Additional layouts & 7/7 & Randomized layouts of successful standard tasks \\
        \quad DLC & 1/1 & One additional task \\
        RoboSynChallenge~\citep{zhao2026robosynchallenge} & 10/10 & Generated assets with a dual-arm Franka FR3 setup \\
        \bottomrule
    \end{tabularx}
    \caption{Gen2Sim coverage. RoboDojo's 47/50 cases include seven additional layouts of previously counted tasks and one DLC task.}
    \label{tab:gen2sim_coverage}
\end{table}

Collision geometry near openings and recesses hindered Deposit Coin, Insert Key, and Store Tools in Toolbox. The programs completed 6/8 precision and 7/8 open-ended tasks, plus all generalization, long-horizon, and memory tasks.

In Build Tower (\cref{fig:gensim_tower_pipeline}), the robot met the benchmark criterion at step 1,378 and completed all 22 calls at step 1,385, within the 1,400-step budget.

\subsubsection{End-to-End Real2Sim Workflow Comparison}\label{sec:eval_real2sim}

We compared time to delivery across five Real2Sim demonstrations, starting from instructions, multiview recordings, synchronized states, and robot models (\cref{tab:real2sim_first_write}).

The Scene Engine used Qwen3.8-27B to identify objects, the tabletop, and support relations in the initial RGB frame for the Scene Blueprint. SAM~3 produced object masks. SAM~3D Objects used the image and masks to reconstruct rigid meshes and estimate coarse object poses. Articraft used \texttt{gpt-6-luna} to reconstruct articulated assets.

We accessed GPT-6.2 Astra via the API in separate Codex sessions and ran the resulting simulations with MuJoCo 3.12.0 on a CPU. The Astra timings included fitting camera calibrations for the screwdriver and metal-part tasks. Hardware, preparation, and delivery endpoints therefore confound the timing comparison.

\begin{table}[!htbp]
    \centering
    \begingroup
    \small
    \setlength{\tabcolsep}{2.2pt}
    \newcommand{\realresultframe}[1]{\raisebox{\dimexpr-.5\height+.5ex\relax}{\includegraphics[page=#1,width=0.191\linewidth]{assets/figures/compact/gensim-real2sim-task-frames.pdf}}}
    \begin{tabular*}{\linewidth}{@{\extracolsep{\fill}}>{\raggedright\arraybackslash}m{0.155\linewidth}cccrr@{}}
        \toprule
        & \multicolumn{3}{c}{\textbf{Frames}} & \multicolumn{2}{c}{\textbf{Elapsed time (s)}} \\
        \cmidrule(lr){2-4}\cmidrule(lr){5-6}
        Task & Real robot & GPT-6.2 Astra & EmbodiChain & GPT-6.2 Astra & EmbodiChain \\
        \midrule
        Screwdriver handover & \realresultframe{1} & \realresultframe{2} & \realresultframe{3} & 818.1 & 216.4 \\
        \addlinespace[2pt]
        Lunchbox closure & \realresultframe{4} & \realresultframe{5} & \realresultframe{6} & 2,072.2 & 254.6 \\
        \addlinespace[2pt]
        Metal-part sorting & \realresultframe{7} & \realresultframe{8} & \realresultframe{9} & 1,717.6 & 284.5 \\
        \addlinespace[2pt]
        Tape-roll relocation & \realresultframe{10} & \realresultframe{11} & \realresultframe{12} & 1,450.1 & 353.1 \\
        \addlinespace[2pt]
        Mallet and toy pegs & \realresultframe{13} & \realresultframe{14} & \realresultframe{15} & 1,215.6 & 357.1 \\
        \bottomrule
    \end{tabular*}
    \endgroup
    \caption{End-to-end Real2Sim timing for GPT-6.2 Astra and \method across five tasks. Both workflows are timed from input to delivery of an executable trajectory.}
    \label{tab:real2sim_first_write}
\end{table}

Sources included ALOHA Static, AgiBot World~\citep{bu2025agibot}, Unitree G1 metal-part sorting, and DROID~\citep{khazatsky2024droid}.

In the 9.00\,s ALOHA handover (\cref{fig:gensim_screwdriver_pipeline}), both grippers held the screwdriver for 21 consecutive frames before shaft-up placement. All 451 states passed mesh-clearance checks. This single replay does not establish equivalent accuracy across workflows.

\Needspace{9\baselineskip}
\subsubsection{Structured Experience Expansion}\label{sec:eval_expansion}

Randomizing 31 scenes yielded 987 saved layouts (460 joint and 527 individual-object rearrangements). Twenty scenes reached 20 layouts in both modes. These counts precede physical evaluation and exclude the separate editing examples in \cref{fig:scene_engine_editing}.

In the DROID tape-roll study, 50 rollouts passed contact and placement checks (\cref{fig:gensim_tape_expansion}). Initial positions spanned $85\times201$\,mm, approach tilts ranged from $2.8^\circ$ to $45.0^\circ$, and gripper paths ranged from 564 to 1,227\,mm. Acceptance rate and cost per rollout require attempt counts and elapsed time.

\subsection{Policy and Dynamics Model Learning}\label{sec:eval_learning}

\subsubsection{Online Imitation Learning and Expert Feedback}\label{sec:eval_ods}

\begin{figure}[!htbp]
    \centering
    \includegraphics[width=\linewidth]{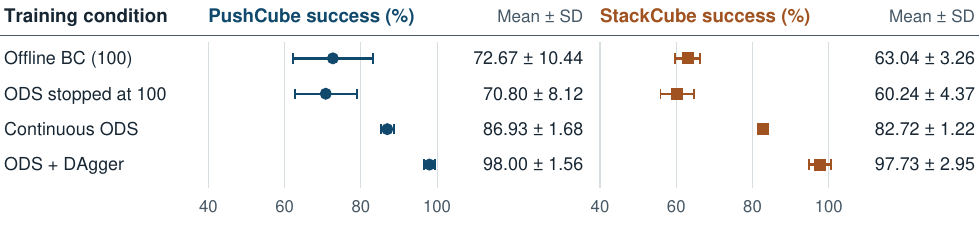}
    \caption{Visual ACT success (mean $\pm$ SD). The three non-DAgger PushCube conditions used three seeds and 500 shared test starts per seed, balanced across held-out pairs. These conditions and StackCube with DAgger use sample SDs. Other SD conventions were unspecified. Whiskers can exceed 100\%.}
    \label{fig:ods_success}
    \label{tab:ods_task_comparison}
    \label{tab:pushcube_ods_comparison}
    \label{tab:stackcube_ods_dagger_comparison}
\end{figure}

We compared four visual ACT~\citep{zhao2023act} conditions: 100 offline demonstrations, streaming stopped at 100 demonstrations, continuous ODS with replay, and ODS with DAgger corrections (\cref{sec:ods,fig:ods_success}).

PushCube used seven training direction--distance pairs and two held-out pairs ($+45^\circ$ at 16\,cm and $-45^\circ$ at 24\,cm). Success required reaching the 10\,cm goal region within height limits. Non-DAgger conditions shared initialization, normalization, and 24,000 updates at batch size 32; both ODS controls shared training and cache state through the first 100 demonstrations.

StackCube required a Panda arm, guided by two cameras and proprioception, to release one cube onto another and leave the stack stable.

Mean success was higher with continuous ODS than with stopped streaming, and DAgger yielded the highest means. Data volume, replay, and supervision varied, so gains cannot be attributed to scheduling or caching alone.

\Needspace{8\baselineskip}
\subsubsection{Policy Learning for Manipulation and Locomotion}\label{sec:eval_policy}

\begin{figure}[!htbp]
    \centering
    \includegraphics[width=\linewidth]{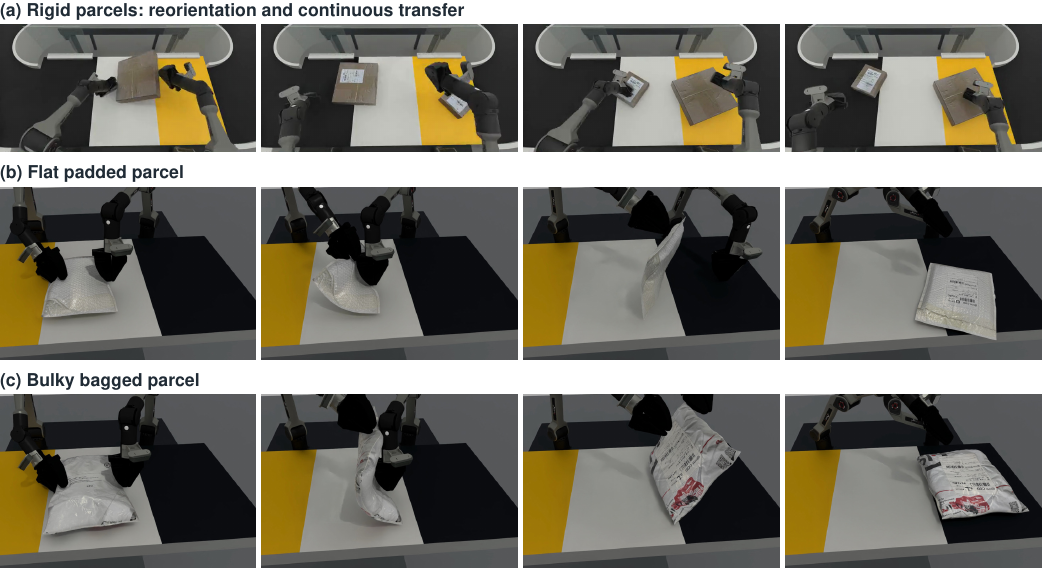}
    \caption{(a) The policy flips a rigid parcel and transfers the next without resetting. (b,c) Separate demonstrations show label-up placement of two deformable parcels. Frames follow temporal order with fixed crops and original colors.}
    \label{fig:bimanual_rl}
    \label{fig:deformable_parcel_induction}
\end{figure}

\paragraph{Continuous bimanual parcel manipulation.}\label{sec:eval_bimanual_rl}
Two Piper arms continuously sorted parcels without resetting between deliveries (\cref{fig:bimanual_rl}a). State-based training combined imitation and PPO~\citep{schulman2017ppo} in 1,024 DexUni environments. Delivery required $y>0.20$\,m, label tilt within $45^\circ$, 0.6\,s settling, and over 10\,cm arm clearance.

The deformable parcels in \cref{fig:bimanual_rl}(b,c) were qualitative examples only.

In single-parcel tests, sensing and physics perturbations reduced state-based success from 96.09\% to 89.35\% (1,024 episodes per condition). Visual-policy success fell from 90.62\% nominally to 65.62\% under unseen lighting, camera, and physics perturbations (192 episodes per condition). Each test used one trained policy.

A later implementation (v4.4) starts from a pretrained teacher with access to privileged simulator state and supports optional PPO refinement. \method collects demonstrations from the teacher in parallel simulation, and DexSim renders one overhead and two wrist views from the retained trajectories. The visual student learns to predict sequences of joint and gripper commands from RGB images and proprioceptive history by behavior cloning. A differentiable FK loss penalizes differences between the tool and fingertip positions computed from student and teacher commands. DAgger~\citep{dagger2011} adds teacher corrections from closed-loop student rollouts to the supervised training data.

\paragraph{Velocity tracking across robots.}
We trained PPO with DexUni for 10,000 updates at seeds 42 and 43, using 4,096 environments and 24-step rollouts on an RTX PRO 5000. Evaluation used 20\,s fixed-command trials without noise or disturbances (\cref{tab:native_locomotion}). In a separate lateral test, MicroDuck reached only 0.181 and 0.184\,m/s against a 0.3\,m/s command.

\begin{table}[!htbp]
    \centering\small
    \begin{tabularx}{\linewidth}{@{}Lrrr@{}}
        \toprule
        Robot & Commands & \makecell[r]{Survived / evaluated\\per training seed} & \makecell[r]{Worst-command linear RMSE (m/s)\\seed 42 / seed 43} \\
        \midrule
        Go1 & 9 & 1,152/1,152 & 0.089 / 0.090 \\
        Go2 & 9 & 1,152/1,152 & 0.181 / 0.167 \\
        G1 & 9 & 1,152/1,152 & 0.125 / 0.122 \\
        H1-2 & 9 & 1,152/1,152 & 0.137 / 0.132 \\
        MicroDuck & 5 & 640/640 & 0.038 / 0.039 \\
        \bottomrule
    \end{tabularx}
    \caption{Flat-ground PPO evaluation with 128 environments per command. Velocity errors exclude the first second. Unitree tests cover standing, translation, and turning. MicroDuck tests cover standing and slow forward motion (0.03--0.13\,m/s).}
    \label{tab:native_locomotion}
\end{table}

\begin{figure}[!htbp]
    \centering
    \begin{tabular}{@{}c@{\hspace{0.01\linewidth}}c@{\hspace{0.01\linewidth}}c@{}}
        \small\textbf{(a) Go2: velocity control} & \small\textbf{(b) G1: high stairs} & \small\textbf{(c) G1: motion tracking} \\[3pt]
        \includegraphics[width=0.326\linewidth]{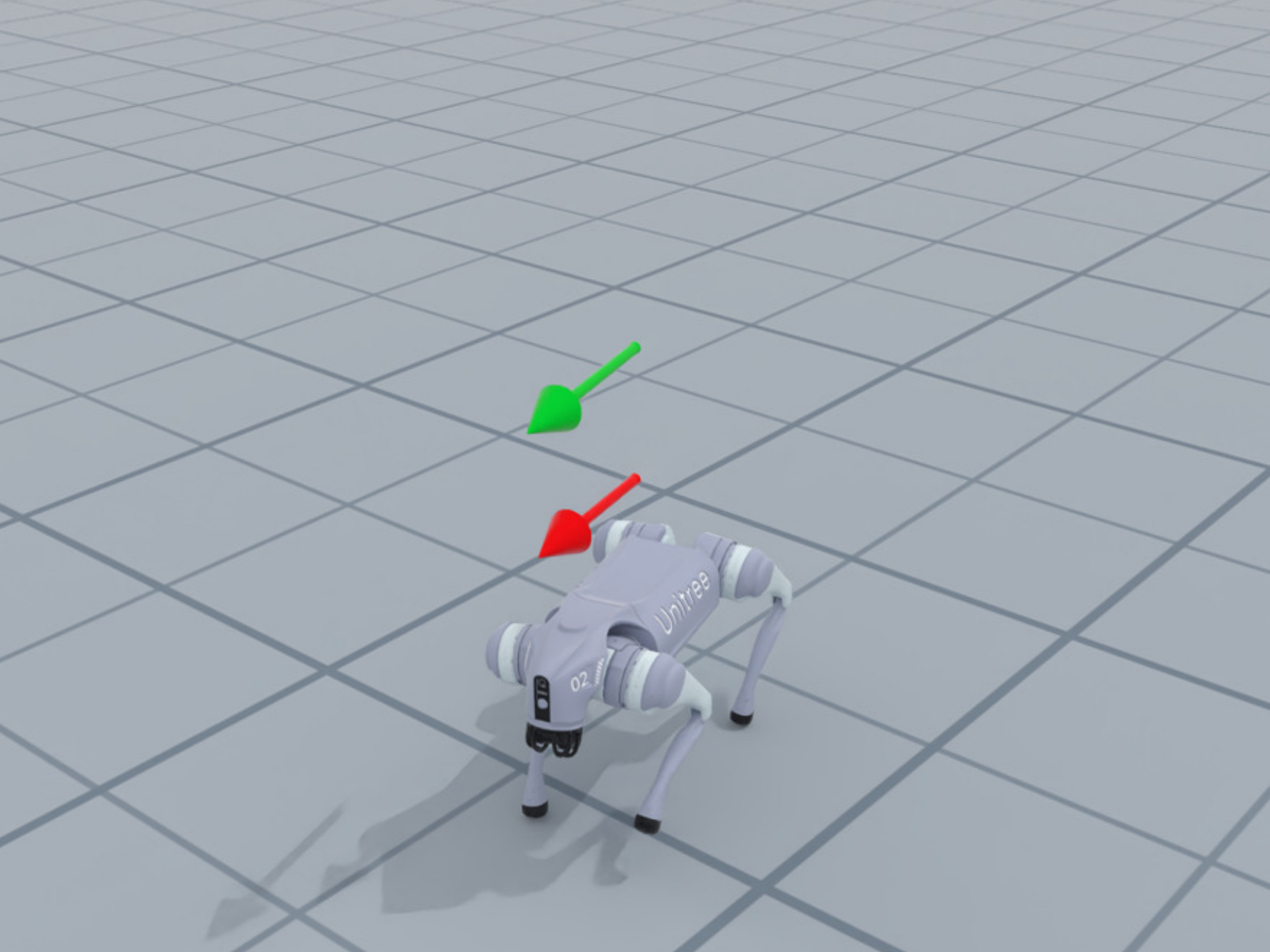} &
        \includegraphics[width=0.326\linewidth]{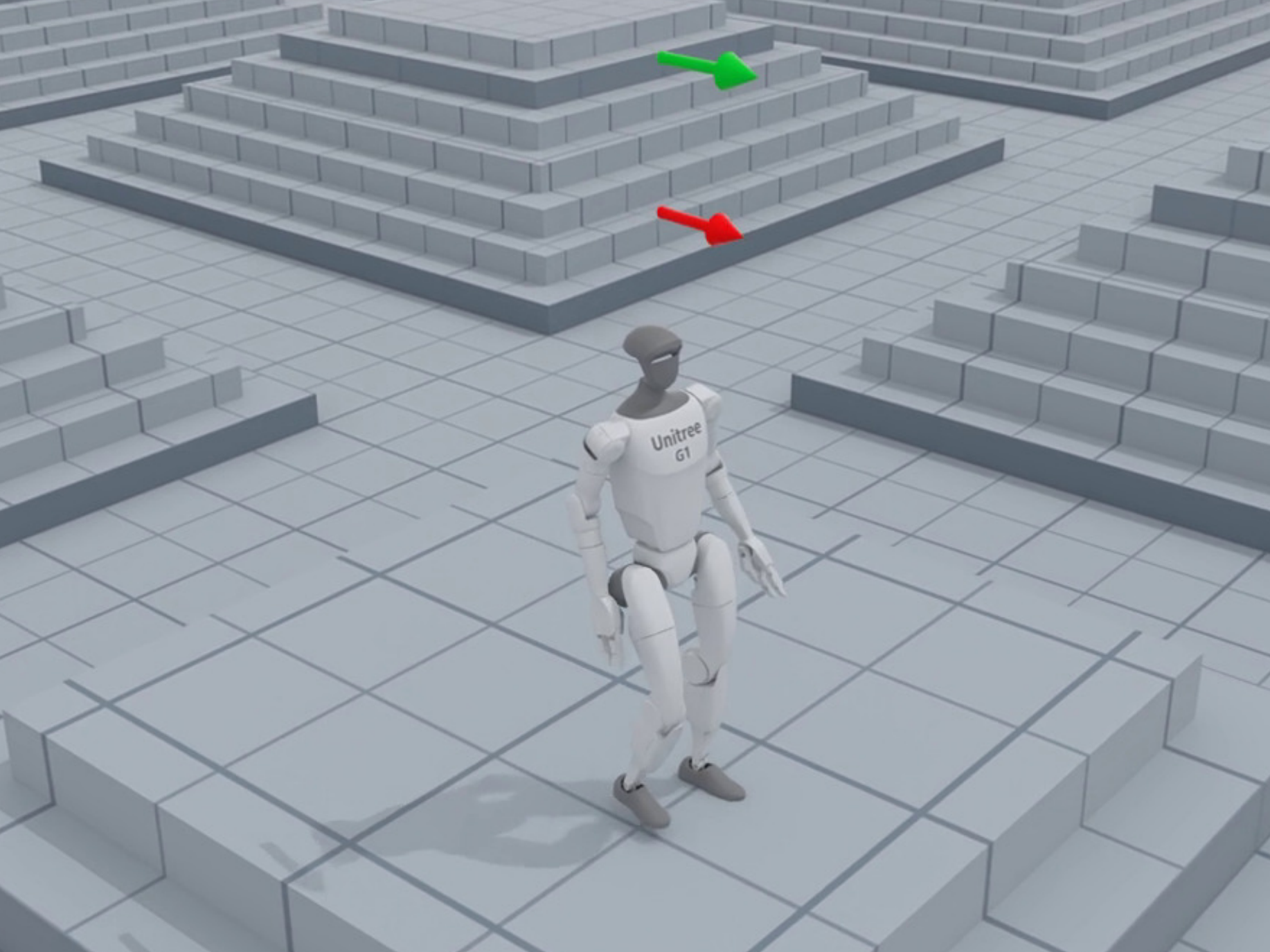} &
        \includegraphics[width=0.326\linewidth]{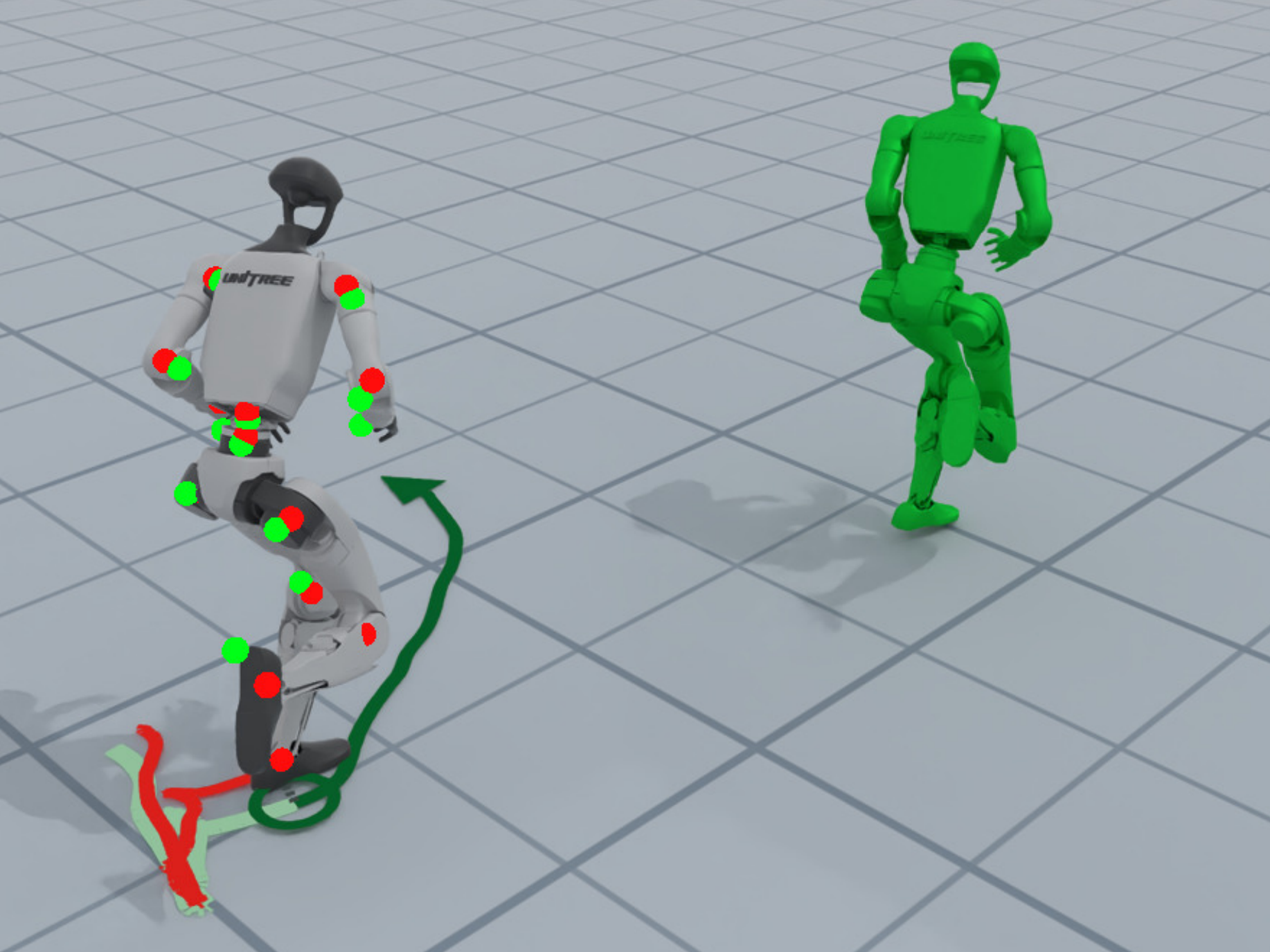} \\[2pt]
        \small $t=3.74$\,s & \small $t=8.00$\,s & \small $t=65.72$\,s
    \end{tabular}
    \caption{Seed-42 PPO rollouts. In (a,b), upper and lower arrows indicate commanded and measured velocities. In (c), red and green markers show actual and aligned reference positions. The reference humanoid is offset for display. Metrics use separate trials.}
    \label{fig:native_locomotion}
\end{figure}

\paragraph{G1 traversal and tracking.}
G1's seed-42 terrain policy completed ten starts each on stairs, slope, and rough ground (12\,s), and on a high-stair course (24\,s). At a 0.5\,m/s command, mean speeds on the first three terrains were 0.424, 0.463, and 0.443\,m/s. A separate seed-42 policy tracked a 131.46\,s dance from 32/32 perturbed starts, with mean body and anchor errors of 3.34 and 6.34\,cm (\cref{fig:native_locomotion}).

\paragraph{Locomotion training throughput.}\label{sec:eval_software}
We compared \method (DexUni) with Isaac Lab 3.0.0 early access (Newton/MuJoCo Warp)~\citep{mittal2025isaaclab}, matching PPO, policy architecture, 4,096 environments, and 24-step rollouts. \Cref{tab:locomotion_throughput} separates rollout throughput from training throughput, which includes optimization and other iteration costs.

\begin{table}[!htbp]
    \centering\small
    \setlength{\tabcolsep}{4pt}
    \begin{tabular}{@{}ll rr rr@{}}
        \toprule
        & & \multicolumn{2}{c}{Rollout ($10^3$ env.\ steps/s)} & \multicolumn{2}{c}{Training ($10^3$ env.\ steps/s)} \\
        \cmidrule(lr){3-4}\cmidrule(l){5-6}
        GPU & Task & \method & Isaac Lab & \method & Isaac Lab \\
        \midrule
        RTX PRO 5000 & Go2 flat & \textbf{437.1} & 410.2 & \textbf{360.7} & 339.7 \\
                     & G1 rough & \textbf{135.0} & 125.9 & \textbf{119.7} & 112.4 \\
        A100-SXM4    & Go2 flat & \textbf{254.4} & 218.6 & \textbf{176.7} & 156.8 \\
                     & G1 rough & 44.6 & \textbf{48.5} & 40.8 & \textbf{44.0} \\
        \bottomrule
    \end{tabular}
    \caption{PPO throughput on one GPU. Each value averages two runs per system and task with reversed run order. Timing covers updates 11--430. Bold marks the higher rate.}
    \label{tab:locomotion_throughput}
\end{table}

\begin{figure}[!htbp]
    \centering
    \includegraphics[width=\linewidth]{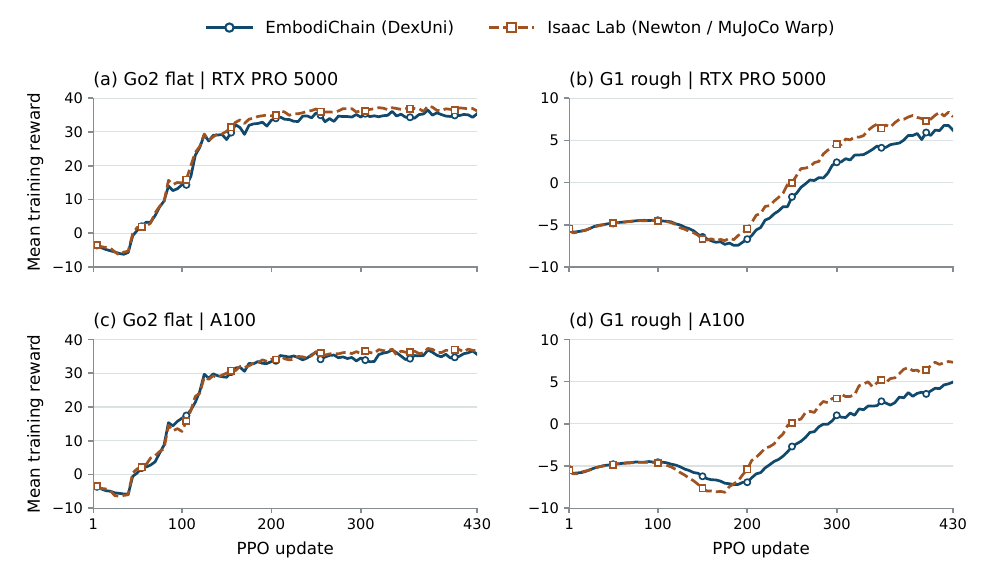}
    \caption{Mean reward by PPO update for the runs in \cref{tab:locomotion_throughput}. Curves show unsmoothed samples. Uncertainty estimates were unavailable.}
    \label{fig:locomotion_rewards}
\end{figure}

Higher throughput did not translate into higher final-window rewards (\cref{fig:locomotion_rewards}); iteration rate alone does not measure learning efficiency.

A separate RTX PRO 5000 G1 profile reduced reset and termination time by 58.9\% and 67.3\%, with little change in physics time.

\FloatBarrier
\Needspace{5\baselineskip}
\subsubsection{Neural Dynamics Prediction and Planning}\label{sec:eval_prediction}

The visual parcel policy in \cref{sec:eval_bimanual_rl} predicts action sequences directly from observations. The following studies evaluate open-loop state prediction with NeRD and visual planning with LeWM. \Cref{sec:eval_model_based} evaluates RWM for policy optimization, and \cref{tab:model_contracts} summarizes these and other model interfaces.

\begin{table}[!htbp]
    \centering\small
    \renewcommand{\arraystretch}{1.12}
    \begin{tabularx}{\linewidth}{@{}>{\raggedright\arraybackslash}p{1.9cm}LL@{}}
        \toprule
        \textbf{Family} & \textbf{Prediction task} & \textbf{Use in \method} \\
        \midrule
        NeRD & Predict articulated-state changes from state, effort, and contact histories. & Differentiable model rollouts and forward inference through a native solver adapter. \\
        RWM & Predict robot-state increments from the applied control, state, and optional context. & Multi-step fitting and differentiable policy rollouts for motion tracking. \\
        RigidFormer & Predict rigid-object geometry from point histories~\citep{dou2026rigidformer}. & Geometric prediction without action inputs. \\
        LeWM & Predict future visual embeddings from images and actions. & Goal-image planning with the cross-entropy method. \\
        WorldParticle & Predict particle positions and velocities from state, acceleration, and prescribed boundaries, with optional topology~\citep{worldparticle2026}. & Forward inference through a native particle solver adapter. \\
        \bottomrule
    \end{tabularx}
    \caption{Model interfaces. The shared trainer supports the first four families. WorldParticle uses frozen weights.}
    \label{tab:model_contracts}
\end{table}

\Needspace{7\baselineskip}
\paragraph{Open-loop state prediction.}
Neural Robot Dynamics (NeRD) v1~\citep{xu2025nerd} was evaluated for 100 steps at 60\,Hz, pairing 16 trajectories per condition with Newton Featherstone under identical initial states and efforts. Mean endpoint errors on Cartpole and Ant were 1.04 and 152.8\,mm under passive motion, rising to 1.37 and 181.1\,mm under random efforts.

\Needspace{7\baselineskip}
\paragraph{Closed-loop visual planning.}
On OGBench Cube~\citep{park2025ogbench}, LeWorldModel (LeWM)~\citep{maes2026lewm} replanned from images for up to 50 steps per query. Encoder and projector adaptation used 224 training and 48 validation episodes of paired renderings; the dynamics predictor and action statistics stayed fixed.

At a 4\,cm tolerance, DexSim 0.6.0 solved 35/50 queries under Python 3.11 and 33/50 under 3.12, versus 34/50 upstream in MuJoCo. Checkpoint and asset-compiler differences also distinguish the native configurations.

\Needspace{9\baselineskip}
\subsubsection{Model-Based Policy Optimization}\label{sec:eval_model_based}

\paragraph{Learning to reach a sequence of goals with NMG.}
The Neural Motion Generator (NMG) study~\citep[Secs.~3--4]{yang2026nmg} trained a feedback policy to move a Franka FR3 arm through one to eight goals in free space. Each goal specifies joint angles, tool position, tool orientation, or a full tool pose. At each step, the policy reads the current robot state and active goal and outputs a bounded change in joint angles. The rollout advances to the next goal once the arm meets the current goal's tolerances.

Training started from random weights and used reachable goals generated from sampled joint configurations. Analytic policy gradients (APG) backpropagate goal errors through the joint updates and differentiable forward kinematics over the full rollout. APG and proximal policy optimization (PPO, $\gamma=1$) shared the policy architecture, goal sampler, rewards, and rollout horizon. At 500 million effective interactions per run, sequence success on the fixed development set averaged 86.7\% for APG and 0.54\% for PPO. Success required reaching every goal in order within the step budget. \Cref{tab:nmg_highlights} also reports reaching accuracy and planning speed on independent requests.

\begin{table}[!htbp]
    \centering\small
    \renewcommand{\arraystretch}{1.10}
    \begin{tabularx}{\linewidth}{@{}>{\raggedright\arraybackslash}p{3.05cm}>{\raggedright\arraybackslash}p{3.55cm}L@{}}
        \toprule
        Evaluation & NMG result & Setting and reference \\
        \midrule
        FR3 policy training & $(86.73\pm0.50)\%$ & PPO reached $(0.54\pm0.00)\%$. Strict completion on 2,048 fixed development sequences at 500 million effective interactions. \\
        \addlinespace[3pt]
        Free-space geometry & 98.2\% FR3, 98.1\% PiPER & 5,400 geometric reaching requests per robot with one to eight goals. \\
        \addlinespace[3pt]
        PiPER Atomic reaching & 90.9\% & Retimed NMG, 4.4\,pp above cuRobo (86.5\%). DLS-JL reached 89.9\%. \\
        FR3 Atomic reaching & 88.3\% & Retimed NMG versus 99.8\% for cuRobo. \\
        \addlinespace[3pt]
        Planning latency & $8.4\times$ speedup & Median whole-request time relative to cuRobo at $B=1$. \\
        Planning throughput & $4.8\times$ & Returned requests/s relative to cuRobo at $B=64$. \\
        \bottomrule
    \end{tabularx}
    \caption{NMG training and motion-generation results~\citep[Tables~2--5, 12, and~22]{yang2026nmg}. Training rates are interpolated means $\pm$ sample SD across three seeds per method on sequences of one to eight goals. Atomic scores measure ordered tool-pose arrival. Planning ratios use raw NMG on eight-goal Franka full-pose requests.}
    \label{tab:nmg_highlights}
\end{table}
\FloatBarrier

\paragraph{G1 tracking with learned dynamics.}
Following SuperMimic~\citep{liao2026supermimic}, we compared APG Actor--Critic for G1 tracking in \method and a direct MuJoCo Warp implementation. \method collected transitions with DexUni's default Composed backend and used a full-body Robot World Model (RWM, \cref{sec:neural_dynamics}) for differentiable rollouts.

\textit{Training protocol.}\enspace
The seed-0 pair shared initialization, LAFAN1 clips~\citep{harvey2020lafan1}, and an RTX PRO 5000 with rendering disabled. Each run collected 60,000 vector steps across 4,096 environments and performed 240,000 dynamics, 24,000 actor, and 480,000 critic updates. RWM was fitted on eight-step windows and held fixed during 32-step policy rollouts. The learned and physical environments shared reward and termination rules.

\begin{figure}[!htbp]
    \centering
    \includegraphics[width=\linewidth]{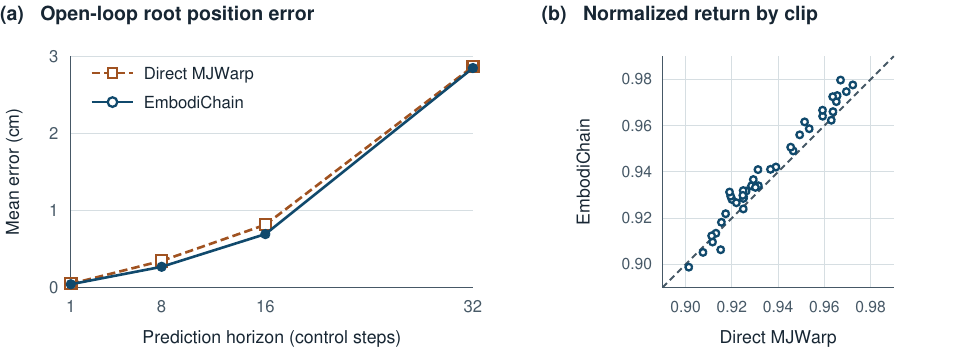}
    \caption{Paired G1 evaluation at seed 0. (a) Mean root-position error under identical controls and initial states. (b) Each point compares one clip's return divided by its full-duration maximum. Points above the diagonal favor \method.}
    \label{fig:g1_paired}
    \label{fig:learning_results_brief}
\end{figure}

\textit{Evaluation protocol.}\enspace
Open-loop prediction used 960 shared, potentially overlapping windows, with eight starts per clip for each of three control sources (reference PD and both learned policies). Clips and sources received equal weight. In nominal physics with noise disabled, each policy tracked individual training clips and a continuous 9,000-step sequence (\cref{fig:g1_paired,tab:g1_joint_learning}).

The seed-0 comparison used motions from the training library, and policy evaluation predated the reference-heading correction. Across \method seeds 0--2, all clips completed, with a macro normalized return of $0.94149\pm0.00231$ (mean $\pm$ sample SD). Generalization to unseen motions remains untested.

\begin{table}[!htbp]
    \centering\small
    \begin{tabularx}{\linewidth}{@{}Lrr@{}}
        \toprule
        Metric & \makecell[r]{Direct MJWarp\\reference} & \makecell[r]{EmbodiChain\\+ DexSim} \\
        \midrule
        Full reference clips completed & 40/40 & 40/40 \\
        Macro normalized return & 0.93614 & 0.94054 \\
        Aligned body position RMSE (cm) & 3.698 & 3.539 \\
        Global root position RMSE over 180\,s (cm) & 15.474 & 24.685 \\
        \addlinespace[2pt]
        \multicolumn{3}{@{}l}{Open-loop root position error (cm)} \\
        \quad 1 step & 0.048 & 0.042 \\
        \quad 8 steps & 0.346 & 0.269 \\
        \quad 16 steps & 0.814 & 0.693 \\
        \quad 32 steps & 2.866 & 2.847 \\
        32-step joint position prediction RMSE (rad) & 0.03786 & 0.03500 \\
        \midrule
        Total training time (h) & 2.761 & 3.128 \\
        Steady-state training throughput (transitions/s) & 24,857 & 22,100 \\
        Peak GPU memory (GiB) & 18.06 & 26.33 \\
        \bottomrule
    \end{tabularx}
    \caption{G1 tracking and training cost at seed 0. Body RMSE uses heading and horizontal root alignment. Macro return weights clips equally. Root prediction error is mean Euclidean distance. Joint RMSE pools squared errors. Memory is the sampled GPU peak. Total time spans startup, training, and finalization. Steady-state throughput covers collection and optimization after the first 50 collection steps. Both timing metrics cover the training run alone.}
    \label{tab:g1_joint_learning}
\end{table}

\FloatBarrier

\subsection{Application Studies and Sim-to-Real Transfer}\label{sec:eval_composition}

The case studies cover benchmark construction, learned recovery, image-guided control, and transfer to physical robots using synthetic experience.

\subsubsection{Benchmark Construction and Recovery-Aware Learning}\label{sec:eval_app_benchmark}

\begin{figure}[H]
    \centering
    \includegraphics[width=.84\linewidth]{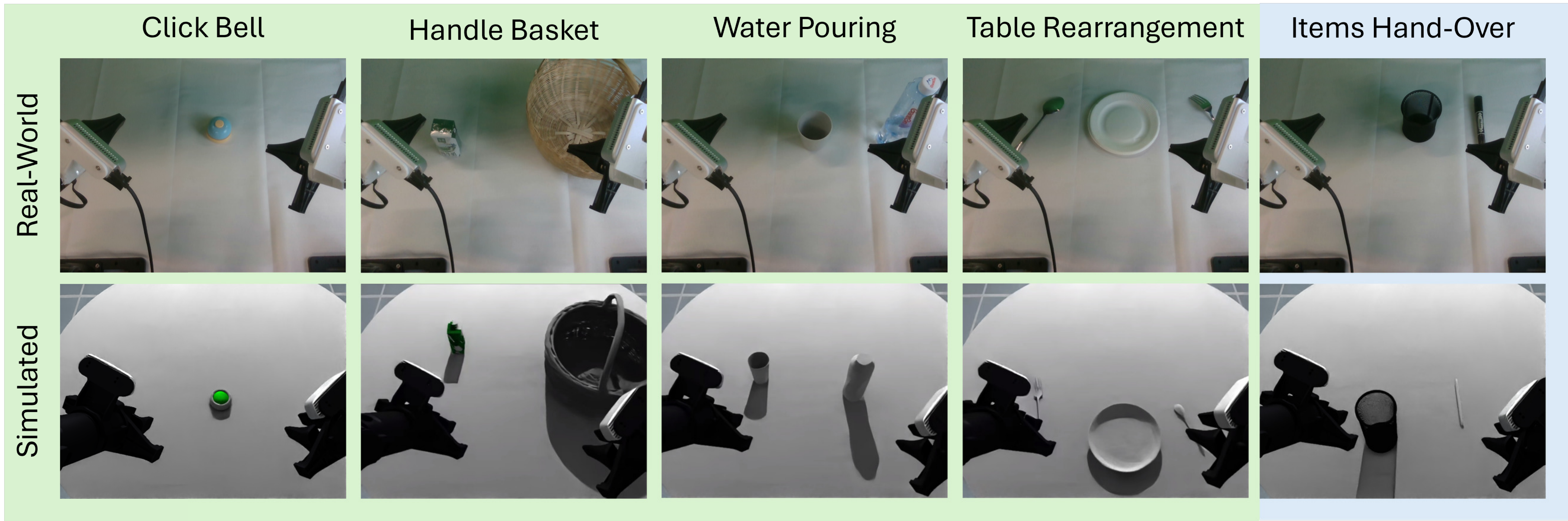}\par
    \vspace{2pt}
    \includegraphics[width=.84\linewidth]{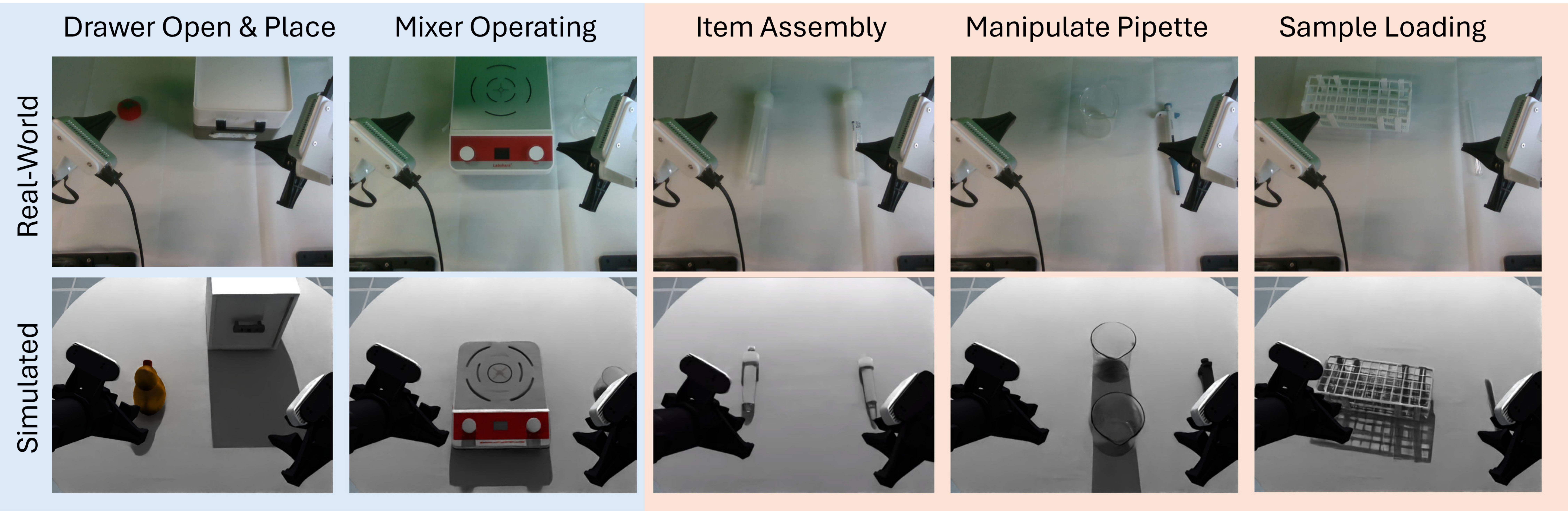}
    \caption{RoboSynChallenge tasks on hardware and in simulation, reproduced from \citet[Fig.~3]{zhao2026robosynchallenge}. For image credits, see Appendix~\ref{sec:asset_credits}.}
    \label{fig:robosyn_task_setups}
\end{figure}

RoboSynChallenge~\citep{zhao2026robosynchallenge} uses \method to generate demonstrations and evaluate submitted policies (\cref{fig:robosyn_task_setups}). In the Gen2Sim evaluation (\cref{tab:gen2sim_coverage}), bound Task Programs passed execution checks for all ten RoboSynChallenge tasks using generated assets and a simulated dual-arm Franka FR3 setup.

Stage~I evaluated 47 teams on ten simulated tasks, with 100 episodes per task~\citep{robosynleaderboard2026}. The official final leaderboard reports the Stage~II results on the standardized dual-arm robot platform~\citep{robosynfinalleaderboard2026}.

AgentChord~\citep[Sec.~IV-E, Table~III]{agentchord2026} examined whether demonstrations of corrective actions help a policy recover when the receiving cup moves during pouring. In simulation, Sim2Real-VLA succeeded in 26/50 trials after training on 40 nominal demonstrations and in 39/50 trials when recovery examples replaced half of those demonstrations. This study evaluates recovery learned from demonstrations. \Cref{sec:eval_outcomes} examines how the task runtime responds to failures during execution.

\Needspace{8\baselineskip}
\subsubsection{Image-Guided Control with GS-World}\label{sec:eval_gsworld}

\begin{figure}[!htbp]
    \centering
    \includegraphics[width=\linewidth]{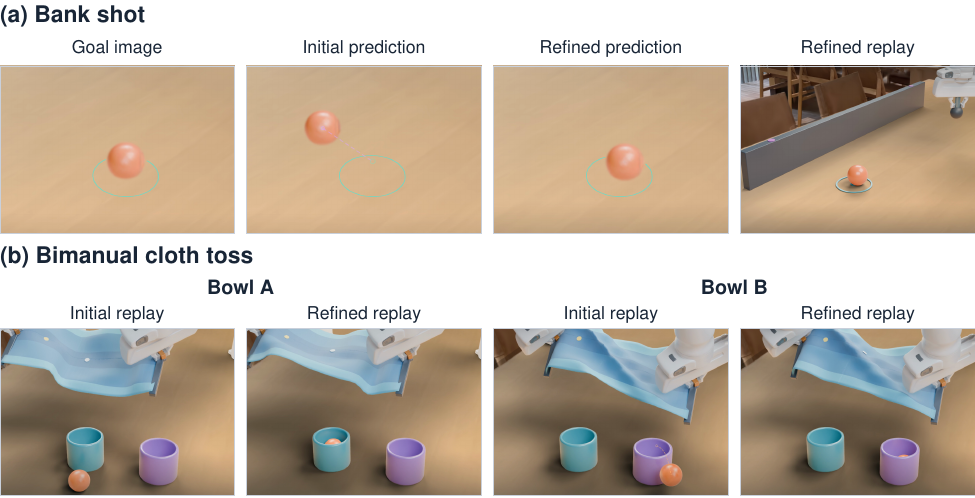}
    \caption{Image-guided control with GS-World. (a) The bank-shot goal and both predictions use the same camera. The right panel shows the refined stroke in a separate simulation replay. (b) Matched views of the initial and refined cloth tosses for each target bowl. Images are crops from the recorded simulation videos.}
    \label{fig:gsworld_control_cases}
\end{figure}

We used GS-World (\cref{sec:gsworld_integration}) to refine robot actions against goal images in a reconstructed room. Image-loss gradients passed through the differentiable 3DGS renderer, NDM, and NMG to the motion parameters while model weights remained fixed (\cref{fig:gsworld_control_cases}).

\paragraph{Bank shot.}
A Franka arm struck a ball against a rail. Given a candidate stroke that rebounded off the rail, two gradient updates adjusted the heading, speed, and offset of the stroke. A separate replay of the refined stroke from the saved initial state recomputed contacts and brought the ball within the 60\,mm target radius (\cref{tab:gsworld_control_cases}).

\paragraph{Cloth toss.}
Two Franka arms swung a suspended cloth to toss a ball into one of two bowls, each with an inner diameter of 75\,mm. The image loss guided changes in lift height and wrist timing. The prediction used a short differentiable window around release and extended the ball's flight to the bowl opening. For bowl~A, the image loss fell from 0.0355 to 0.0104 along the recorded updates. The four replays shared an initial state. The initial command for bowl~B used an earlier lift than its refined counterpart.

\begin{table}[!htbp]
    \centering\small
    \begin{tabularx}{\linewidth}{@{}lLrr@{}}
        \toprule
        Task & Outcome & Initial & Refined \\
        \midrule
        Bank shot & Predicted ball-center error in the image (px) & 48.11 & 4.47 \\
        & Closest distance to target after rebound (mm) & 124.46 & 11.16 \\
        \addlinespace[2pt]
        Cloth toss, bowl A & Offset from bowl center at entry (mm) & 12.78 & 4.09 \\
        & Continuous retention at end of replay (s) & 0 & 0.69 \\
        \addlinespace[2pt]
        Cloth toss, bowl B & Offset from bowl center at entry (mm) & 9.71 & 2.30 \\
        & Continuous retention at end of replay (s) & 0 & 1.13 \\
        \bottomrule
    \end{tabularx}
    \caption{Image and replay outcomes for the recorded cases. The initial bank-shot distance comes from an archived replay. For each cloth toss, entry offset is the horizontal distance to the bowl center as the ball descends through the bowl opening.}
    \label{tab:gsworld_control_cases}
\end{table}

\FloatBarrier
\Needspace{13\baselineskip}
\subsubsection{Sim-to-Real Transfer from Synthetic Experience}\label{sec:eval_transfer}

Sim2Real VLA~\citep{Sim2RealVLA} transferred skills synthesized with \method to CobotMagic without task-specific real-world fine-tuning. Success varied across tasks (\cref{tab:sim2real_vla_transfer}).

\begin{table}[H]
    \centering\small
    \begin{tabularx}{\linewidth}{@{}Lrr@{}}
        \toprule
        Task & Simulation & Real robot \\
        \midrule
        Single-arm water pouring & 46/50 & 17/20 \\
        Dual-arm water pouring & 47/50 & 16/20 \\
        Table rearrangement & 44/50 & 16/20 \\
        Items hand-over and place & 31/50 & 8/20 \\
        Basket pick-and-place & 29/50 & 9/20 \\
        Pan open and place & 30/50 & 7/20 \\
        \bottomrule
    \end{tabularx}
    \caption{Successful trials out of total attempts, from \citet[Table~3]{Sim2RealVLA}.}
    \label{tab:sim2real_vla_transfer}
\end{table}

DemoFoundry~\citep[Table~4]{wang2026demofoundry} examined how the visual appearance of demonstrations affects transfer. It replaced images from simulators including DexSim with generated views while retaining the corresponding state and action labels. Across three Marvin M6S tasks (50 training trajectories and 30 hardware trials each), mean success rose from 12.2\% to 46.7\% for Diffusion Policy and from 27.8\% to 60.0\% for $\pi_{0.5}$.

The learning and transfer studies connect the design of simulated tasks to the choice of training examples. AgentChord varies the corrective actions available for imitation, while DemoFoundry varies visual observations for the same recorded actions. How should a limited collection budget be divided between new interactions and new views of existing trajectories to improve transfer to physical robots (\cref{sec:discussion_scaling,sec:discussion_transfer})?

\section{Discussion and Future Work}\label{sec:discussion}

Simulation supplies experience for learning policies and dynamics models, predicts the effects of actions, and supports policy evaluation. Each use places different demands on interaction coverage, fidelity, and computation. Real deployments can reveal where the simulator and policy need further learning.

\subsection{Scaling Physically Grounded Experience}\label{sec:discussion_scaling}

In robotic manipulation, \citet{lin2025datascaling} observed diminishing generalization gains as demonstrations per environment or object increased. For a fixed physical trajectory, varying viewpoint, lighting, or appearance diversifies observations while preserving state and action labels. Changes to initial poses, grasp strategies, or material properties can alter physical responses and require new rollouts and outcome verification. In \method, Task Programs preserve task semantics and evaluation criteria, while Atomic Skills, motion planning, and structured expansion support regenerating and validating trajectories under varied conditions (\cref{sec:task_program,sec:domain_expansion}).

Successful demonstrations provide action targets for imitation learning, and expert corrections extend supervision to states visited when policies deviate from demonstrations~\citep{dagger2011}. Dynamics models can learn from logged controls, contacts, and state transitions in both successful and failed attempts. The same rollout can therefore support multiple learning objectives.

A policy's updates change the states it visits. Policy failures could guide sampling toward challenging conditions and recovery behaviors, while prediction errors could identify interactions that warrant further measurements. Under a common generation and training budget, evaluations could measure validated coverage and gains in policy generalization and dynamics prediction on held-out conditions, with controls for data volume, replay, and expert supervision.

\subsection{Composing Numerical and Neural Simulation}\label{sec:discussion_fidelity}

Numerical solvers represent physical laws, material properties, and constraints explicitly. Contact and deformation can be costly to resolve, and parameter uncertainty can limit agreement with hardware. Differentiable solvers provide trajectory derivatives for optimization, system identification, and reinforcement learning~\citep{howell2022dojo,xu2022shac}. Differentiable dynamics models also enable analytic policy gradients through short rollouts~\citep{analytic_policy_gradients,liao2026supermimic}. Forward execution and gradient computation can use different models~\citep{amigo2025decoupled}. Their utility depends on computation costs, prediction errors, and gradient quality near contact changes~\citep{suh2022gradients}.

Hardware trajectories can reveal errors in actuation, contact, and deformation. They can support simulator calibration, adaptation of a pretrained dynamics model~\citep{xu2025nerd}, or learned corrections to forces or controls~\citep{gao2024residualphysics,he2025asap}. Fixed-control tests measure prediction error over successive steps. For policy updates, closed-loop tests assess performance in the states the resulting policy visits.

GS-World provides interfaces for composing motion generation, dynamics, and visual observation (\cref{sec:gsworld_integration}). Execution and prediction can use different physics implementations with compatible control semantics, coordinate frames, and timing. Optimizing controls from image loss requires derivatives through the dynamics, the mapping from states to rendering inputs, and the renderer. Joint optimization of motion, dynamics, and appearance from multimodal measurements and task objectives remains a longer-term direction.

\subsection{Closing the Loop between Simulation and the Real World}\label{sec:discussion_transfer}

\paragraph{Understanding the simulation-to-reality gap.}
Deployment observations, controls, and outcomes help diagnose discrepancies between simulation and hardware. At matched poses, differences in geometry, appearance, lighting, or sensing can indicate a \emph{visual gap}. Divergent robot trajectories under the same commands can indicate a \emph{motion gap} due to actuation, latency, or tracking. With robot motion held fixed, differences in object motion or deformation under contact can indicate a \emph{physics gap}~\citep{li2025simpler,yang2026geniesimbenchmark}. These factors can interact, so locating the earliest observable divergence can narrow the explanations to test.

\paragraph{Real-world feedback for targeted experience generation.}
Real2Sim could reconstruct the scene and align deployment observations with executed controls. A Task Program would preserve the task objective and criteria as structured expansion varied conditions around the observed failure (\cref{sec:task_program,sec:domain_expansion}). These variations could identify conditions that reproduce the failure and generate recovery trajectories for validation. Hardware measurements could refine the physical model, and validated trajectories could supervise policy learning.

\paragraph{Evaluating the feedback loop.}
For policy evaluation, a simulator should predict the relative performance of policies on hardware in held-out scenes. Image similarity alone has limited predictive value for agreement in policy rankings~\citep{nishizawa2026yubireal2sim}. For policy training, independent hardware trials should measure the performance of the updated policy. Under the same real interaction budget, evaluations could compare refining the simulator and generating new experience with training directly on the same hardware records. Separating calibration and training from evaluation helps limit overfitting to the benchmark~\citep{x2real2026,jiang2026benchmarking}.

\paragraph{Continual learning through Real2Sim2Real.}
The big world hypothesis holds that, in many decision problems, an agent can maintain only a limited approximation of its environment. This motivates adaptation as it encounters new conditions~\citep{javed2024bigworld}. Silver and Sutton describe a long-running stream of interaction in which an agent can learn the consequences of its actions and refine the models it uses for planning~\citep{silver2025eraexperience}. In Real2Sim2Real, the long-term objective is to link successive deployments into such a stream. Discrepancies between predictions and observations could guide model revision. A revised model could then support planning and help select real interactions whose outcomes would distinguish competing explanations for a failure. Measurements from those interactions would provide new evidence for both model and policy updates.

Continual interaction could also support learning reusable skills and models of their outcomes. When similar contact or manipulation problems recur across tasks, a robot could learn a recovery skill and predict where it applies and what states may follow its execution. Such predictions would allow planners to compose learned skills for new tasks and direct further interaction toward unresolved predictions. This direction draws on the Alberta Plan's proposal to learn subtasks, skills, and models of their outcomes from experience, then use those models in planning~\citep{sutton2023albertaplan}.

Longitudinal evaluation should test whether each round of deployment extends the range of conditions in which a robot can act reliably. This requires retesting prior skills under consistent, independent hardware conditions and measuring how much real interaction a policy needs to meet a common success criterion on a new skill, with and without prior training~\citep{liu2023libero}. Evaluation should also track whether the system remains able to learn from new experience after many updates, since standard deep learning methods can lose plasticity during sustained training~\citep{dohare2024plasticity}.

\section{Conclusion}\label{sec:conclusion}

We presented \method, a unified platform for Generative Simulation and model learning in Physical AI. \method integrates high-performance multiphysics simulation and rendering, reusable embodied task execution, scalable experience generation, and composable learning infrastructure. By unifying Real2Sim and Gen2Sim, the platform enables researchers to construct diverse simulated worlds, execute physically grounded interactions, and generate experience for learning both neural policies and dynamics models.

The benchmarks and application studies demonstrate the versatility of this architecture across simulation, manipulation, locomotion, and model-based learning. A central contribution of \method is the integration of experience generation and model learning within a common framework. Simulated interactions provide supervision for learning how physical systems evolve and how robots should act, while learned models can contribute to subsequent prediction, planning, and policy optimization. This integration provides a foundation for studying how simulation fidelity, experience diversity, and learning efficiency jointly influence the acquisition of physical knowledge and robotic skills.

Looking ahead, we envision a paradigm in which simulated worlds and embodied intelligence evolve together. Advances in neural simulation could enable world models to continually improve through real-world observations, while increasingly capable policies could guide the generation of more informative and challenging interactions. By connecting these processes through an iterative cycle of simulation, learning, and deployment, \method aims to provide a scalable foundation for Physical AI systems that continually acquire physical knowledge, develop transferable skills, and generalize across embodiments, tasks, and environments.

\bibliographystyle{embodichain}
\begingroup
\small
\setlength{\baselineskip}{10pt}
\raggedright
\urlstyle{same}
\setlength{\bibsep}{0.15pt}
\nocite{scientificskills2026}
\bibliography{main}
\endgroup

\clearpage
\appendix
\addtocontents{toc}{\protect\setcounter{tocdepth}{1}}
\section{Contributors and Acknowledgments}\label{sec:contributors}

DexForce is the collective author. The order of names within each contribution area does not indicate relative contribution.

\subsection*{Contributors by Area}
\begingroup
\small
\noindent
\begin{minipage}[t]{0.48\linewidth}
    \raggedright
    \textbf{System Architecture}\newline
    Yueci Deng, CUHKSZ, DexForce\par

    \smallskip
    \textbf{DexSim: Physics, Rendering, and Sensors}\newline
    Junhui Chen, DexForce\newline
    Yulong Wu, DexForce\newline
    Menghong Xie, DexForce\newline
    Yang Ju, DexForce\newline
    Tao Wang, DexForce\newline
    Siyuan Chen, DexForce\newline
    Chen Ma, DexForce\newline
    Keqi Ye, SYSU, DexForce\newline
    Zihao Yang, CityUDG, DexForce\newline
    LiZhe Chen, THU\par

    \smallskip
    \textbf{Task Programming and Robotics Algorithms}\newline
    Jian Chen, DexForce\newline
    Jietao Chen, DexForce\newline
    Lihao Zheng, NU\par

    \smallskip
    \textbf{Research Supervision}\newline
    Kui Jia, CUHKSZ, DexForce\newline
    Guiliang Liu, CUHKSZ
\end{minipage}\hfill%
\begin{minipage}[t]{0.48\linewidth}
    \raggedright
    \textbf{Generative Simulation and Data Production}\newline
    Yunxin Tai, DexForce\newline
    Yanjun Wei, DexForce\newline
    Sheng Xu, CUHKSZ\newline
    Muzi Wang, CUHKSZ, DexForce\newline
    Jiadong Lin, CUHKSZ, DexForce\newline
    Wenda Shi, PolyU, DexForce\newline
    Xudong Han, SUSTech, DexForce\par

    \smallskip
    \textbf{Learning Infrastructure}\newline
    Chen Yang, CUHKSZ, DexForce\newline
    Chunhui Wen, DexForce\par

    \smallskip
    \textbf{Evaluation and Benchmarking}\newline
    Runyi Zhao, CUHKSZ\newline
    Ruixiang Wang, CUHKSZ, DexForce\newline
    Zhen Yang, CUHKSZ, DexForce\newline
    Ruixin Wu, CUHKSZ\newline
    Fengkai Liu, CUHKSZ\newline
    Chengkun Li, CUHKSZ\newline
    Kecheng Li, CUHKSZ\newline
    Ruixin Jin, CUHKSZ\par
\end{minipage}\par

\medskip
\noindent\textbf{Affiliation abbreviations}\par
\noindent\begin{tabularx}{\linewidth}{@{}LL@{}}
    \textbf{CUHKSZ} The Chinese University of Hong Kong, Shenzhen &
    \textbf{CityUDG} City University of Hong Kong (Dongguan) \\
    \textbf{NU} Northwestern University &
    \textbf{THU} Tsinghua University \\
    \textbf{SUSTech} Southern University of Science and Technology &
    \textbf{PolyU} The Hong Kong Polytechnic University \\
    \textbf{SYSU} Sun Yat-sen University &
\end{tabularx}\par
\endgroup

\subsection*{Acknowledgments}
We thank DexForce for providing the computing resources and physical robots used in this work. We also thank its research and engineering staff for sharing feedback and suggestions based on their use of \method. We are grateful to the DexVerse Engine Team for supporting the development of DexSim.

We thank The Chinese University of Hong Kong, Shenzhen (CUHKSZ), for its support of this research, and its researchers for their willingness to use \method in their own work.

NVIDIA's simulation and robotics software informed the design of several \method modules. We thank the contributors to NVIDIA Warp and Newton for the open-source simulation infrastructure used in this work, and the Isaac Lab team for making its framework publicly available for comparative evaluation.

\Needspace{8\baselineskip}
\section{Motion and Atomic Skill Catalogs}\label{sec:motion_skill_reference}

This appendix catalogs the kinematic solvers, motion planners, and Atomic Skills that complement \cref{sec:execution_stack}. It describes their methods, supported devices, interfaces, and limits of applicability. \Cref{sec:timing_benchmarks} compares trajectory timing methods under matched constraints.

\subsection{Kinematic Solver Catalog}\label{sec:solver_catalog}

\Cref{tab:kinematic_solver_catalog} summarizes computational methods and chain restrictions; $n$R denotes $n$ revolute joints. Device refers to IK computation rather than output storage. Batch denotes multiple-target input and per-target results, including sequential execution. Kinematic feasibility does not certify collision avoidance or task success, and unsuccessful finite searches do not prove unreachability.

\begingroup
\small
\setlength{\tabcolsep}{3.5pt}
\renewcommand{\arraystretch}{1.05}
\setlength{\LTpre}{5pt}
\setlength{\LTpost}{5pt}
\begin{longtable}{@{}>{\raggedright\arraybackslash}p{\dimexpr.13\linewidth-1.6\tabcolsep\relax}>{\raggedright\arraybackslash}p{\dimexpr.26\linewidth-1.6\tabcolsep\relax}>{\raggedright\arraybackslash}p{\dimexpr.13\linewidth-1.6\tabcolsep\relax}>{\centering\arraybackslash}p{\dimexpr.07\linewidth-1.6\tabcolsep\relax}>{\raggedright\arraybackslash}p{\dimexpr.41\linewidth-1.6\tabcolsep\relax}@{}}
    \caption{Kinematic solvers and implemented capabilities. Batch: $\checkmark$ supports multiple targets per invocation; $\times$ uses a single-target path.}\label{tab:kinematic_solver_catalog}\\
    \toprule
    \textbf{Solver} & \textbf{Method and chain scope} & \textbf{Device} & \textbf{Batch} & \textbf{Selection and restrictions} \\
    \midrule
    \endfirsthead
    \multicolumn{5}{l}{\textit{Kinematic solver catalog continued.}}\\
    \toprule
    \textbf{Solver} & \textbf{Method and chain scope} & \textbf{Device} & \textbf{Batch} & \textbf{Selection and restrictions} \\
    \midrule
    \endhead
    \bottomrule
    \endlastfoot
    OPW & Analytical IK for 6R ortho-parallel geometry with a spherical wrist. & CPU/CUDA & $\checkmark$ & Requires matching link parameters, joint offsets, axis signs, and TCP. Returns valid branches or a solution near the seed. \\
    \addlinespace[2pt]
    SRS & Analytical 7R spherical--revolute--spherical IK with arm-angle sampling. & CPU/CUDA & $\checkmark$ & Requires compatible SRS geometry and parameters. Redundancy is sampled; finite sampling does not cover every configuration. \\
    \addlinespace[2pt]
    UR & Analytical IK for UR-type 6R geometry. & CPU/CUDA & $\checkmark$ & UR3/5/10 and corresponding e-series presets; geometry and frames must match. Candidate selection favors the seed. \\
    \addlinespace[2pt]
    FEP & Geometric IK for compatible Franka-type 7R chains. & CPU/CUDA & $\checkmark$ & Fixes the seventh joint or searches it within a finite budget. Selects valid branches by seed distance or manipulability; requires the supported axis layout. \\
    \addlinespace[2pt]
    SSIK~\citep{ssik2026} & Geometric subproblem decomposition~\citep{elias2025ikgeo} or prepared algebraic models. & CPU/CUDA & $\checkmark$ & Parallel axes 2--4 for 6R, or strict SRS 7R; optional bounded near-parallel 6R refinement and a matching Rizon4 algebraic model. \\
    \addlinespace[2pt]
    PyTorch & Multi-start damped least-squares IK. & CPU/CUDA & $\checkmark$ & Full-pose or position-only goals; seed-distance or manipulability selection. Convergence depends on initialization and iteration limits. \\
    \addlinespace[2pt]
    Pinocchio \citep{carpentier2019pinocchio} & Iterative pose-error minimization with damped Jacobian updates. & CPU & $\times$ & A local numerical solve for one target in the current integration. Requires a compatible reduced robot model and suitable initialization. \\
    \addlinespace[2pt]
    Pink & Task-space differential IK via quadratic programming. & CPU & $\checkmark$ & Weighted tasks and joint limits; one position and velocity coordinate per joint. Local convergence with sequential CPU solves. \\
    \addlinespace[2pt]
    Differential & Jacobian pseudoinverse, truncated SVD, transpose, or damped least squares. & CPU/CUDA & $\checkmark$ & Provides local Cartesian corrections. Joint-position bounds and collision constraints require separate enforcement. \\
\end{longtable}
\endgroup

\subsection{Planner Backends and MotionGenerator Strategies}\label{sec:planner_catalog}

Motion generation combines goal preparation, a selected trajectory method, and temporal adaptation. The four planner backends are summarized in \cref{tab:motion_planner_catalog}. A separate interpolation route uses successive IK solutions for Cartesian goals; interpolation and path-construction utilities are not additional planner backends.

\begingroup
\small
\setlength{\tabcolsep}{3.5pt}
\renewcommand{\arraystretch}{1.05}
\setlength{\LTpre}{5pt}
\setlength{\LTpost}{5pt}
\begin{longtable}{@{}>{\raggedright\arraybackslash}p{\dimexpr0.13\linewidth-1.666667\tabcolsep\relax}>{\raggedright\arraybackslash}p{\dimexpr0.22\linewidth-1.666667\tabcolsep\relax}>{\raggedright\arraybackslash}p{\dimexpr0.13\linewidth-1.666667\tabcolsep\relax}>{\centering\arraybackslash}p{\dimexpr0.07\linewidth-1.666667\tabcolsep\relax}>{\centering\arraybackslash}p{\dimexpr0.12\linewidth-1.666667\tabcolsep\relax}>{\raggedright\arraybackslash}p{\dimexpr0.33\linewidth-1.666667\tabcolsep\relax}@{}}
    \caption{Motion planners and implemented capabilities. Batch denotes multiple trajectory requests per invocation. Obstacle avoidance denotes planning with environment-collision constraints, conditional on the supplied collision model.}\label{tab:motion_planner_catalog}\\
    \toprule
    \textbf{Planner} & \textbf{Trajectory method} & \textbf{Device} & \textbf{Batch} & \makecell{\textbf{Obstacle}\\\textbf{avoidance}} & \textbf{Selection and restrictions} \\
    \midrule
    \endfirsthead
    \multicolumn{6}{l}{\textit{Planner catalog continued.}}\\
    \toprule
    \textbf{Planner} & \textbf{Trajectory method} & \textbf{Device} & \textbf{Batch} & \makecell{\textbf{Obstacle}\\\textbf{avoidance}} & \textbf{Selection and restrictions} \\
    \midrule
    \endhead
    \bottomrule
    \endlastfoot
    TOPPRA~\citep{pham2018toppra} & Spline paths with reachability-based time parameterization. & CPU/CUDA & $\checkmark$ & $\times$ & Joint waypoints with velocity and acceleration limits. Requires a feasible geometric path. \\
    \addlinespace[2pt]
    Trapezoidal & Piecewise-linear joint paths with trapezoidal or Double-S timing. & CPU/CUDA & $\checkmark$ & $\times$ & Velocity and acceleration bounds; jerk bounds in Double-S mode. \\
    \addlinespace[2pt]
    cuRobo~\citep{curobov2fast2026} & Collision-aware IK and trajectory optimization. & CUDA & $\checkmark$ & $\checkmark$ & Requires matching robot geometry, a configured control part, and an explicit collision world. Coordinated dual-arm skills require separate integration support. \\
    \addlinespace[2pt]
    Neural~\citep{yang2026nmg} & NMG policy rollouts over ordered motion goals. & CPU/CUDA & $\checkmark$ & $\times$ & Requires a compatible robot-specific model. Optional TOPPRA retiming enforces velocity and acceleration bounds. \\
\end{longtable}
\endgroup

\subsection{Built-in Atomic Skill Catalog}\label{sec:skill_catalog}

The registry contains sixteen concrete skills. A participant is a logical role, not a fixed left/right arm or robot model. In the table, motion and grasp denote required endpoint roles; their joint claims and controller commands are resolved by the robot profile. Expected effects describe the plan's intended state transition. Measured effects require the selected monitors and task validators. The catalog therefore distinguishes an available motion primitive from a physically verified interaction.

\begingroup
\small
\setlength{\tabcolsep}{3pt}
\renewcommand{\arraystretch}{1.05}
\setlength{\LTpre}{5pt}
\setlength{\LTpost}{5pt}
\begin{longtable}{@{}>{\raggedright\arraybackslash}p{\dimexpr.17\linewidth-1.5\tabcolsep\relax}>{\raggedright\arraybackslash}p{\dimexpr.20\linewidth-1.5\tabcolsep\relax}>{\raggedright\arraybackslash}p{\dimexpr.265\linewidth-1.5\tabcolsep\relax}>{\raggedright\arraybackslash}p{\dimexpr.365\linewidth-1.5\tabcolsep\relax}@{}}
    \caption{Complete built-in Atomic Skill catalog: goals, resources, and physical-evidence boundaries. Skill availability does not imply support under every planner or execution policy.}\label{tab:atomic_skill_catalog}\\
    \toprule
    \textbf{Skill} & \textbf{Goal} & \textbf{Resources and preconditions} & \textbf{Behavior and verification} \\
    \midrule
    \endfirsthead
    \multicolumn{4}{l}{\textit{Atomic Skill catalog continued.}}\\
    \toprule
    \textbf{Skill} & \textbf{Goal} & \textbf{Resources and preconditions} & \textbf{Behavior and verification} \\
    \midrule
    \endhead
    \bottomrule
    \endlastfoot
    \texttt{MoveEndEffector} & End-effector pose or pose waypoints. & One motion endpoint with Cartesian-pose capability. & Generates free-space motion; completion uses the selected tracking criterion, with no object-effect assertion. \\
    \addlinespace[2pt]
    \texttt{MoveJoints} & Explicit joint values, waypoints, or a named target. & One joint-motion endpoint; a named target needs a matching command profile. & Plans joint motion or interpolation; no object-effect assertion. Home and recovery poses reuse this skill. \\
    \addlinespace[2pt]
    \texttt{PickUp} & Object grasp or explicit contact-grasp goal. & Primary motion and grasp endpoints; grasp geometry or affordance; open/grasp commands. & Approach, close, and lift. Attachment/contact verification is required by the corresponding verified execution path. \\
    \addlinespace[2pt]
    \texttt{AxisAlign} & Align an object-local axis to a requested direction. & Primary motion and grasp; unheld object with alignment affordance. & Grasp, lift, and reorient while retaining the object. Final object alignment requires measured evaluation. \\
    \addlinespace[2pt]
    \texttt{MoveHeldObject} & Target pose of an already-held object. & Primary motion and grasp; exclusive attachment to that participant. & Object-centric transport retaining attachment. Retention evidence and final pose are checked under the chosen policy. \\
    \addlinespace[2pt]
    \texttt{Place} & Placement pose(s), or an assembly-relative target. & Primary motion and grasp; any active attachment must be exclusive. Assembly requires a held object. & Approach, release, and retreat. Verified release and final placement are distinct checks. Assembly uses \texttt{AssembleGoal} within this skill. \\
    \addlinespace[2pt]
    \texttt{Pour} & Rotate an already-held object by a requested angle. & Primary motion and grasp; exclusively held object with alignment affordance. & Rotate and return while holding. The motion alone does not verify liquid transfer. \\
    \addlinespace[2pt]
    \texttt{PushObject} & Move a free rigid object toward a support-relative target. & Primary motion and grasp; object geometry and calibrated tool/support frame. & Approach, contact, push, and retract. Task evaluation must measure the resulting object pose. \\
    \addlinespace[2pt]
    \texttt{Press} & Press at an interaction pose along the specified axis. & Primary motion and grasp; press affordance and target geometry. & Close, approach, press, and retract. Contact or actuation success requires application-level evidence. \\
    \addlinespace[2pt]
    \texttt{Slide} & Translate an articulated target along its constrained axis. & Primary motion and grasp; slide affordance and link pose. & Grasped push/pull sequence. Joint travel and grasp retention require measured checks. \\
    \addlinespace[2pt]
    \texttt{OpenDoor} & Move a hinged target toward a requested opening fraction. & Primary motion and grasp; handle geometry and observed hinge state. & Grasp, follow the hinge arc, release, and retract. Actual hinge travel is evaluated separately. \\
    \addlinespace[2pt]
    \texttt{Twist} & Rotate a grasped target about a configured axis. & Primary motion and grasp; twist affordance, axis, and target frame. & Approach, grasp, rotate, release, and retract. Joint travel and interaction success require measurement. \\
    \addlinespace[2pt]
    \texttt{Coordinated\allowbreak{}Pickment} & Pick and move one shared object with two participants. & Disjoint left/right motion and grasp endpoints; compatible dual-grasp affordance. & Approach, close, lift, move, and hold. Shared attachment needs external verification; the cuRobo dual-arm planning route is unsupported. \\
    \addlinespace[2pt]
    \texttt{Coordinated\allowbreak{}Placement} & Align a placing object with a separately held support object. & Disjoint placing/support participants, each holding a different object. & Align, hold, optionally release, and retreat. Preserve support attachment; the same cuRobo dual-arm restriction applies. \\
    \addlinespace[2pt]
    \texttt{HandOver} & Transfer and place an object using two participants. & Disjoint source/destination motion and grasp; initially unoccupied participants and antipodal affordance. & Pick, move to handover, transfer, place, and release. Verified transfer requires correlated source-release and receiver-attachment evidence. \\
    \addlinespace[2pt]
    \texttt{ExecuteDemoSkill} & Execute a demonstration asset with declared logical roles. & Primary motion/grasp binding and a pinned, monitored nominal source; compatible initial attachment state. & Uses source-defined phases and common execution/recovery. The source must declare monitored execution and terminal-verification contracts. \\
\end{longtable}
\endgroup

The registry names are implementation identifiers, not a closed vocabulary of task instructions. Task Program integrations expose semantic calls through registered lowerers and compatible policies. New endpoint types or skills require explicit capabilities, commands, and evidence adapters; the presence of generic interfaces alone does not establish support for a new embodiment.

\FloatBarrier

\Needspace{4\baselineskip}
\subsection{Trajectory Timing Benchmarks}\label{sec:timing_benchmarks}
To isolate trajectory parameterization from IK (\cref{sec:eval_kinematics}), we compared native CPU and CUDA timing for seven joints with TOPPRA 0.6.3's Python/Seidel API~\citep{pham2018toppra} and Ruckig 0.15.3~\citep{berscheid2021ruckig}. Fixed-path tests used the same eight-knot cubic splines with not-a-knot boundary conditions. Point-to-point tests shared rest states and limits (\cref{tab:planner_timing}). Among jerk-limited methods, Ruckig had the lowest latency at batch size one, while the native GPU implementation had the highest throughput at batch size 256. For the upstream TOPPRA API, refining the grid from 113 to 1,009 points raised sampled validity from 696/768 to 768/768 on the eight-knot batch-256 sets. The table uses the finer grid for all fixed-path methods.

\begingroup
\setlength{\intextsep}{6pt plus 1pt minus 1pt}
\begin{table}[H]
    \centering\small
    \captionsetup{skip=5pt}
    \renewcommand{\arraystretch}{0.95}
    \setlength{\tabcolsep}{4pt}
    \begin{tabular}{@{}llrr@{}}
        \toprule
        & & Latency (ms) & Throughput (requests/s) \\
        \cmidrule(lr){3-3}\cmidrule(lr){4-4}
        Method & Device & Batch 1 & Batch 256 \\
        \midrule
        \multicolumn{4}{@{}l}{\emph{Fixed path, eight knots: velocity and acceleration limits}} \\
        TOPPRA (ours) & CPU & $1.61\,\pm\,0.08$ & $600\,\pm\,13$ \\
        TOPPRA (ours) & GPU & $5.86\,\pm\,0.02$ & $15{,}660\,\pm\,750$ \\
        TOPPRA 0.6.3 & CPU & $17.72\,\pm\,5.54$ & $60.9\,\pm\,15.0$ \\
        \midrule
        \multicolumn{4}{@{}l}{\emph{Point-to-point: velocity and acceleration limits}} \\
        Trapezoidal (ours) & CPU & $0.765\,\pm\,0.005$ & $40{,}585\,\pm\,703$ \\
        Trapezoidal (ours) & GPU & $1.88\,\pm\,0.03$ & $139{,}540\,\pm\,441$ \\
        \midrule
        \multicolumn{4}{@{}l}{\emph{Point-to-point: velocity, acceleration, and jerk limits}} \\
        Double-S (ours) & CPU & $0.902\,\pm\,0.009$ & $36{,}653\,\pm\,708$ \\
        Double-S (ours) & GPU & $1.87\,\pm\,0.01$ & $139{,}972\,\pm\,1{,}016$ \\
        Ruckig 0.15.3 & CPU & $0.132\,\pm\,0.010$ & $8{,}347\,\pm\,196$ \\
        \bottomrule
    \end{tabular}
    \caption{Trajectory timing on one CPU core or one RTX PRO 5000 72\,GB. Values are means $\pm$ sample SD of three seeded process medians (five timed calls after two warm-ups). Timing includes sampled output generation. Limits are 1\,rad/s, 2\,rad/s$^2$, and, for the final group, 10\,rad/s$^3$. Fixed-path methods use 1,009 grid points. Trapezoidal and Double-S outputs are float32. TOPPRA and Ruckig outputs are float64. Throughput counts only requests passing sampled checks with 0.1\% derivative slack. These checks do not certify continuous-time feasibility. Workload groups are separate comparisons.}
    \label{tab:planner_timing}
\end{table}
\endgroup

\Needspace{48\baselineskip}
\section{Supplementary Sensor Observations and Measurement Analysis}\label{sec:appendix_sensor_outputs}
These examples supplement \cref{sec:simulated_sensors} with additional scenes, spatial profiles, and time series.

\begingroup
\setcounter{figure}{0}
\renewcommand{\thefigure}{S\arabic{figure}}
\renewcommand{\theHfigure}{sensor.\arabic{figure}}
\setlength{\intextsep}{6pt plus 1pt minus 1pt}
\captionsetup{font=footnotesize,skip=4pt}
\titlespacing*{\subsection}{0pt}{9pt}{4pt}

\Needspace{28\baselineskip}
\subsection{Camera Sensing}\label{sec:appendix_sensor_camera}

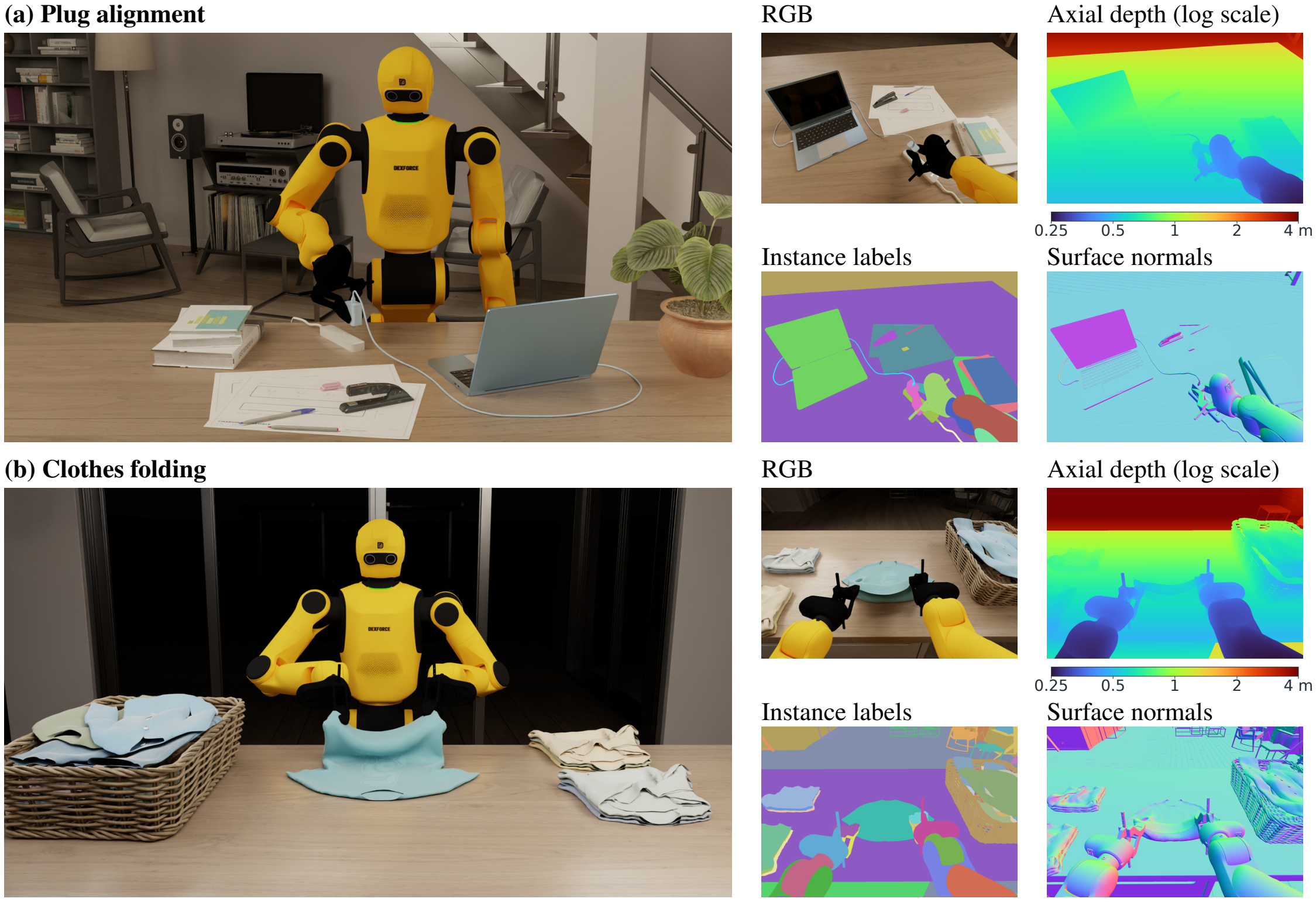
\begin{figure}[H]
    \centering
    \newcommand{\cameraPanel}[3]{%
        \put(#1,#2){\includegraphics[page=#3]{assets/figures/compact/sensor-camera-panels.pdf}}%
    }
    \newcommand{\cameraChannels}[3]{%
        \put(4,#2){\textbf{#1}}%
        \put(270.5,#2){RGB}%
        \put(371,#2){Axial depth (log scale)}%
        \put(270.5,#3){Instance labels}%
        \put(371,#3){Surface normals}%
    }
    \setlength{\unitlength}{1bp}
    \resizebox{.90\linewidth}{!}{%
        \begin{picture}(465,321)
            \small
            \cameraChannels{(a) Plug alignment}{312}{226.5}
            \cameraPanel{4}{164.25}{1}
            \cameraPanel{270.5}{248.25}{2}
            \cameraPanel{366}{235.5}{3}
            \cameraPanel{270.5}{164.25}{4}
            \cameraPanel{371}{164.25}{5}
            \cameraChannels{(b) Clothes folding}{151.75}{66.25}
            \cameraPanel{4}{4}{6}
            \cameraPanel{270.5}{88}{7}
            \cameraPanel{366}{75.25}{8}
            \cameraPanel{270.5}{4}{9}
            \cameraPanel{371}{4}{10}
        \end{picture}%
    }
    \caption{W1 Pro camera observations. Each third-person view is paired with four aligned onboard camera channels.}
    \label{fig:sensors_camera}
\end{figure}

\subsection{Geometry-Based Range Sensing}\label{sec:appendix_sensor_range}

The terrain profiles sample a $2.16\times1.62\,\mathrm{m}$ patch ahead of Go2 (\cref{fig:sensor_visual_range}(b)). The RidgeBack VLP16 recorded 26,025 returns in the $360^\circ$ scan shown in \cref{fig:sensor_visual_range}(c).

\begin{figure}[H]
    \centering
    \begin{tabular}{@{}c@{\hspace{.05\linewidth}}c@{}}
        \small\textbf{(a) Terrain elevation profiles} & \small\textbf{(b) LiDAR range by angle} \\[3pt]
        \includegraphics[page=1,width=.37\linewidth]{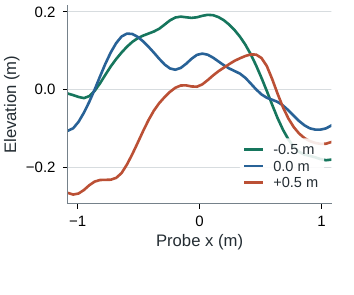} &
        \includegraphics[page=2,width=.37\linewidth]{assets/figures/compact/sensor-range-panels.pdf}
    \end{tabular}
    \caption{(a) Go2 elevation profiles at three lateral offsets. (b) RidgeBack LiDAR range by azimuth and elevation.}
    \label{fig:sensors_range}
\end{figure}

\clearpage
\subsection{Joint, Frame, and Inertial Sensing}\label{sec:appendix_sensor_kinematic}

For the Franka base-joint sweep in \cref{fig:sensors_kinematic}(a)--(d), angles recovered from the FrameTransform wrist path and orientation deviate from the encoder by at most $9.2$ and $16.3$ millidegrees, respectively. In the second sweep, rotating world-frame PVA into the IMU frame and accounting for gravity matches sampled angular velocity and specific force within $3.7\times10^{-7}\,\mathrm{rad\,s^{-1}}$ and $3.4\times10^{-6}\,\mathrm{m\,s^{-2}}$ per component.

\begin{figure}[H]
    \centering
    \includegraphics[width=.89\linewidth]{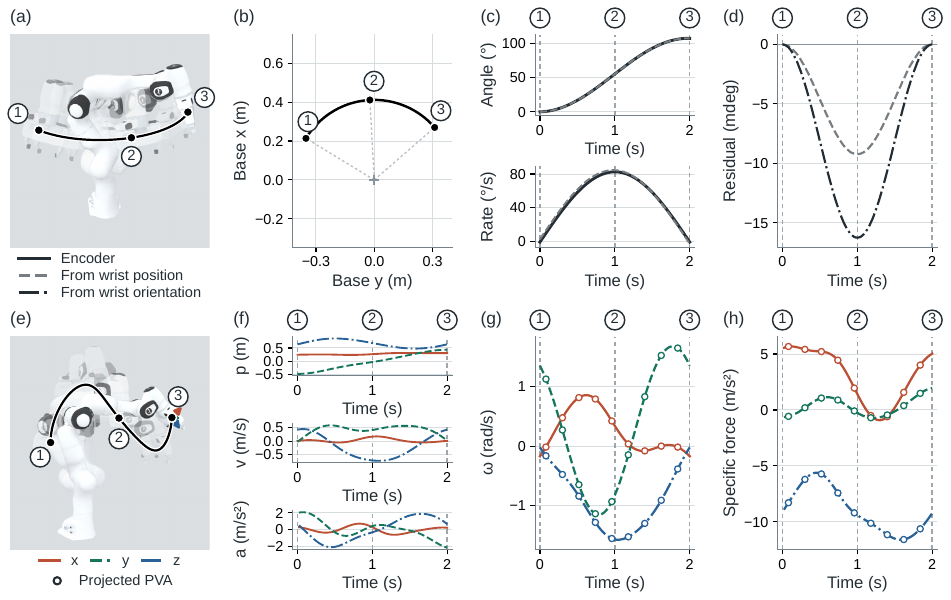}
    \caption{Franka measurements during two joint sweeps. (a--d) Base-joint motion, wrist path, joint angle and rate, and angle residuals. (e--h) Wrist motion and IMU axes, world-frame PVA, local angular velocity, and specific force. Circled numbers link samples across panels. Open circles denote PVA estimates transformed into the IMU frame.}
    \label{fig:sensors_kinematic}
\end{figure}

\subsection{Foot Contact During Locomotion}\label{sec:appendix_sensor_contact}

An Isaac Lab Go2 Rough PPO policy supplies joint targets. ContactSensor filters foot contacts every $5\,\mathrm{ms}$, and ContactResultant reports vertical forces. Between instants~1 and~3 in \cref{fig:sensor_contact_tactile}(a), support shifts from the front-left and rear-right feet to the opposite diagonal. The peak vertical force on a single foot is $235\,\mathrm{N}$ (\cref{fig:sensors_contact}).

\begin{figure}[H]
    \centering
    \begin{minipage}[c]{.63\linewidth}
        \centering
        \small\textbf{(a) Vertical foot forces}\par\smallskip
        \resizebox{\linewidth}{!}{%
            \includegraphics[page=1]{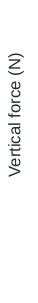}%
            \includegraphics[page=2]{assets/figures/compact/sensor-foot-force-panels.pdf}%
        }
    \end{minipage}\hfill
    \begin{minipage}[c]{.33\linewidth}
        \centering
        \small\textbf{(b) Additional contact states}\par\smallskip
        \resizebox{\linewidth}{!}{%
            \begin{tikzpicture}[x=1bp,y=1bp,every node/.style={inner sep=0pt}]
                \node[circle,draw,minimum size=15bp,font=\small\sffamily] at (66.5,236) {2};
                \node[circle,draw,minimum size=15bp,font=\small\sffamily] at (207.5,236) {4};
                \node[anchor=north west] at (0,224) {\contactTactilePanel{186 260 319 484}{133bp}};
                \node[anchor=north west] at (141,224) {\contactTactilePanel{460 260 593 484}{133bp}};
            \end{tikzpicture}%
        }
    \end{minipage}
    \caption{(a) Vertical forces on the four Go2 feet over $2.0\,\mathrm{s}$. The traces group diagonal pairs (FL and RR, FR and RL). Numbered lines identify the four sampled states. (b) Poses and normal impulse maps for instants 2 and 4, on the same axes and impulse scale as instants 1 and 3 in \cref{fig:sensor_contact_tactile}(a).}
    \label{fig:sensors_contact}
\end{figure}

\clearpage
\subsection{Wrist Reaction Under Load}\label{sec:appendix_sensor_wrench}

JointWrench reports the Franka wrist reaction in the rotating tool frame during the same transfer with and without a $0.50\,\mathrm{kg}$ payload (\cref{fig:sensors_wrench}). The paired force and torque differences peak at $9.6\,\mathrm{N}$ and $1.65\,\mathrm{N\,m}$ in magnitude.

\begin{figure}[H]
    \centering
    \includegraphics[width=\linewidth]{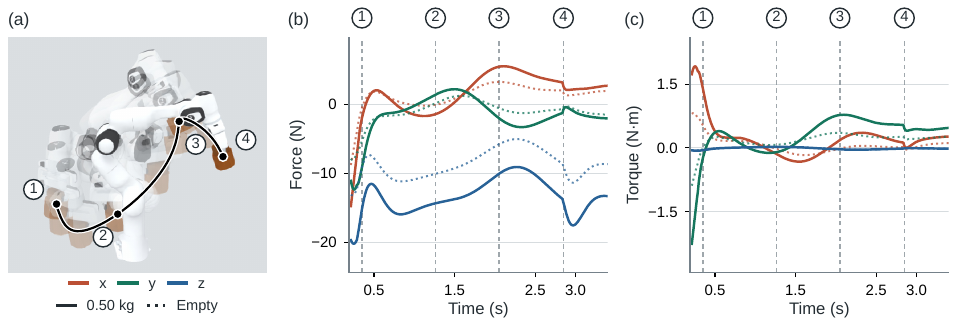}
    \caption{Franka wrist wrench during payload transfer. (a) Arm poses and payload path, (b) force, and (c) torque. Solid and dotted curves show loaded and unloaded trials in the joint child frame. Circled numbers link poses to the traces.}
    \label{fig:sensors_wrench}
\end{figure}

\subsection{Tactile Response Across Object Shapes}\label{sec:appendix_sensor_tactile}

\Cref{fig:sensors_tactile} compares normal loads estimated from indentation on four identical $56\times56$-taxel pads. The ring leaves an unloaded center, the sphere loads the center, and the duck and dragon produce asymmetric contact patterns. The peak load across all taxels is $7.55\,\mathrm{mN}$. \Cref{fig:sensor_contact_tactile}(b) shows how tangential motion also produces shear.

\begin{figure}[H]
    \centering
    \includegraphics[width=.97\linewidth]{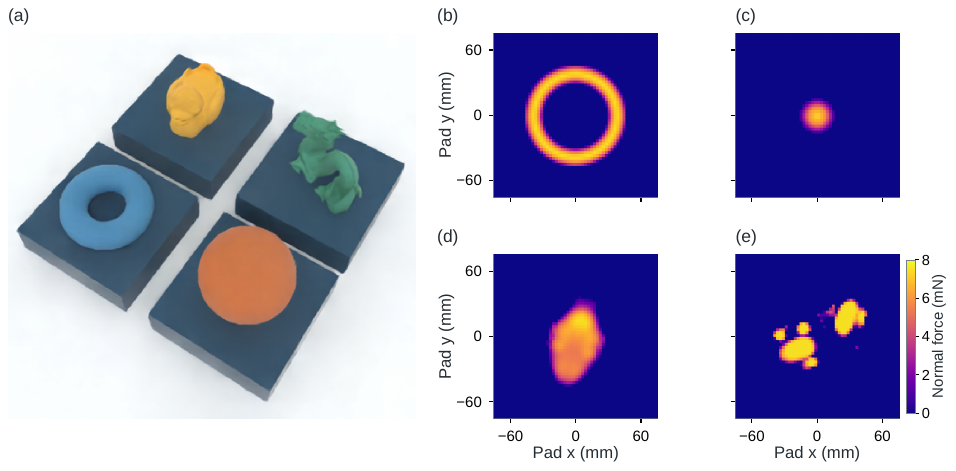}
    \caption{Modeled normal load on compliant tactile pads. (a) Contact setup. (b--e) The ring, sphere, duck, and dragon produce distinct load distributions, shown on a common force scale.}
    \label{fig:sensors_tactile}
\end{figure}
\endgroup

\clearpage
\section{Asset Credits and Licenses}\label{sec:asset_credits}

\begingroup
\small
\setlength{\baselineskip}{10.5pt}
\setlength{\tabcolsep}{3.5pt}
\setlength{\extrarowheight}{0.7pt}
\renewcommand{\arraystretch}{1.07}
\noindent
\begin{tabularx}{\linewidth}{@{}>{\raggedright\arraybackslash}p{1.78cm}L>{\raggedright\arraybackslash}p{2.45cm}L@{}}
    \toprule
    \textbf{Location} & \textbf{Asset and source} & \textbf{Listed license} & \textbf{Changes or verification status} \\
    \midrule
    \cref{fig:dexsim_rendering_showcase} &
    \href{https://polyhaven.com/a/lemon}{Lemon}, \href{https://polyhaven.com/a/potted_plant_01}{Potted Plant 01}, \href{https://polyhaven.com/a/bar_chair_round_01}{Bar Chair Round 01}, \href{https://polyhaven.com/a/wood_table_001}{Wood Table 001}, \href{https://polyhaven.com/a/wood_floor}{Wood Floor}, \href{https://polyhaven.com/a/fabric_pattern_05}{Fabric Pattern 05}, \href{https://polyhaven.com/a/marble_01}{Marble 01}, \href{https://polyhaven.com/a/brown_leather}{Brown Leather}, \href{https://polyhaven.com/a/painted_plaster_wall}{Painted Plaster Wall} &
    \href{https://polyhaven.com/license}{CC0 1.0} & Poly Haven models and textures used in the workstation and material swatches. \\
    \cref{fig:dexsim_rendering_showcase} &
    \href{https://polyhaven.com/a/residential_garden}{Residential Garden} and \href{https://polyhaven.com/a/studio_small_08}{Studio Small 08} &
    \href{https://polyhaven.com/license}{CC0 1.0} & Poly Haven HDRIs for environment lighting. \\
    \addlinespace[3pt]
    \cref{fig:dexsim_garden_composition} &
    \href{https://sketchfab.com/3d-models/tripod--spotlight-065054a0f881460eaa44cecd71ed7d14}{Tripod\_ Spotlight} (alex.andain.777) &
    \href{https://creativecommons.org/licenses/by/4.0/}{CC BY 4.0} & Posed, duplicated, and tinted. \\
    \cref{fig:dexsim_garden_composition} &
    \href{https://sketchfab.com/3d-models/aluminum-tray-398c1b3b8114409a89eb02f9b42f8064}{Aluminum Tray} (Kathrin\&Christian) &
    \href{https://creativecommons.org/licenses/by/4.0/}{CC BY 4.0} & Resized and placed on the table. \\
    \cref{fig:dexsim_garden_composition} &
    \href{https://sketchfab.com/3d-models/food-collection-game-ready-969b4e6ef7444650ba8a22a46d57ff43}{Food Collection -- Game Ready} (Melon Polygons) &
    \href{https://creativecommons.org/licenses/by/4.0/}{CC BY 4.0} & Selected objects separated and arranged. \\
    \cref{fig:dexsim_garden_composition} &
    \href{https://sketchfab.com/3d-models/stanford-dragon-pbr-5d610f842a4542ccb21613d41bbd7ea1}{Stanford Dragon PBR} (hackmans) &
    \href{https://creativecommons.org/licenses/by/4.0/}{CC BY 4.0} & Normalized, resized, posed, and polished. Original scan by the \href{https://graphics.stanford.edu/data/3Dscanrep/}{Stanford Computer Graphics Laboratory}, via the \href{https://casual-effects.com/data/}{McGuire archive}. \\
    \cref{fig:dexsim_garden_composition} &
    \href{https://sketchfab.com/3d-models/glass-bunny-caeb681795a54c6eb0bf120582fe7f45}{Glass Bunny} (Zachary Ferguson) &
    \href{https://creativecommons.org/licenses/by-sa/4.0/}{CC BY-SA 4.0} & Repaired, scaled, and tinted. Adaptation retains CC BY-SA 4.0. Original scan by the \href{https://graphics.stanford.edu/data/3Dscanrep/}{Stanford Computer Graphics Laboratory}. \\
    \cref{fig:dexsim_garden_composition} &
    \href{https://sketchfab.com/3d-models/2023104-oil-lamp-1946d782b9d949848f75b6b69efcedf7}{Oil Lamp (2023.104)} (Cleveland Museum of Art) &
    \href{https://creativecommons.org/publicdomain/zero/1.0/}{CC0 1.0} & Rotated, converted material maps, and added wick, flame, and light. \\
    \cref{fig:dexsim_garden_composition} &
    DexForce \href{https://huggingface.co/datasets/DexForceAI/embodichain_data/tree/main/dexforce_w1/v030}{W1 V030} &
    \textemdash & Robot body. \\
    \cref{fig:dexsim_garden_composition} &
    Garden Gaussian background & Unconfirmed & Exact source unconfirmed. \\
    \addlinespace[3pt]
    \cref{fig:gensim_tower_pipeline}\newline\cref{fig:gen2sim_delivery}(d--f) &
    \href{https://huggingface.co/datasets/RoboDojo-Benchmark/RoboDojo}{RoboDojo dataset} &
    Apache-2.0 & Build Tower input and benchmark reference images. Exact frames unconfirmed. \\
    \cref{fig:gensim_screwdriver_pipeline}\newline\cref{tab:real2sim_first_write} &
    \href{https://huggingface.co/datasets/lerobot/aloha_static_screw_driver}{ALOHA Static screwdriver} (LeRobot release)~\citep{zhao2023act} &
    MIT & Figure input from episode~0. Exact table frame unconfirmed. \\
    \cref{fig:scene_engine_editing} &
    Original scene-editing images & Unconfirmed & Upstream sources unconfirmed. \\
    \cref{fig:gensim_tape_expansion}\newline\cref{tab:real2sim_first_write} &
    \href{https://arxiv.org/html/2403.12945v2\#S3}{DROID} tape-roll recording &
    \href{https://creativecommons.org/licenses/by/4.0/}{CC BY 4.0} & Exact table frame unconfirmed. \\
    \addlinespace[3pt]
    \cref{fig:gs_garden_heldout} &
    \href{https://jonbarron.info/mipnerf360/}{Mip-NeRF 360} photo (\texttt{DSC07956.JPG})~\citep{barron2022mipnerf360} &
    Unconfirmed & Resampled for comparison. \\
    \cref{fig:gs_garden_heldout} &
    \href{https://github.com/graphdeco-inria/gaussian-splatting\#evaluation}{GraphDeco/Inria Garden checkpoint}~\citep{kerbl2023gaussians} &
    Unconfirmed & Used to render comparison views. \\
    \cref{fig:gs_garden}(c) &
    Fixed-light Garden model and props & Unconfirmed & Matched crops. Exact sources unconfirmed. \\
    \cref{fig:gs_garden}(d) &
    Moving-light Garden exhibit & Unconfirmed & Cropped. Creator unconfirmed. \\
    \addlinespace[3pt]
    \cref{fig:cross_embodiment_execution} &
    \href{https://huggingface.co/datasets/robocasa/robocasa-assets/tree/1b92c3d02ca4354984fec961357db0bff7b32166}{RoboCasa release} (\texttt{water\_bottle\_6}, \texttt{cup\_4}) &
    \href{https://creativecommons.org/licenses/by/4.0/}{CC BY 4.0} & Normalized and converted to glTF. Bottle simplified and rebuilt with an open neck. Original creators unconfirmed. \\
    \cref{fig:cross_embodiment_execution} &
    \href{https://polyhaven.com/a/wood_table_001}{Wood Table 001} (Dimitrios Savva and Rico Cilliers) &
    \href{https://polyhaven.com/license}{CC0 1.0} & Texture maps repacked for the pouring table. \\
    \cref{fig:cross_embodiment_execution} &
    DexForce tabletop and rim geometry &
    \href{https://www.apache.org/licenses/LICENSE-2.0}{Apache-2.0} & Pouring table. \\
    \cref{fig:cross_embodiment_execution} &
    \href{https://dexforce.github.io/EmbodiChain/v0.3.1/api_reference/object_asset_bundles.html}{SodaCan} mesh and texture &
    Unconfirmed & Handover object. Upstream sources unconfirmed. \\
    \addlinespace[3pt]
    \cref{fig:gen2sim_delivery}(a--c) &
    \href{https://huggingface.co/datasets/TianxingChen/RoboTwin2.0}{RoboTwin} dataset &
    MIT & Reference images. Exact frames unconfirmed. \\
    \cref{fig:gen2sim_delivery}(g--i) &
    \href{https://huggingface.co/RoboSynChallenge/datasets}{RoboSynChallenge} dataset &
    CC BY-NC-SA 4.0 & License per competition report~\citep[Sec.~1.2]{zhao2026robosynchallenge}. Exact frames unconfirmed. \\
    \cref{tab:real2sim_first_write} &
    \href{https://huggingface.co/datasets/agibot-world/AgiBotWorld-Beta}{AgiBot World Beta release} &
    CC BY-NC-SA 4.0 & Exact revision and frames unconfirmed. \\
    \cref{tab:real2sim_first_write} &
    Unitree G1 recording & Unconfirmed & Metal-part sorting. Recording source unconfirmed. \\
    \cref{fig:robosyn_task_setups} &
    RoboSynChallenge paper, Fig.~3~\citep{zhao2026robosynchallenge} &
    \href{https://creativecommons.org/licenses/by/4.0/}{CC BY 4.0} & Reproduced at reduced scale. \\
    \cref{fig:gsworld_control_cases} &
    \href{https://superspl.at/scene/9d370db9}{Reading Room (No Lidar, Only Photos)} (ethan3111) &
    \href{https://creativecommons.org/licenses/by/4.0/}{CC BY 4.0} & Scene registered to the simulated table. Video frames cropped for display. \\
    \bottomrule
\end{tabularx}\par
\endgroup

\end{document}